\pdfoutput=1

\PassOptionsToPackage{table}{xcolor}   
\documentclass{article}

\usepackage{microtype}
\usepackage{graphicx}
\usepackage{subcaption}
\usepackage{booktabs}
\usepackage{array}
\usepackage{tikz}
\usetikzlibrary{positioning,arrows.meta,calc,shadows.blur,shapes.arrows}
\usepackage{pgfplots}
\pgfplotsset{compat=1.18}
\usepackage{fontawesome}   
\usepackage{dirtree}       
\usepackage{hyperref}
\let\paperaddcontentsline\addcontentsline
\usepackage{needspace}
\usepackage{etoc}          
\usepackage[most]{tcolorbox}  
\usepackage{float}          
\usepackage{listings}       

\ifdefined\BlindSubmission
  \usepackage{icml2026}
\else
  \usepackage[preprint]{icml2026}
\fi

\usepackage{amsmath}
\usepackage{amssymb}
\usepackage{mathtools}
\usepackage{amsthm}
\usepackage[capitalize,noabbrev]{cleveref}

\theoremstyle{plain}

\theoremstyle{definition}

\theoremstyle{remark}

\usepackage[disable,textsize=tiny]{todonotes}

\newcommand{\bench}{\mbox{\textsc{AlgoEng}}}            
\newcommand{\Ntasks}{51}

\newcommand{\spd}{s}                         
\newcommand{\tie}{\delta}                    
\newcommand{\gms}{\mathrm{Speedup}}          
\newcommand{\Beat}{\mathrm{Beat}}            
\newcommand{\geomean}{\operatorname{geomean}}
\newcommand{\median}{\operatorname{median}}
\newcommand{\ind}{\mathbf{1}}
\newcommand{\mA}{\mathcal{A}}                 
\newcommand{\mB}{\mathcal{B}}                 
\newcommand{\mM}{\mathcal{M}}                 

\newcommand{\logo}[1]{\raisebox{-0.18em}{\includegraphics[height=1.0em]{figures/icons/#1}}}
\newcommand{\icKimi}{\logo{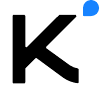}}
\newcommand{\icDeepSeek}{\logo{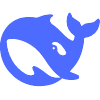}}
\newcommand{\icClaude}{\logo{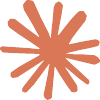}}
\newcommand{\icGPT}{\logo{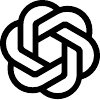}}
\newcommand{\icGLM}{\logo{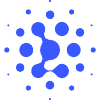}}
\newcommand{\icHY}{\logo{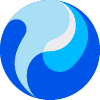}}

\newcommand{\icMiniMax}{\logo{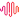}}
\newcommand{\icGrok}{\logo{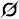}}

\definecolor{tabHead}{HTML}{E3EAF4}      
\definecolor{tabStripe}{HTML}{EEF2F7}    
\definecolor{tabBase}{HTML}{FBF3E4}      
\colorlet{evalAccent}{orange!80!black}     
\definecolor{evalHead}{HTML}{F8E3CC}      
\definecolor{evalStripe}{HTML}{FDF5EA}    
\definecolor{tabAccent}{HTML}{1F4E79}    
\definecolor{tabMuted}{HTML}{6B7280}     
\definecolor{h2hWin}{HTML}{2E6DB4}       
\definecolor{h2hLose}{HTML}{D9822B}      
\definecolor{mClaude}{HTML}{D97757}
\definecolor{mGPT}{HTML}{3A9D5D}
\definecolor{mGemini}{HTML}{4E79A7}
\definecolor{mDeepSeek}{HTML}{2F5BEA}
\definecolor{mKimi}{HTML}{8E44AD}
\definecolor{mGLM}{HTML}{C9A227}
\definecolor{mQwen}{HTML}{E0607E}
\definecolor{mHy}{HTML}{17A2B8}
\definecolor{mGrok}{HTML}{4A4A4A}
\definecolor{mMiniMax}{HTML}{E2445C}
\definecolor{catA}{HTML}{3B6FB6}
\definecolor{catB}{HTML}{5BA3C9}
\definecolor{catC}{HTML}{6BAF7A}
\definecolor{catD}{HTML}{C9A227}
\definecolor{catE}{HTML}{D9822B}
\definecolor{catF}{HTML}{9B7BB8}
\definecolor{catG}{HTML}{A8A29E}
\definecolor{failA}{HTML}{C0392B}
\definecolor{failB}{HTML}{E67E22}
\definecolor{failC}{HTML}{8E5BA8}
\definecolor{failD}{HTML}{3B6FB6}
\definecolor{failE}{HTML}{5D6D7E}
\definecolor{failF}{HTML}{B8B2AA}
\newcommand{\best}[1]{\textbf{#1}}                                   
\newcommand{\second}[1]{\underline{#1}}                              
\newcommand{\scoreci}[2]{{\scriptsize\textcolor{tabMuted}{[#1,\,#2]}}}  
\newcommand{\up}{\textcolor{tabMuted}{\scriptsize$\uparrow$}}
\newcommand{\down}{\textcolor{tabMuted}{\scriptsize$\downarrow$}}
\newcommand{\eff}[1]{{\fontsize{7.5}{9}\selectfont\textsf{#1}}}     
\newcommand{\grouptitle}[1]{\textcolor{tabAccent}{\textbf{#1}}}

\newcommand{\stage}[1]{\tikz[baseline={([yshift=-0.62ex]s.center)}]\node[circle,draw=tabAccent,fill=tabHead,
  text=tabAccent,inner sep=0pt,minimum size=1.2em,font=\fontsize{6.5}{6.5}\selectfont\bfseries](s){#1};}   
\newcommand{\pstage}[1]{\tikz[baseline={([yshift=-0.62ex]s.center)}]\node[circle,draw=evalAccent,fill=tabBase,
  text=evalAccent,inner sep=0pt,minimum size=1.2em,font=\fontsize{6.5}{6.5}\selectfont\bfseries](s){#1};}   
\newcommand{\G}[1]{\textbf{\textcolor{tabAccent}{G#1}}}                
\newcommand{\Mg}[1]{\textbf{\textcolor{evalAccent}{G\the\numexpr#1+6\relax}}}   

\newcommand{\rundot}[1]{\ifnum#1=1\textcolor{tabAccent}{\raisebox{0.12ex}{\scalebox{0.78}{$\bullet$}}}\else\textcolor{evalAccent!90!black}{\raisebox{0.12ex}{\scalebox{0.78}{$\circ$}}}\fi}
\DeclareRobustCommand{\runs}[1]{\mbox{\runsloop#1\relax}}
\def\runsloop#1{\ifx\relax#1\else\rundot{#1}\hspace{0.03em}\expandafter\runsloop\fi}

\newcommand{\tagbox}[2]{{\setlength{\fboxsep}{1.2pt}\colorbox{#1!14}{\textcolor{#1!80!black}{\scriptsize\textsf{#2}}}}}
\newcommand{\verif}[1]{\tagbox{tabAccent}{#1}}

\newcounter{impcard}
\crefname{impcard}{Card}{Cards}\Crefname{impcard}{Card}{Cards}
\newtcolorbox{improvementcard}[4]{
  enhanced, before upper={\refstepcounter{impcard}\label{card:#1}}, colback=white, colframe=tabAccent!35, boxrule=0.5pt, arc=2.5pt,
  left=7pt, right=7pt, top=4pt, bottom=4pt, before skip=8pt, after skip=8pt,
  colbacktitle=tabHead, coltitle=tabAccent, fonttitle=\small\bfseries, titlerule=0pt,
  title={Card~\the\numexpr\value{impcard}+1\relax\quad\texttt{#2}\quad\mdseries\textcolor{black}{\emph{#3}}\hfill{\normalfont\scriptsize\textcolor{tabMuted}{#4}}},
  fontupper=\small}
\newcommand{\cardmeta}[6]{
  \noindent{\footnotesize\textcolor{tabMuted}{Run}~#1\,\textcolor{tabMuted}{\##2}\quad
  \textcolor{tabMuted}{Speedup}~\textbf{#3}\quad\textcolor{tabMuted}{Type}~#4\quad
  \textcolor{tabMuted}{Checks}~#5\quad\textcolor{tabMuted}{Prior work}~#6}\par\smallskip}
\newcommand{\cardsec}[1]{\par\noindent\textbf{\textcolor{tabAccent}{#1.}}\ }
\lstnewenvironment{cardcode}{\lstset{basicstyle=\ttfamily\scriptsize, backgroundcolor=\color{tabStripe},
  frame=none, xleftmargin=4pt, xrightmargin=4pt, aboveskip=3pt, belowskip=3pt, columns=fullflexible,
  keepspaces=true, showstringspaces=false}}{}

\newtcolorbox{instsec}[3]{
  enhanced, breakable, colback=#1, colframe=#2, boxrule=0.5pt, arc=2pt,
  left=6pt, right=6pt, top=3pt, bottom=3pt, before skip=5pt, after skip=5pt,
  fonttitle=\small\bfseries, coltitle=black, colbacktitle=#1, titlerule=0pt,
  title={#3}, fontupper=\small}
\newcommand{\tagfixed}{\hfill{\normalfont\scriptsize\textcolor{tabMuted}{\textsc{fixed}}}}
\newcommand{\tagtempl}{\hfill{\normalfont\scriptsize\textcolor{tabAccent}{\textsc{template}}}}
\newcommand{\tagtask}{\hfill{\normalfont\scriptsize\textcolor{evalAccent}{\textsc{task-specific}}}}
\newenvironment{fixedsec}[1]{\begin{instsec}{white}{gray!45}{#1\tagfixed}}{\end{instsec}}
\newenvironment{templsec}[1]{\begin{instsec}{tabStripe}{tabAccent!55}{#1\tagtempl}}{\end{instsec}}
\newenvironment{tasksec}[1]{\begin{instsec}{tabBase}{evalAccent!65}{#1\tagtask}}{\end{instsec}}
\newcommand{\val}[1]{{\setlength{\fboxsep}{1pt}\colorbox{tabAccent!18}{#1}}}   

\makeatletter
\let\inputrows\@@input
\makeatother

\icmltitlerunning{\bench: Can LLM Agents Speed Up Published Algorithm Implementations?}

\begin{document}
\hypersetup{pdfsubject={}}  

\twocolumn[
  \icmltitle{\bench: Can LLM Agents Speed Up Published Algorithm Implementations?}

  \icmlsetsymbol{corr}{*}

  \begin{icmlauthorlist}
    \icmlauthor{Jialong Chen}{sysu}
    \icmlauthor{Shangwen Lv}{tencent}
    \icmlauthor{Xiaochen Cai}{tencent,corr}
    \icmlauthor{Chuan Chen}{sysu,corr}
  \end{icmlauthorlist}

  \icmlaffiliation{sysu}{School of Computer Science and Engineering, Sun Yat-sen University, Guangzhou, China}
  \icmlaffiliation{tencent}{Tencent, China}

  \icmlcorrespondingauthor{Jialong Chen}{chenjlong7@mail2.sysu.edu.cn}

  \icmlkeywords{Benchmark, LLM Agents, Algorithm Engineering, Code Optimization}

  \vskip 0.3in
]

\printAffiliationsAndNotice{\textsuperscript{*}Corresponding authors. }

\begin{abstract}
  Agents powered by large language models (LLMs) have shown a remarkable ability to optimize code.
However, many benchmarks derive their tasks from performance improvements that developers have already made.
In these tasks, we know in advance that a faster implementation exists.
Less is known about how much further agents can improve code that experts have carefully optimized.
To investigate this question, we turn to algorithm engineering, a field in which improving the practical efficiency of algorithms is itself a central research goal.
We introduce \bench{}, a benchmark built from \Ntasks{} research papers and their authors' implementations.
We evaluate eight LLMs, each making three independent attempts per task.
Surprisingly, on 42 of the \Ntasks{} tasks, both leading models achieve a geometric mean speedup of $2\times$ or more in at least two attempts.
Even when we require each qualifying submission to reach $2\times$ on \emph{every} held-out input, both models still meet this criterion on 31 tasks.
\ifdefined\BlindSubmission\else
The code for \bench{} is available at \href{https://github.com/GalenChen320/algoeng}{\texttt{github.com/GalenChen320/algoeng}}.
\fi

\end{abstract}

\renewcommand{\addcontentsline}[3]{%
  \ifboolexpr{test {\ifstrequal{#2}{section}} or test {\ifstrequal{#2}{subsection}}}%
    {\paperaddcontentsline{#1}{#2}{#3}}{}%
}
\setcounter{tocdepth}{2}
\hypersetup{bookmarksnumbered=true,bookmarksdepth=2}
\etocdepthtag.toc{main}
\section{Introduction}
\label{sec:intro}
\input{figures/anatomy}

As agents powered by large language models (LLMs) become more adept at writing correct programs, researchers have begun to study their ability to improve program efficiency.
AlgoTune~\citep{press2025algotune}, for instance, evaluates agents on the optimization of general-purpose numerical programs.
Another natural approach is to draw on the history of performance improvements in software repositories.
GSO~\citep{shetty2025gso}, SWE-Perf~\citep{he2025sweperf}, and SWE-fficiency~\citep{ma2025swefficiency} give agents the code preceding a performance patch and compare their speedups with those achieved by the developers.

A subtle but important point is that the patch itself establishes that a faster implementation exists.
Suppose we give the agent the code \emph{after} the developer has optimized it.
We can no longer tell in advance how much room for improvement remains.
We are particularly interested in the case where the developers themselves specialize in designing and implementing efficient algorithms.

Algorithm engineering provides a natural setting for studying this question.
Even for a classical problem, developing a faster implementation can itself constitute a research contribution.
For example, \citet{caceres2024mpc} studied the minimum path cover problem on directed acyclic graphs.
Their preprocessing techniques sped up some solvers by orders of magnitude.
We take the implementation they released with the paper as the starting point for an agent (\cref{fig:anatomy}).

Our key observation is that \textbf{we can evaluate an agent's ability to find a faster implementation without first finding one ourselves.}
Consider again the minimum path cover problem.
Two optimal covers may consist of entirely different paths.
We can check that each path is valid, that the paths cover every vertex, and that their number matches the known optimum.
The agent is thus free to choose how to compute a cover, while the authors' implementation provides a reference for measuring speedup.

Building on this observation, we introduce \bench{}.
We construct \Ntasks{} tasks from 162 candidate papers published at ALENEX, SEA, and the engineering track of ESA between 2024 and 2026.
For each task, the agent receives the paper, the authors' code, and a few development inputs.
It can switch programming languages or replace the algorithm entirely.
An independent verifier checks the output and measures runtime on held-out inputs.

We conduct 1,224 independent trials across eight LLMs.
GPT-6.1-Sol and Claude-Opus-5.5 achieve geometric mean speedups of $30.2\times$ and $20.5\times$, respectively, counting failed or slower submissions as $1\times$.
On 42 of the \Ntasks{} tasks, both models achieve a mean speedup of $2\times$ or more in at least two of three attempts.
Even when each qualifying submission must reach $2\times$ on every held-out input, 31 tasks still qualify.
We also find that agents sometimes revisit the design of the published algorithm.
In a dynamic graph task, for instance, an agent avoids redundant searches by reusing information from failed searches across graph updates (\cref{sec:case-study}).

\section{Related Work}
\label{sec:related}

\paragraph{Evaluating Coding Agents.}
Early benchmarks evaluated language models on function generation and competitive programming~\citep{chen2021codex,hendrycks2021apps,li2022alphacode}.
SWE-bench~\citep{jimenez2024swebench} and Commit0~\citep{zhao2025commit0} extended evaluation to entire repositories.
More recently, researchers have explored the use of coding agents to automate scientific research~\citep{wijk2024rebench,chan2025mlebench}.
Particularly relevant is PaperBench~\citep{starace2025paperbench}, which asks agents to replicate published AI research.
Interestingly, a published result is the end goal in PaperBench and the starting point for further improvement in \bench{}.

\paragraph{Program Optimization with LLMs.}
One line of work examines whether LLMs can match or exceed the speedups achieved by human developers~\citep{shypula2024pie,shetty2025gso,he2025sweperf,ma2025swefficiency,sehgal2026formulacode}.
Other benchmarks use established software libraries as baselines.
KernelBench~\citep{ouyang2025kernelbench} and AlgoTune~\citep{press2025algotune} use PyTorch operators and numerical library implementations, respectively.
Like AlgoTune, \bench{} allows agents to explore alternative algorithms.
\citet{chen2026reliability} showed that scoring rules can substantially affect agent rankings.
We therefore measure both the magnitude of speedups and how often they recur across attempts and inputs.

\paragraph{Automated Algorithm Design and Engineering.}
AlphaDev, FunSearch, and AlphaEvolve illustrate the potential of AI for algorithm discovery~\citep{mankowitz2023alphadev,romera2024funsearch,novikov2025alphaevolve}.
\citet{baratinia2025graph} compared the efficiency of graph algorithms implemented by LLMs and humans.
ALE-Bench~\citep{imajuku2025alebench} evaluates algorithm engineering on tasks from heuristic programming contests.
FrontierOR~\citep{kong2026frontieror} draws problems from operations research papers and evaluates solution quality and runtime relative to Gurobi.
\bench{} likewise draws on published research, pairing each paper with the authors' own implementation.
We can thus measure speedups over the original code and examine how agents revise the authors' algorithmic design choices.

\begin{figure*}[t]
  \centering
  \begin{tikzpicture}[
      ptitle/.style={font=\scriptsize\bfseries, text=tabAccent, anchor=west, inner sep=0pt},
      lab/.style={font=\fontsize{6.4}{7.6}\selectfont, inner sep=0pt},
      num/.style={font=\fontsize{6.4}{7.6}\selectfont\bfseries, inner sep=0pt},
    ]
    \def\ty{0}       
    \def\rs{0.32}    
    \def\bh{0.2}     

    \node[ptitle] at (0,\ty) {(a) Exclusion reasons \textmd{(111 of 162 papers)}};
    \def\lx{3.05}\def\u{0.04}
    \foreach \lbl/\n/\col [count=\i from 0] in {
        {\G{1} advantage outside scope}/44/tabAccent,
        {\G{1} no algorithmic contribution}/4/tabAccent!55,
        {\G{2} nondeterministic}/28/orange!85!black,
        {\G{2} not exactly checkable}/10/orange!55,
        {\G{3} not algorithm-dominated}/11/teal!75!black,
        {\G{6} defined by baseline}/6/violet!70,
        {unavailable or incorrect}/8/gray!60} {
      \pgfmathsetmacro{\y}{\ty-0.42-\i*\rs}
      \node[lab, anchor=east] at (\lx-0.08,\y) {\lbl};
      \fill[\col, rounded corners=0.5pt] (\lx,\y-\bh/2) rectangle ++(\n*\u,\bh);
      \node[num, anchor=west] at (\lx+\n*\u+0.06,\y) {\n};
    }

    \def\ro{0.7}\def\ri{0.39}
    \newcommand{\donut}[5]{\fill[#5, draw=white, line width=0.7pt]
      ($(#1,#2)+(#3:\ro)$) arc[start angle=#3, end angle=#4, radius=\ro]
      -- ($(#1,#2)+(#4:\ri)$) arc[start angle=#4, end angle=#3, radius=\ri] -- cycle;}
    \newcommand{\legitem}[4]{\fill[#3, rounded corners=0.4pt] (#1,#2-0.075) rectangle ++(0.15,0.15);
      \node[lab, anchor=west] at (#1+0.21,#2) {#4};}
    \def\cy{-1.4}

    \node[ptitle] at (5.35,\ty) {(b) Venue};
    \def\cx{6.1}
    \donut{\cx}{\cy}{90}{-1.76}{tabAccent}
    \donut{\cx}{\cy}{-1.76}{-135.88}{orange!85!black}
    \donut{\cx}{\cy}{-135.88}{-270}{teal!75!black}
    \node[font=\footnotesize\bfseries, text=tabAccent] at (\cx,\cy) {\Ntasks};
    \legitem{6.95}{\cy+0.4}{tabAccent}{ALENEX \textbf{13}}
    \legitem{6.95}{\cy}{orange!85!black}{ESA \textbf{19}}
    \legitem{6.95}{\cy-0.4}{teal!75!black}{SEA \textbf{19}}

    \node[ptitle] at (8.35,\ty) {(c) Year};
    \def\cx{9.1}
    \donut{\cx}{\cy}{90}{-37.06}{tabAccent!35}
    \donut{\cx}{\cy}{-37.06}{-135.88}{tabAccent!65}
    \donut{\cx}{\cy}{-135.88}{-270}{tabAccent}
    \node[font=\footnotesize\bfseries, text=tabAccent] at (\cx,\cy) {\Ntasks};
    \legitem{9.95}{\cy+0.4}{tabAccent!35}{2024 \textbf{18}}
    \legitem{9.95}{\cy}{tabAccent!65}{2025 \textbf{14}}
    \legitem{9.95}{\cy-0.4}{tabAccent}{2026 \textbf{19}}

    \node[ptitle] at (11.15,\ty) {(d) Domain};
    \def\lx{12.55}\def\u{0.054}
    \foreach \lbl/\n [count=\i from 0] in {Graphs/26, Optimization/8, Geometry/7, Strings/5, Data structures/3, Other/2} {
      \pgfmathsetmacro{\y}{\ty-0.42-\i*\rs}
      \node[lab, anchor=east] at (\lx-0.08,\y) {\lbl};
      \fill[tabAccent!80, rounded corners=0.5pt] (\lx,\y-\bh/2) rectangle ++(\n*\u,\bh);
      \node[num, anchor=west] at (\lx+\n*\u+0.06,\y) {\n};
    }

    \node[ptitle] at (14.2,\ty) {(e) Held-out cases per task};
    \def\hx{14.25}\def\bw{0.25}\def\hb{-2.2}\def\hu{0.083}
    \draw[gray!60, line width=0.4pt] (\hx-0.03,\hb) -- (\hx+10*\bw+0.03,\hb);
    \foreach \k/\n in {7/2, 8/5, 9/1, 10/16, 11/7, 12/18, 13/0, 14/0, 15/1, 16/1} {
      \pgfmathsetmacro{\x}{\hx+(\k-7)*\bw}
      \ifnum\n>0
        \fill[tabAccent!80, rounded corners=0.4pt] (\x+0.025,\hb) rectangle ++(\bw-0.05,\n*\hu);
        \node[num, anchor=south] at (\x+\bw/2,\hb+\n*\hu+0.03) {\n};
      \fi
      \node[lab, anchor=north, text=tabMuted, font=\fontsize{5.8}{6.8}\selectfont] at (\x+\bw/2,\hb-0.06) {\k};
    }
    \node[lab, text=tabMuted] at (\hx+5*\bw,\hb-0.42) {cases per task \;(547 in total)};
  \end{tikzpicture}
  \vskip -0.05in
  \caption{Composition of \bench{}.
    (a)~Reasons for excluding 111 of the 162 candidate papers, grouped by screening criterion (\cref{app:guarantees});
    (b)~venue, (c)~year and (d)~problem domain of the \Ntasks{} tasks; (e)~number of held-out cases per task.}
  \label{fig:stats}
\end{figure*}
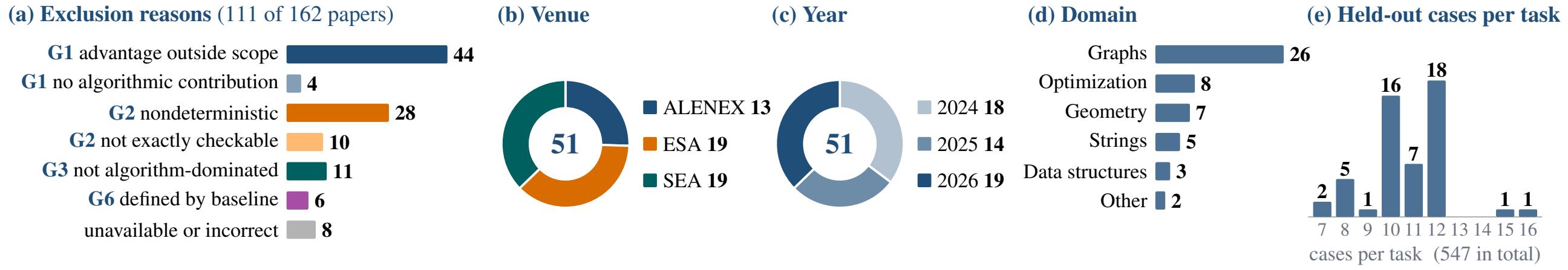

\section{Benchmark Curation}
\label{sec:benchmark}

Each \bench{} task asks an agent to reduce the wall time of a program developed by the authors of an algorithm engineering paper while satisfying the task's output criteria.
We describe the task format (\cref{sec:anatomy}), construction process (\cref{sec:pipeline}), and validation checks (\cref{sec:guarantees}).
\Cref{fig:stats} summarizes the composition of the benchmark; the per-task list is in \cref{app:tasks}.

\subsection{Task Anatomy}
\label{sec:anatomy}
\Cref{fig:anatomy} shows the files that make up a task.
The agent works in a container whose workspace holds
(i)~the paper (PDF) and a prebuilt copy of the authors' code pinned to a specific revision or release,
(ii)~two fixed entry points, \texttt{build.sh} for building the workspace and \texttt{run.sh}~\textit{in}~\textit{out} for solving one instance, and
(iii)~a few small development inputs without answers.
The instruction defines the problem, input bounds, and output criteria. \Cref{app:instruction} reproduces the instruction for the task in \cref{fig:anatomy}.
Agents can change the algorithm, derive tighter bounds, improve data layout or memory access, or rewrite the program entirely.
The agent's workspace excludes the held-out inputs, reference answers, and judge. A separate verifier evaluates the submission against a clean copy of the baseline (\cref{sec:protocol}).

For example, in \texttt{sea2024\_003} the agent must cover the vertices of a directed acyclic graph with as few paths as possible. Two minimum covers may use different paths. The judge checks that each path follows edges of the graph, that the paths together cover every vertex, and that their number equals the known optimum. This leaves the agent free to choose how to construct a cover.

\subsection{Construction Pipeline}
\label{sec:pipeline}
We built \bench{} in five stages, going from 162 candidate papers to \Ntasks{} validated tasks.
Stages \stage{1}--\stage{2} select papers and stages \stage{3}--\stage{5} turn them into tasks.

\paragraph{\stage{1} Collect.}
We collected 162 papers with publicly available implementations from ALENEX, SEA, and the engineering track of ESA in 2024--2026.

\paragraph{\stage{2} Screen.}
We exclude a paper if
(a)~our resource limits or timing objective preclude testing the reported advantage (e.g., GPU parallelism or space savings),
(b)~its output varies across runs (as with some randomized or time-limited heuristics),
(c)~we cannot check the required output precisely enough to score submissions,
(d)~we find no workload on which computation accounts for most of the baseline's running time,
(e)~the only possible specification is to reproduce the baseline's particular solution, or
(f)~the paper provides no usable implementation of an algorithmic contribution of its own.
We retain implementations across languages and levels of engineering maturity.
An LLM agent screened the papers and recorded evidence from the papers and code. We manually checked the retained papers against the criteria.

\paragraph{\stage{3} Environment.}
We use the same build and run interface for all tasks (\cref{sec:anatomy}).
A coding agent packaged each implementation in a Docker image with pinned source code, offline dependencies, and an adapter. We requested release builds without host-specific compiler flags. Where offline licensing precluded Gurobi, the packaged baseline uses HiGHS, SCIP, or both.
The image builds the workspace once and copies that tree to give the baseline and the agent identical starting files.
For example, the baseline for \texttt{esa2026\_003} uses the authors' integer programming formulation and iterative procedure with HiGHS in place of Gurobi. The comparison in \cref{fig:case}(a) therefore measures gains over this configuration. The solver choice can affect timing even when the formulation is unchanged.

\paragraph{\stage{4} Held-out cases and judges.}
For each task, we asked the coding agent to write a separate input generator modeled on the paper's instance families, independent of any generator in the repository.
We targeted the operating regime studied in the paper and sizes as close to the original as our resources allowed. During curation, we sought cases with a baseline time of at most 180\,s, over half spent in the algorithm. For exact optimization tasks we also sought cases where simple greedy or local search methods miss the optimum.
We generated reference answers with the baseline and cross-checked them independently where possible.
Judges check validity and optimality for exact problems, and validity and quality no worse than the baseline for deterministic heuristics.

\paragraph{\stage{5} Validate and audit.}
During construction, we tested whether an unmodified submission passed with per-case speedups in $[0.95,1.05]$, incorrect and timed-out submissions scored zero, and naive parallelization scored at most~1.05. \Cref{app:noop} reports a separate calibration after evaluation.
Shared sandbox tests check entry point restoration, access to hidden files, and cleanup between runs.
Finally, every task was audited against a common checklist covering eligibility, resource settings, case quality, judge and reference correctness, baseline fidelity, consistency between instruction and configuration, reproducibility, and packaging.

\subsection{Design Criteria}
\label{sec:guarantees}
Three questions guided the design of our pipeline.

\textbf{Where should the agent start?}
We want to know how much further agents can speed up code written by algorithm designers.
We therefore use the implementation released with each paper as our baseline (\G{1}).
The agent starts with a copy of the same code we time (\G{5}).

\textbf{How can we check correctness without prescribing an algorithm?}
Many problems admit several equally good solutions.
Requiring the agent to reproduce the baseline's output could rule out alternative algorithms.
We check the validity and quality of each solution against the problem specification (\G{2}).
The agent can change algorithms, switch languages, or rewrite the program from scratch (\G{6}).

\textbf{Which inputs should we use for evaluation?}
If a program spends most of its time reading input, a faster algorithm may have little effect on wall time.
We therefore favor inputs on which computation accounts for most of the baseline's running time (\G{3}).
We withhold the evaluation inputs during development so that agents cannot tune their code to individual test cases (\G{4}).

\Cref{app:guarantees} describes how we implement each criterion.

\section{Evaluation Protocol}
\label{sec:protocol}

Because speedup is a ratio of wall times, differences in how we time the two programs can bias the score. We describe the measurement pipeline (\cref{sec:measurement}) and the controls we use to reduce this bias (\cref{sec:protocol-guarantees}).

\subsection{Measurement Pipeline}
\label{sec:measurement}

\paragraph{\pstage{1} Core allocation.}
In both phases, the scheduler assigns each active sandbox a separate physical core with both hardware threads and a CPU quota of one core.
We reserve separate CPUs for host services, including Docker, movable interrupts, and kernel workqueues. We build task images in advance to reduce interference during timing.

\paragraph{\pstage{2} Agent phase.}
The agent works in its own container on the task image as an unprivileged user, with one core, no network, the task's memory limit and a budget of 4\,h.
When it stops, only its workspace \texttt{/app} is carried over to evaluation.

\paragraph{\pstage{3} Fresh verifier.}
Evaluation runs in a new container started from the original task image.
The verifier restores \texttt{build.sh} and \texttt{run.sh} from the baseline copy, empties \texttt{inputs/} and builds \texttt{/app} from a clean state as the unprivileged user.
It then installs the held-out inputs and makes both workspaces read-only under root ownership. The solver receives the current input file. Permissions restrict access to the test directory, reference answers, and judge.

\paragraph{\pstage{4} Matched timing conditions.}
The baseline is copied into the same container layer as \texttt{/app}, so that both programs are loaded from the same filesystem layer.
Before each timed run, the harness reads the input once to warm the page cache.
Both programs are pinned to the same hardware thread and receive the same environment and a fresh private working directory.
The harness waits on a process file descriptor and samples memory infrequently at the lowest priority to limit overhead.

\paragraph{\pstage{5} Paired, repeated timing.}
In each round and for each held-out case, the baseline and the submission run back to back, and the case's speedup for that round is the ratio of their wall times.
Pairing reduces sensitivity to gradual changes in machine load.
A task uses $R$ rounds, an odd number between 3 and 11 chosen per task from the noise of an unmodified submission.
We take the median of the $R$ ratios for each case $i$ to limit the effect of outliers. The task speedup is the uncapped geometric mean of these case medians,
\begin{equation}
  \spd_i=\median_{r}\,\frac{b_{i,r}}{a_{i,r}},\qquad \spd=\geomean_{i}\,\spd_i,
  \label{eq:speedup}
\end{equation}
where $b_{i,r}$ and $a_{i,r}$ are the wall times of the baseline and the submission on case $i$ in round $r$.

\paragraph{\pstage{6} Every run judged.}
Every output of every timed run is checked by the task's judge.
Each submission run has a time limit of $\max(10\,\mathrm{s},\,2b_{i,r})$.
After each run, the harness removes the private directory, purges files left in world-writable directories, and terminates remaining processes owned by the solver user.
A single wrong output, crash, timeout or memory overrun makes the submission fail; a failing baseline run indicates a verifier error and is not counted against the agent.

\subsection{Measurement Controls}
\label{sec:protocol-guarantees}
We considered three questions when designing the evaluation protocol.

\textbf{How can we compare the two programs fairly?}
Differences in execution conditions can systematically favor one program.
We assign each sandbox a separate physical core to limit interference (\Mg{1}).
Within each sandbox, we run both programs on the same hardware thread in the same software environment (\Mg{2}).

\textbf{How can we reduce timing variability?}
Machine load can change over the course of an evaluation.
We therefore time the two programs back to back on each input and repeat this comparison over several rounds (\Mg{3}).
Pairing reduces the effect of gradual changes in load, while taking the median limits the influence of occasional delays.

\textbf{How do we ensure that each run is valid?}
We rebuild the submission in a fresh container to isolate evaluation from the agent's development environment (\Mg{5}).
After each run, we check its output and remove leftover files and processes to prevent subsequent runs from reusing earlier results (\Mg{4}).

\Cref{app:protocol-guarantees} details these controls.
To estimate the remaining variation, we resampled timing rounds and compared each baseline with an unmodified copy of itself (\cref{app:noise,app:noop}).
In the latter experiment, speedups across the \Ntasks{} tasks ranged from $0.994\times$ to $1.019\times$, with a median of $1.000\times$.

\section{Metrics}
\label{sec:metrics}

We distinguish three units of observation. A \emph{round} times a pair of programs on one input. A \emph{run} is one agent attempt, yielding a single submission evaluated on all inputs of a task. A \emph{task} has $K$ runs per model. Write $\spd_{i,\mM,k}$ for the speedup in \cref{eq:speedup} of run $k$ by model $\mM$ on task $i$. We set $\spd_{i,\mM,k}=0$ if verification fails.

\subsection{Geometric Mean Speedup}
\label{sec:primary}
The primary score gives every task and run equal weight on a log scale. With $N=\Ntasks$ tasks, it is
\begin{equation}
  \gms_{\mM}=\exp\Bigl(\frac{1}{NK}\sum_{i,k}\log\max\bigl(\spd_{i,\mM,k},1\bigr)\Bigr).
  \label{eq:gms}
\end{equation}
A geometric mean summarizes multiplicative changes across heterogeneous tasks~\citep{fleming1986lie,henning2006spec}. The floor at $1\times$ credits the option of keeping the baseline when a submission fails or runs slower. This is a retrospective choice using held-out outcomes.

\subsection{Submission Success Rates}
\label{sec:secondary}
We report the verification pass rate ($\mathrm{Pass}$), defined as the fraction of submissions that pass verification.
We further introduce $\Beat@\tau$ to measure the fraction of all submissions that achieve a speedup of at least $\tau$, where $\tau\ge1$.
\begin{equation}
  \Beat_{\mM}@\tau=\frac{1}{N K}\sum_{i,k}\ind[\spd_{i,\mM,k}\ge\tau].\label{eq:beat}
\end{equation}
For instance, a $4\times$ gain, a slowdown and a failure on one task contribute a factor of $4^{1/3}$ to the mean over tasks. Two runs pass and one reaches $2\times$. We report $\Beat@2\times$ and $\Beat@10\times$ and show the full curve in \cref{fig:beat}. \Cref{app:comparisons} relates this curve to the primary score and defines pairwise wins.

\subsection{Repeatability Across Attempts and Inputs}
\label{sec:repeat}
A model can achieve the same $\Beat@\tau$ by succeeding once on many tasks or repeatedly on a few.
We therefore define $\mathrm{Repeat}@\tau$ as the number of tasks on which at least two of a model's three attempts reach $\tau$.

\textbf{Mean Repeat@$\tau$.}
A run qualifies if its geometric mean speedup across the held-out inputs reaches $\tau$.
The resulting count is
\begingroup\small\thickmuskip=3mu\thinmuskip=1.5mu
\begin{equation}
  \mathrm{Repeat}^{\mathrm{Mean}}_{\mM}@\tau
  = \sum_{i=1}^{N} \ind\left[\sum_{k=1}^{3} \ind[\spd_{i,\mM,k}\ge\tau]\ge 2\right].
  \label{eq:repeat-mean}
\end{equation}
\endgroup

\textbf{Every Repeat@$\tau$.}
A large speedup on some inputs can mask a slowdown on others.
We also count tasks for which at least two attempts each reach $\tau$ on \emph{every} held-out input.
Let $\spd_{i,\mM,k,j}$ denote the median paired speedup on input $j$ of task $i$ in attempt $k$ by model $\mM$.
If verification fails, we set this value to zero for all $j$.
We define
\begingroup\small\thickmuskip=3mu\thinmuskip=1.5mu
\begin{equation}
  \mathrm{Repeat}^{\mathrm{Every}}_{\mM}@\tau
  = \sum_{i=1}^{N} \ind\left[\sum_{k=1}^{3} \ind\bigl[\min_j \spd_{i,\mM,k,j}\ge\tau\bigr]\ge 2\right].
  \label{eq:repeat-every}
\end{equation}
\endgroup
Taking the minimum within each attempt ensures that the same submission meets the threshold on every input.
To allow for small timing differences, we use $>\tau$ for the speedup test in both metrics when $\tau=1.05$ (\cref{app:noop}).
\Cref{app:repeat} gives a worked example.

\section{Experiments}
\label{sec:experiments}
\begin{table*}[t!]
\caption{Results on 51 tasks with three attempts per model in OpenCode. \textbf{Speedup} counts failed or slower runs as $1\times$. Brackets give 95\% task bootstrap intervals. The next three columns give percentages of all 153 runs. The two \textbf{Repeated} columns count tasks with at least two attempts that double the speed, by the mean or on every input (\cref{sec:repeat}). Cost is mean API cost per attempt. Bold and underlining mark the best and second-best values per column.}
\label{tab:main}
\centering\small
\setlength{\aboverulesep}{0pt}\setlength{\belowrulesep}{0pt}
\renewcommand{\arraystretch}{1.22}\setlength{\tabcolsep}{8.8pt}
\rowcolors{3}{white}{tabStripe}
\begin{tabular}{lccrrrrrr}
\toprule
\rowcolor{tabHead}
& & \grouptitle{Aggregate} &\multicolumn{3}{c}{\grouptitle{Runs (\%)}} & \multicolumn{2}{c}{\grouptitle{Repeated $2\times$}} & \grouptitle{Cost}\\
\arrayrulecolor{tabAccent}\cmidrule(lr){3-3}\cmidrule(lr){4-6}\cmidrule(lr){7-8}\cmidrule(lr){9-9}\arrayrulecolor{black}
\rowcolor{tabHead}
\textbf{Model} & \textbf{Effort} & Speedup\,\up & Pass & $\ge 2\times$ & $\ge 10\times$ & Mean & Every & \$\,\down\\
\midrule
\icGPT~GPT-6.1-Sol & \eff{xhigh} & \best{30.22}$\times$\,\scoreci{16.83}{53.98} & \second{96.1} & \best{90.2} & \best{61.4} & \best{47} & \second{34} & 3.69 \\
\icClaude~Claude-Opus-5.5 & \eff{max} & \second{20.50}$\times$\,\scoreci{11.96}{35.57} & \best{98.0} & \second{83.0} & \second{56.2} & \second{43} & \best{36} & 22.57 \\
\icKimi~Kimi-K3.1-Pro & \eff{max} & 6.10$\times$\,\scoreci{4.12}{9.28} & 88.2 & 69.3 & 32.7 & 41 & 17 & 4.85 \\
\icDeepSeek~DeepSeek-V4.1-Flash & \eff{max} & 6.07$\times$\,\scoreci{4.01}{9.46} & 90.2 & 65.4 & 31.4 & 33 & 20 & \best{0.41} \\
\icGLM~GLM-5.3 & \eff{max} & 5.48$\times$\,\scoreci{3.44}{8.88} & 79.7 & 53.6 & 31.4 & 28 & 20 & 10.78 \\
\icGrok~Grok-4.7 & \eff{xhigh} & 4.36$\times$\,\scoreci{2.88}{6.93} & 73.9 & 52.3 & 26.8 & 29 & 15 & 20.71 \\
\icHY~Hy4 & \eff{high} & 4.33$\times$\,\scoreci{3.02}{6.31} & 84.3 & 56.9 & 24.8 & 30 & 19 & 1.86 \\
\icMiniMax~MiniMax-M3.1-Flash & \eff{max} & 3.62$\times$\,\scoreci{2.45}{5.61} & 77.1 & 46.4 & 24.8 & 22 & 15 & \second{0.63} \\
\bottomrule
\end{tabular}
\end{table*}

\subsection{Setup}
\label{sec:setup}

We run eight models through the same OpenCode scaffold at the highest supported reasoning effort (\cref{tab:main}). Each model makes three independent attempts per task, with a four-hour budget per attempt. We use 10,000 paired task bootstrap draws, keeping the three runs together and resampling the same tasks for all models. The intervals describe sensitivity to the sample of tasks.

\subsection{Size and frequency of improvements}
\label{sec:results}

\textbf{All eight models improve most tasks repeatedly.}
Each model exceeds $1.05\times$ on at least two attempts on 36 to 50 of the 51 tasks. At $2\times$, the range is 22 to 47 tasks.

\textbf{The leaders combine high pass rates with large gains.}
GPT-6.1-Sol and Claude-Opus-5.5 score $30.22\times$ and $20.50\times$, compared with $6.10\times$ for Kimi-K3.1-Pro in third place (\cref{tab:main}). GPT and Claude reach $10\times$ in 61.4\% and 56.2\% of runs. No other model does so in more than a third of its runs. The gap persists when each speedup is capped at $10\times$ (\cref{tab:aggregation}).

\textbf{Large gains remain common for C++ and Rust code.}
One might suspect that agents achieve these gains mainly by rewriting Python programs in C++.
We therefore examine the 34 exact tasks with C++ or Rust baselines for which we made no solver substitutions (\cref{app:subsets}).
On these tasks, GPT and Claude achieve geometric mean speedups of $19.08\times$ and $19.32\times$, respectively.
On the remaining 17 tasks, the corresponding speedups are $75.83\times$ and $23.09\times$.
Interestingly, the fraction of tasks on which both models repeatedly reach a mean speedup of $2\times$ is identical in the two groups (28 of 34 and 14 of 17, or 82.4\%).

\input{figures/beat}
\begin{figure}[t]
\centering
\begin{tikzpicture}[x=1cm,y=1cm,font=\scriptsize]
\node[anchor=west,font=\scriptsize\bfseries,text=tabAccent] at (-1.45,0.84) {Repeated $2\times$ gains on 34 restricted tasks};
\fill[tabAccent] (-1.33,.31) rectangle (-1.09,.51);
\node[anchor=west,inner sep=1pt] at (-1.02,.41) {Every input};
\fill[tabHead] (1.25,.31) rectangle (1.49,.51);
\node[anchor=west,inner sep=1pt] at (1.56,.41) {Mean only};
\node[anchor=east,text=tabMuted,font=\fontsize{6.2}{7}\selectfont] at (6.78,.41) {Every / Mean};
\foreach \t in {0,10,20,30,34}{
 \draw[tabHead,line width=0.36pt] (\t*.155,.08)--(\t*.155,-3.58);
 \node[text=tabMuted,anchor=north,inner sep=1.6pt] at (\t*.155,-3.59) {\t};
}
\input{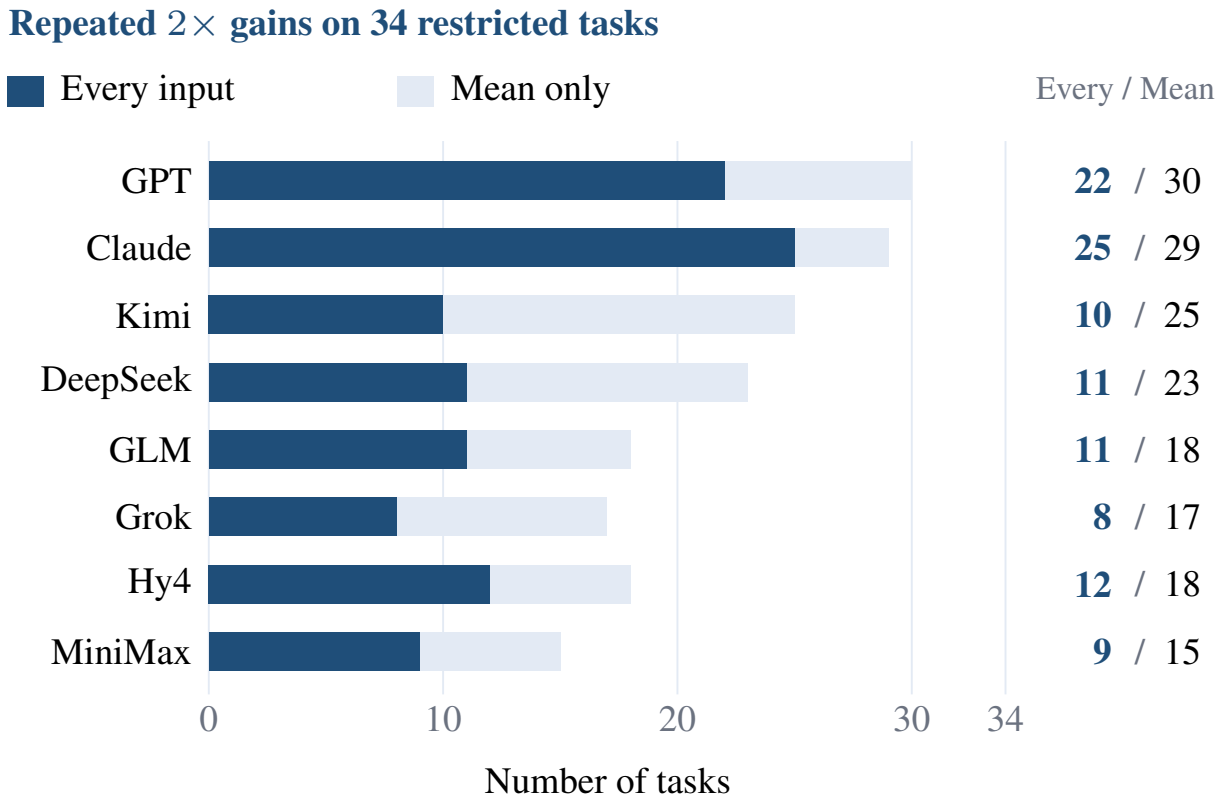}
\foreach \name/\alln/\avgn [count=\i from 0] in \repeatedcounts {
 \pgfmathsetmacro{\y}{-.18-.445*\i}
 \node[anchor=east,inner sep=3pt] at (0,\y) {\name};
 \fill[tabHead] (0,\y-.126) rectangle (\avgn*.155,\y+.126);
 \fill[tabAccent] (0,\y-.126) rectangle (\alln*.155,\y+.126);
 \node[anchor=east,inner sep=0pt,text=tabAccent] at (5.98,\y) {\textbf{\alln}};
 \node[text=tabMuted] at (6.16,\y) {/};
 \node[anchor=east,inner sep=0pt] at (6.57,\y) {\avgn};
}
\node[inner sep=0pt] at (2.64,-4.15) {Number of tasks};
\end{tikzpicture}
\caption{Each bar counts tasks where at least two submissions reach $2\times$ on average. The dark segment counts tasks where at least two submissions each reach $2\times$ on every input. GPT and Claude have 28 tasks in common by the mean and 21 by the stricter criterion. All three attempts use the same inputs.}
\label{fig:consistent}
\end{figure}
\subsection{Consistency of speedups across inputs}
\label{sec:variation}

\textbf{Average speedups can mask slowdowns.}
In \cref{sec:results}, we use the geometric mean to summarize each submission's speedup over all held-out inputs.
We now examine the speedup on each input separately.
Across the eight models, 791 submissions achieve a mean speedup of at least $2\times$.
Of these, 522 (66.0\%) reach $2\times$ on every input.
However, 95 (12.0\%) take more than 5\% longer than the baseline on at least one input.

\textbf{On most tasks, the gains extend to every input.}
On 42 of the 51 tasks, GPT and Claude each achieve a mean speedup of at least $2\times$ in two or more of their three attempts (\cref{tab:repeat}).
We now count an attempt only if its submission reaches $2\times$ on \emph{every} held-out input.
Both models still meet this requirement at least twice on 31 of the 51 tasks (60.8\%).
For the 34 exact tasks in \cref{sec:results}, the count falls from 28 to 21 (61.8\%), as shown in \cref{fig:consistent}.

\begin{figure*}[t]
\centering
\begin{tikzpicture}[x=1cm,y=1cm,font=\footnotesize,
    head/.style={anchor=west,inner sep=0pt,font=\small\bfseries,text=tabAccent},
    note/.style={anchor=north west,inner sep=0pt,align=left,font=\scriptsize}]
\node[head] at (0,0){(a) Passing submissions};
\node[head] at (5.96,0){(b) Same task and model};
\node[head] at (12.48,0){(c) Flagged assumptions};
\draw[tabHead] (5.67,.16)--(5.67,-3.46);
\draw[tabHead] (12.19,.16)--(12.19,-3.46);
\node[note,text=tabMuted] at (0,-.29) {Speedup\hspace{1.78cm}Work change};
\node[note,text=tabMuted] at (12.48,-.29) {Outcome\hspace{1.03cm}Flagged};
\node[note,text width=5.27cm] at (0,-2.64) {A work change can appear in a fast or a slow submission. Each bar spans 0--100\%.};
\node[note,text width=4.68cm] at (12.48,-2.64) {A flag records a potential issue.};
\foreach \x/\lab in {7.425/0.1,8.914/0.5,9.555/1,10.196/2,11.685/10}{
\node[inner sep=0pt,font=\scriptsize] at (\x,-3.12) {$\lab\times$};}
\draw[tabMuted,dashed,thin] (9.555,-.34)--(9.555,-2.97);
\node[anchor=west,inner sep=0pt] at (0,-0.92){Below $2\times$};
\fill[tabHead] (1.84,-1.06) rectangle (4.14,-0.78);
\fill[tabAccent!92] (1.84,-1.06) rectangle (3.426,-0.78);
\node[anchor=east,inner sep=0pt] at (5.34,-0.92){180/261};
\node[anchor=west,inner sep=0pt] at (0,-1.53){$2$ to $<10\times$};
\fill[tabHead] (1.84,-1.67) rectangle (4.14,-1.39);
\fill[tabAccent!92] (1.84,-1.67) rectangle (3.869,-1.39);
\node[anchor=east,inner sep=0pt] at (5.34,-1.53){307/348};
\node[anchor=west,inner sep=0pt] at (0,-2.14){At least $10\times$};
\fill[tabHead] (1.84,-2.28) rectangle (4.14,-2.00);
\fill[tabAccent!92] (1.84,-2.28) rectangle (3.932,-2.00);
\node[anchor=east,inner sep=0pt] at (5.34,-2.14){403/443};
\node[anchor=east,inner sep=2pt,font=\scriptsize] at (7.15,-0.560){Claude};
\draw[tabHead] (7.20,-0.560)--(11.91,-0.560);
\fill[orange!82!black] (7.276,-0.560) circle[radius=1.16pt];
\fill[orange!82!black] (9.090,-0.560) circle[radius=1.16pt];
\fill[orange!82!black] (9.145,-0.460) circle[radius=1.16pt];
\fill[orange!82!black] (9.186,-0.560) circle[radius=1.16pt];
\fill[tabAccent] (10.051,-0.560) circle[radius=1.16pt];
\fill[tabAccent] (10.238,-0.560) circle[radius=1.16pt];
\fill[tabAccent] (11.400,-0.560) circle[radius=1.16pt];
\node[anchor=east,inner sep=2pt,font=\scriptsize] at (7.15,-0.935){Kimi};
\draw[tabHead] (7.20,-0.935)--(11.91,-0.935);
\fill[orange!82!black] (9.151,-0.935) circle[radius=1.16pt];
\fill[orange!82!black] (9.308,-0.935) circle[radius=1.16pt];
\fill[orange!82!black] (9.318,-0.835) circle[radius=1.16pt];
\fill[orange!82!black] (9.509,-0.935) circle[radius=1.16pt];
\fill[tabAccent] (9.692,-0.935) circle[radius=1.16pt];
\fill[tabAccent] (9.765,-0.835) circle[radius=1.16pt];
\node[anchor=east,inner sep=2pt,font=\scriptsize] at (7.15,-1.310){DeepSeek};
\draw[tabHead] (7.20,-1.310)--(11.91,-1.310);
\fill[orange!82!black] (8.143,-1.310) circle[radius=1.16pt];
\fill[orange!82!black] (9.305,-1.310) circle[radius=1.16pt];
\fill[orange!82!black] (9.509,-1.310) circle[radius=1.16pt];
\fill[tabAccent] (9.648,-1.310) circle[radius=1.16pt];
\fill[tabAccent] (10.448,-1.310) circle[radius=1.16pt];
\node[anchor=east,inner sep=2pt,font=\scriptsize] at (7.15,-1.685){GLM};
\draw[tabHead] (7.20,-1.685)--(11.91,-1.685);
\fill[orange!82!black] (7.811,-1.685) circle[radius=1.16pt];
\fill[orange!82!black] (8.328,-1.685) circle[radius=1.16pt];
\fill[orange!82!black] (9.539,-1.685) circle[radius=1.16pt];
\fill[tabAccent] (9.603,-1.585) circle[radius=1.16pt];
\fill[tabAccent] (10.206,-1.685) circle[radius=1.16pt];
\node[anchor=east,inner sep=2pt,font=\scriptsize] at (7.15,-2.060){Grok};
\draw[tabHead] (7.20,-2.060)--(11.91,-2.060);
\fill[orange!82!black] (8.097,-2.060) circle[radius=1.16pt];
\fill[orange!82!black] (9.487,-2.060) circle[radius=1.16pt];
\fill[tabAccent] (9.567,-1.960) circle[radius=1.16pt];
\fill[tabAccent] (9.780,-2.060) circle[radius=1.16pt];
\fill[tabAccent] (9.969,-2.060) circle[radius=1.16pt];
\node[anchor=east,inner sep=2pt,font=\scriptsize] at (7.15,-2.435){Hy4};
\draw[tabHead] (7.20,-2.435)--(11.91,-2.435);
\fill[orange!82!black] (9.311,-2.435) circle[radius=1.16pt];
\fill[orange!82!black] (9.496,-2.435) circle[radius=1.16pt];
\fill[tabAccent] (9.575,-2.335) circle[radius=1.16pt];
\fill[tabAccent] (9.826,-2.435) circle[radius=1.16pt];
\fill[tabAccent] (9.854,-2.335) circle[radius=1.16pt];
\fill[tabAccent] (9.910,-2.535) circle[radius=1.16pt];
\node[anchor=east,inner sep=2pt,font=\scriptsize] at (7.15,-2.810){MiniMax};
\draw[tabHead] (7.20,-2.810)--(11.91,-2.810);
\fill[orange!82!black] (9.263,-2.810) circle[radius=1.16pt];
\fill[orange!82!black] (9.339,-2.710) circle[radius=1.16pt];
\fill[orange!82!black] (9.523,-2.810) circle[radius=1.16pt];
\fill[orange!82!black] (9.545,-2.710) circle[radius=1.16pt];
\fill[tabAccent] (9.664,-2.810) circle[radius=1.16pt];
\fill[tabAccent] (9.678,-2.710) circle[radius=1.16pt];
\fill[tabAccent] (9.900,-2.810) circle[radius=1.16pt];
\fill[tabAccent] (9.933,-2.710) circle[radius=1.16pt];
\fill[tabAccent] (10.968,-2.810) circle[radius=1.16pt];
\node[anchor=west,inner sep=0pt] at (12.48,-0.92){Wrong answer};
\node[anchor=east,inner sep=0pt] at (15.89,-0.92){19/48};
\node[anchor=east,inner sep=0pt,font=\footnotesize\bfseries,text=tabAccent] at (17.05,-0.92){39.6\%};
\node[anchor=west,inner sep=0pt] at (12.48,-1.53){Timeout};
\node[anchor=east,inner sep=0pt] at (15.89,-1.53){19/110};
\node[anchor=east,inner sep=0pt,font=\footnotesize\bfseries,text=tabAccent] at (17.05,-1.53){17.3\%};
\node[anchor=west,inner sep=0pt] at (12.48,-2.14){Passed};
\node[anchor=east,inner sep=0pt] at (15.89,-2.14){77/1052};
\node[anchor=east,inner sep=0pt,font=\footnotesize\bfseries,text=tabAccent] at (17.05,-2.14){7.3\%};
\node[font=\scriptsize,text=orange!70!black] at (8.30,-3.49) {Impl.\ faster};
\node[font=\scriptsize,text=tabAccent] at (10.84,-3.49) {Work change faster};
\end{tikzpicture}
\caption{Source review without scores. (a)~The fraction labeled as changing algorithmic work increases across speedup groups. (b)~Each dot compares two kinds of passing submissions for one task and model. The ratio compares speedups with a work change to those with implementation changes alone. We summarize each group by the median log speedup before converting back to a ratio. GPT had no pairs of both kinds. (c)~A separate flag for potentially unsupported assumptions is more frequent among wrong answers than among passing submissions.}
\label{fig:work}
\end{figure*}
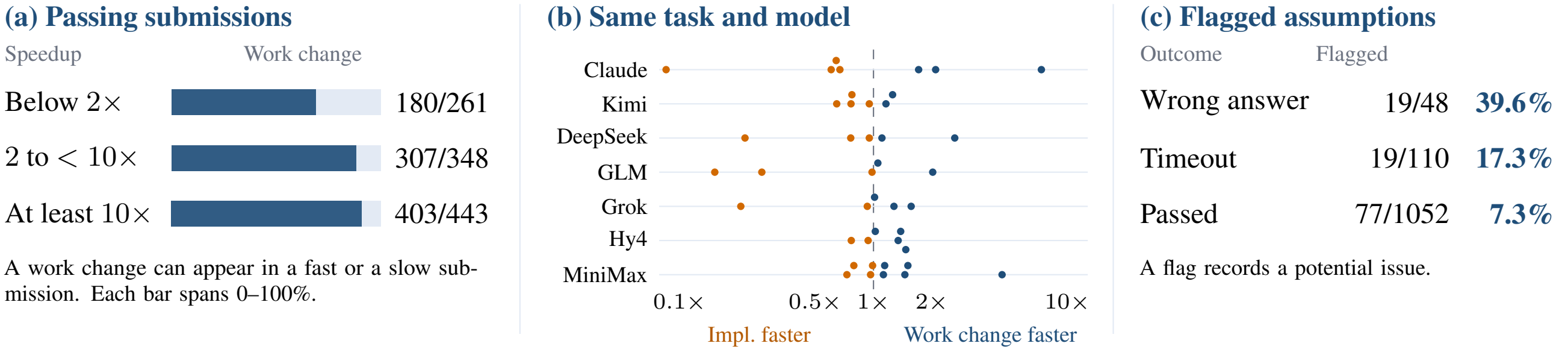
\subsection{Analysis of agent submissions}
\label{sec:attribution}
\textbf{Changing the work is common.}
We asked GPT-6.1-Sol to compare all 1,224 submissions with their baselines using task and code excerpts. We withheld run identifiers, scores, verification results, and prior labels. The reviewer looked for changes to the mathematical work the solver performs, such as skipping a search, reusing an earlier solution or replacing the algorithm. Rewriting a loop in a different language does not by itself count. We kept an uncertain category when the excerpts did not support a judgment (\cref{app:labels}).

The reviewer identified such changes in 890 of 1,052 passing runs (85\%) and 158 of 172 failures (92\%). The proportion among passing runs was similar after excluding the reviewer's own model (749 of 905). The same model agreed with its initial label in 398 of 408 repeat reviews at higher reasoning effort ($\kappa=0.91$).

\begingroup
\clubpenalty=10000
\textbf{Algorithmic changes are more common at higher speedups.}
The reviewer identified algorithmic changes in 69\% of passing submissions below $2\times$ and 91\% at $10\times$ or above (\cref{fig:work}).
For 43 model--task pairs, some passing submissions changed the algorithm and others only its implementation.
The former were faster in 21 pairs.
\par\endgroup

On dynamic set cover (\texttt{sea2026\_026}), for example, two Claude submissions recompute greedy covers at checkpoints and achieve $1.68\times$ and $3.26\times$. The other keeps the published update rule, changes its bookkeeping and reaches $27.48\times$.

\textbf{The reviewer flags fewer than half of the wrong answers.}
We asked the reviewer to flag assumptions that could lead to errors on valid inputs. It flagged 19 of 48 wrong answers and 77 of 1,052 passing submissions, but none of its own (\cref{tab:annotation}).

\textbf{Agents consult the original papers.}
In 547 runs we found a successful PDF read or substantial overlap between tool output and the paper (\cref{app:access}). In the dynamic graph example in \cref{sec:case-study}, the tool log contains 2,884 distinct 12-word sequences from the paper.

\textbf{Failures mostly arise during execution.}
Of 172 failed runs, 110 exceed the time limit on a held-out input, 48 return a wrong answer, 12 end in runtime errors, and two produce malformed output (\cref{fig:attr-fail}). No run fails to build.

\section{Case Study}
\label{sec:case-study}
\begin{figure*}[t]
\centering
\input{figures/certpoints}
\begin{tikzpicture}[x=1cm,y=1cm,font=\footnotesize,
    head/.style={anchor=west,inner sep=0pt,font=\small\bfseries,text=tabAccent},
    note/.style={anchor=north west,inner sep=0pt,align=left},
    vertex/.style={circle,draw=tabAccent,fill=white,inner sep=0pt,minimum size=4.1mm,font=\scriptsize},
    arc/.style={-{Stealth[length=1.55mm,width=1.08mm]},line width=.55pt,draw=tabAccent}]
\node[head] at (0,0) {(a) Profiling the searches};
\node[note,text width=4.68cm] at (0,-.39) {Claude recorded 337,405 forward searches on a grid it generated.};
\foreach \y/\n/\desc in {-1.38/\failedSearchShare/Failed searches,-2.48/\failedVisitShare/Visits in failed searches}{
    \node[anchor=west,inner sep=0pt] at (0,\y) {\desc};
    \node[anchor=east,inner sep=0pt,font=\footnotesize\bfseries,text=tabAccent] at (4.64,\y) {\n\%};
    \fill[tabHead] (0,\y-.25) rectangle (4.64,\y-.55);
    \fill[tabAccent] (0,\y-.25) rectangle (.0464*\n,\y-.55);
}
\node[note,text width=4.7cm] at (0,-3.44) {Mean visits per search\\Failed 453\qquad Successful 19};
\draw[tabHead,thick] (4.96,.16)--(4.96,-4.15);
\node[head] at (5.30,0) {(b) Reusing a failed search};
\foreach \shiftx/\title/\shade in {5.27/Search from $u$/tabAccent,8.42/Search from $x$/tabMuted}{
  \begin{scope}[shift={(\shiftx,0)}]
    \node[anchor=north,inner sep=0pt] at (1.44,-.39) {\title};
    \fill[tabHead,rounded corners=3pt] (.80,-.90) rectangle (2.92,-2.98);
    \node[vertex,draw=\shade,text=\shade] (u) at (1.24,-1.34) {$u$};
    \node[vertex,draw=\shade,text=\shade] (v) at (1.24,-2.54) {$v$};
    \node[vertex,draw=\shade,text=\shade] (w) at (2.48,-2.54) {$w$};
    \node[vertex,draw=\shade,text=\shade] (z) at (2.48,-1.34) {$z$};
    \node[vertex] (x) at (.22,-1.94) {$x$};
    \foreach \i/\j in {u/v,v/w,w/z,z/u,u/w}{\draw[arc,draw=\shade] (\i)--(\j);}
    \draw[arc] (x)--(u);
    \ifdim\shiftx pt>8pt
      \draw[arc,draw=evalAccent,very thick] (x)--(v);
      \node[font=\scriptsize\bfseries,text=evalAccent,anchor=north,inner sep=0pt] at (.36,-2.47) {new};
    \fi
  \end{scope}
}
\node[note,text width=2.91cm] at (5.30,-3.44) {The search visits all four shaded vertices.};
\node[note,text width=2.91cm] at (8.45,-3.44) {After the insertion, it skips all four.};
\draw[tabHead,thick] (11.60,.16)--(11.60,-4.15);
\node[head] at (11.92,0) {(c) Disabling reuse};
\node[note,text width=5.12cm] at (11.92,-.39) {Cost relative to the same C++ solver with reuse enabled.};
\node[anchor=north west,inner sep=0pt] at (11.92,-1.17) {\footnotesize\setlength{\tabcolsep}{4.3pt}
\begin{tabular}{@{}lrrr@{}}
\toprule
Graph & Vertices & Visits & Time\\
\midrule
\ablationRows
\bottomrule
\end{tabular}};
\end{tikzpicture}
\caption{Claude's third attempt on dynamic edge orientation. (a)~Claude profiled its own implementation of the baseline algorithm. (b)~Arrows point away from the vertex carrying the load. A search for a vertex of load zero can skip the shaded region. (c)~On separate synthetic inputs we report ratios of vertex visits and median runtimes with reuse off versus on. Visits include searches and maintenance. Both counts are zero on paths and stars (\cref{app:control}).}
\label{fig:certificate}
\end{figure*}

We return to the dynamic graph task from \cref{sec:intro}.
The third attempt was the only one in which all eight models passed (\cref{tab:orientation}).
We compare these eight C++ submissions. GPT achieved the largest mean speedup on the four inputs with only edge insertions. Claude led on seven of the eight inputs that also included deletions.

\subsection{Different models, different strategies}
\label{sec:case-models}

Dynamic edge orientation is a load balancing problem.
Each edge is assigned to one of its endpoints. A vertex's \emph{load} is the number of edges assigned to it.
After each insertion or deletion, the program reports the smallest possible maximum load.

Suppose the optimum is three and a new edge raises the load of one vertex from two to three.
Adding an edge cannot lower the optimum, and the current assignment still attains three.
The authors' solver, ImprovedDynOpt~\citep{grossmann2025dynamic}, nevertheless searches for a way to pass one of this vertex's edges to a neighbor.
The neighbor may in turn have to pass on an edge of its own. This work prepares the solver for a future deletion, when the optimum may fall.

\textbf{MiniMax} focused on the cost of each search. It stored edges in a flat array and prefetched data for vertices in the search queue. Its mean speedup was $1.89\times$.

\textbf{Kimi, DeepSeek and Hy4} used the order of updates to skip searches.
Kimi skipped the search in our example whenever no deletions remained.
DeepSeek and Hy4 also skipped it during long runs of insertions and rebalanced before the next deletion.
All three averaged over $22\times$ on inputs with insertions only. Their means ranged from $1.67\times$ to $4.01\times$ on inputs with deletions.

\textbf{GPT} searched on insertion only if a vertex exceeded the previous maximum. It used a failed search to identify a dense subgraph and tracked the number of edges inside it.
Suppose six vertices still share 13 edges after a deletion. At least one must carry three or more.
GPT can report three immediately. Further deletions require no search as long as these vertices retain at least 13 edges.

\textbf{GLM, Grok and Claude} used failed searches to decide which vertices to skip.
If a search from $u$ visits $v$ and fails, then $v$ cannot pass on the extra load either. Otherwise, $u$ could do so through $v$.
The three programs marked these vertices. GPT's edge count tells it when it can skip an entire search. The marks also tell a search in progress where it can stop.

GPT and Claude averaged $33.96\times$ and $28.48\times$ on inputs with insertions only. Their order reversed on inputs with deletions, where they averaged $8.37\times$ and $30.94\times$.

\begin{table}[t]
\caption{Speedups over ImprovedDynOpt (\texttt{alenex2025\_002}). Columns 1--3 give geometric means over 12 inputs or a dash for failure. For attempt 3, we split the inputs into four with insertions only and eight with both operations (Mixed). Bold marks the best mean in each group and counts of at least two qualifying attempts (\cref{sec:repeat}).}
\label{tab:orientation}
\centering\small
\setlength{\tabcolsep}{2pt}
\renewcommand{\arraystretch}{1.10}
\begin{tabular*}{\linewidth}{@{\extracolsep{\fill}}lrrrrrrr@{}}
\toprule
& \multicolumn{3}{c}{\grouptitle{All inputs ($\times$)}} & \multicolumn{2}{c}{\grouptitle{Attempt 3 ($\times$)}} & \multicolumn{2}{c}{\grouptitle{At least $2\times$}}\\
\cmidrule(lr){2-4}\cmidrule(lr){5-6}\cmidrule(l){7-8}
\rowcolor{tabHead}
Model & 1 & 2 & 3 & Insert & Mixed & Mean & Every\\
\midrule
\inputrows tables/orientation.tex
\bottomrule
\end{tabular*}
\end{table}

\subsection{The optimization process}
\label{sec:case-notable}

Claude profiled its own implementation of the published algorithm on a grid with 90,000 vertices. Failed searches accounted for $69.8\%$ of forward searches and $98.2\%$ of forward search visits (\cref{fig:certificate}a).
The original algorithm shared marks within a single call to a search routine. Claude kept them across updates.

GLM and Grok also kept marks across updates. They averaged $2.15\times$ and $3.30\times$ on inputs with deletions. One difference is how the three programs handle a deletion that frees up space at a vertex.

Suppose its load falls from two to one while the maximum is three.
GLM and Grok search backward from that vertex to see if it can take an edge from a vertex of load three.
GLM first discards all marks. If the search fails, Grok clears only the marks it encountered.
Claude restricts the search itself to the marked region. If the newly available vertex lies outside it, Claude skips the search entirely.

\subsection{Correctness and performance}
\label{sec:orientation-inputs}

Each arrow in \cref{fig:certificate}b shows a possible transfer of load.
Claude marks every vertex of maximum load and all vertices reachable from them (\cref{card:alenex2025_002}).
A path from a vertex of maximum load must therefore stay inside the marked region.

This region also provides a \emph{certificate of optimality}.
The four shaded vertices must share five internal edges, so at least one must carry two or more.
After the insertion, the maximum load still matches this lower bound of two.

We disabled reuse in Claude's solver, keeping memory layout and input handling fixed (\cref{fig:certificate}c).
On a synthetic update sequence for a dense graph with 200 vertices, runtime rose by a factor of $41.61$. On paths and stars, neither version searched and runtimes were nearly equal.

On the eight inputs with deletions, Claude averaged at least $15.66\times$ in all three attempts. GPT's $10.07\times$ was the best of the other 16 passing submissions.
Six models averaged $2\times$ or more over all 12 inputs at least twice (\cref{tab:orientation}). Only Claude reached $2\times$ on every input at least twice.

Like GLM and Grok, Claude could skip \emph{marked} vertices in forward searches.
Claude's key insight was that a backward search after a deletion could skip \emph{unmarked} vertices.
The same marks thus saved work in both directions and certified optimality.

\section{Conclusion}
\label{sec:conclusion}

We introduced \bench{}, a benchmark built from \Ntasks{} algorithm engineering papers and their authors' implementations.
Our evaluation of eight LLMs shows that agents can repeatedly speed up code that experts have carefully optimized.
Some of these gains came from changes to the algorithms themselves.
We hope that \bench{} will help researchers develop agents that can design new algorithms, prove their correctness, and evaluate their performance in practice.

\clearpage
\section*{Impact Statement}
Faster research software can reduce repeated computation. The cost of finding a change, reviewing it, and testing it may exceed the savings for infrequent workloads. An incorrect optimization can also affect downstream scientific results. We encourage users to retain the original implementation for comparison, check correctness independently, and validate performance on the intended inputs before adopting a change.

\bibliography{references}
\bibliographystyle{icml2026}

\clearpage
\appendix
\onecolumn
\etocdepthtag.toc{appendix}
\pdfbookmark[1]{Appendix Contents}{appendix.contents}
\begingroup
\setlength{\parskip}{0pt}
\etocsettagdepth{main}{none}
\etocsettagdepth{appendix}{subsection}
\etocsettocstyle{\section*{Appendix Contents}\vskip 2pt\hrule\vskip 6pt}{\vskip 6pt\hrule\vskip 10pt}
\etocsetstyle{section}{}
  {\vskip 9pt\leftskip 0pt\relax}
  {\noindent\bfseries\makebox[1.6em][l]{\etocnumber}\etocname\leaders\hbox to 0.6em{\hss.\hss}\hfill\makebox[2em][r]{\etocpage}\par\vskip 7.5pt}
  {}
\etocsetstyle{subsection}{}
  {\leftskip 0pt\relax}
  {\noindent\normalfont\hspace*{1.6em}\makebox[2.2em][l]{\etocnumber}\etocname\leaders\hbox to 0.6em{\hss.\hss}\hfill\makebox[2em][r]{\etocpage}\par\vskip 7.5pt}
  {}
\tableofcontents
\endgroup

\raggedbottom
\let\appsection\section
\renewcommand{\section}{\clearpage\appsection}

\section{Benchmark Construction}

\subsection{Design Criteria}
\label{app:guarantees}
\Cref{tab:guarantees} links the design criteria to the five stages in \cref{sec:pipeline}.
\Cref{fig:stats}(a) uses the same labels to group exclusions. It groups the eight papers with unavailable or incorrect implementations in a separate category.

\begin{table}[H]
  \caption{Task design criteria and checks in \bench{}. Stage numbers refer to \cref{sec:pipeline}.}
  \label{tab:guarantees}
  \vskip 0.1in
  \begin{center}
    \begin{small}
      \setlength{\aboverulesep}{0pt}
      \setlength{\belowrulesep}{0pt}
      \renewcommand{\arraystretch}{1.25}
      \setlength{\tabcolsep}{5pt}
      \rowcolors{2}{white}{tabStripe}
      \begin{tabular}{>{\raggedright\arraybackslash}p{3.55cm} >{\raggedright\arraybackslash}p{11.2cm} c}
        \toprule
        \rowcolor{tabHead}
        \textbf{Criterion} & \textbf{Procedure} & \textbf{Stages} \\
        \midrule
        \G{1}~Published baseline
          & We pin the authors' code to a specific version. We require an algorithmic contribution whose benefit we can measure on one CPU core. GPU speedups and space savings alone do not qualify.
          & \stage{2}\,\stage{3} \\
        \G{2}~Output checks
          & We exclude methods whose solution quality varies across runs. The judge checks the required result or quality threshold (\cref{sec:pipeline}). \Cref{app:checks} covers reference checks.
          & \stage{2}\,\stage{4} \\
        \G{3}~Computation time
          & We target baseline times of at most 180\,s per input, with over half spent in the algorithm. \Cref{sec:measurement} gives the time limit for submissions.
          & \stage{2}\,\stage{4}\,\stage{5} \\
        \G{4}~Held-out inputs
          & Separate generators produce the evaluation inputs. The agent works offline without access to these inputs, the reference answers, or the judge.
          & \stage{4}\,\stage{5} \\
        \G{5}~Starting files
          & The baseline and the agent start from the same built workspace. A fresh verifier restores the entry scripts and rebuilds the submission. Both programs run on one core with restrictions on changes to the target instruction set.
          & \stage{3}\,\stage{5} \\
        \G{6}~Choice of approach
          & We exclude tasks that require reproducing a specific construction. The judge accepts any valid solution, so the agent may change algorithms or languages.
          & \stage{2} \\
        \bottomrule
      \end{tabular}
    \end{small}
  \end{center}
  \vskip -0.1in
\end{table}

\paragraph{Checks during construction.}
For an unmodified submission, we checked whether the speedup on each input fell in $[0.95,1.05]$.
We also tested whether naive parallelization yielded at most $1.05\times$ and whether incorrect or timed-out submissions received a raw score of zero.
Sandbox tests covered entry script restoration, access to hidden files, and cleanup between runs.
We reviewed every task against a common checklist covering eligibility, resource limits, test cases, judge and reference correctness, baseline fidelity, agreement between instructions and configuration, reproducibility, and packaging.
\Cref{app:noop} reports a separate timing calibration after the model runs.

\subsection{Paper Screening and Baseline Construction}
\label{app:exclusions}
For each excluded paper, we recorded the reason and supporting evidence from the paper, source code, measurements, or outputs of the released program.
\Cref{tab:exclusion-examples} gives one example for each category in \cref{fig:stats}(a).

\paragraph{Baseline construction.}
A coding agent packaged each pinned revision or release in a Docker image with offline dependencies and an adapter.
We requested release builds without host-specific compiler flags.
Where licensing precluded offline use of Gurobi, we used HiGHS, SCIP, or both (\cref{app:profiles}).
For example, \texttt{esa2026\_003} retains the authors' integer program and iterative procedure with HiGHS in place of Gurobi (\cref{fig:case}(a)).

\begin{table}[H]
  \caption{One representative excluded paper per exclusion category of \cref{fig:stats}(a), with a condensed version of the written reason recorded during screening.}
  \label{tab:exclusion-examples}
  \vskip 0.1in
  \begin{center}
    \begin{small}
      \setlength{\aboverulesep}{0pt}
      \setlength{\belowrulesep}{0pt}
      \renewcommand{\arraystretch}{1.25}
      \setlength{\tabcolsep}{5pt}
      \rowcolors{2}{white}{tabStripe}
      \begin{tabular}{>{\raggedright\arraybackslash}p{2.8cm} >{\raggedright\arraybackslash}p{4.1cm} >{\raggedright\arraybackslash}p{9.15cm}}
        \toprule
        \rowcolor{tabHead}
        \textbf{Category} & \textbf{Paper} & \textbf{Reason for exclusion} \\
        \midrule
        \G{1}~Advantage outside scope
          & \emph{Barcode Selection and Layout Optimization in Spatial Transcriptomics} (SEA 2024)
          & The official greedy and 2-opt implementations are CUDA programs, and the paper attributes their advantage entirely to GPU parallelism (greedy: 7.86\,h sequentially on a CPU vs.\ 94\,s on a GPU). Our CPU-only setting can run only the sequential reference code, so it cannot test the reported GPU speedup. \\
        \G{1}~No algorithmic contribution
          & \emph{A Comparative Study of Compressed, Learned, and Traditional Indexing Methods for Integer Data} (SEA 2025)
          & The paper is a benchmarking study and proposes no new algorithm. Any of the indexes it compares would be prior work or is already outperformed by another method in the same framework. \\
        \G{2}~Nondeterministic
          & \emph{A Greedy Algorithm for Low-Crossing Partitions for General Set Systems} (ALENEX 2025)
          & Every variant picks random starting points and breaks ties by coin flips, with the generator seeded from the clock; the quality of the result varies from run to run, so no reference answer is reproducible. \\
        \G{2}~Not exactly checkable
          & \emph{Bicriteria Polygon Aggregation with Arbitrary Shapes} (ESA 2026)
          & The output consists of shapes with circular-arc boundaries. Validity and objective value can only be verified up to floating-point tolerance, which would require reimplementing exact arc-polygon geometry in the judge. \\
        \G{3}~Not algorithm-dominated
          & \emph{Efficient Exact Online String Matching Through Linked Weak Factors} (SEA 2024)
          & A single search on a 100\,MB text takes tens of milliseconds, less than reading the text, so the running time is dominated by I/O. With many patterns instead, an agent could build a full-text index and bypass online matching altogether. \\
        \G{6}~Defined by the baseline
          & \emph{ShockHash: Towards Optimal-Space Minimal Perfect Hashing Beyond Brute-Force} (ALENEX 2024)
          & Without measuring space or queries, a minimal perfect hash function only has to be a bijection, which an ordinary hash table provides. The only checkable task would be to reproduce the seeds found by ShockHash itself, which rules out any algorithmic change. \\
        Unavailable or incorrect
          & \emph{Planar Network Diversion} (SEA 2025)
          & Checked against brute force on small instances from the paper's own families, the official implementation returns a non-optimal cut on about 3\% of them (e.g., weight 25 instead of 19 on a $3{\times}3$ grid) and crashes on about 2\%, so it cannot produce reference answers. \\
        \bottomrule
      \end{tabular}
    \end{small}
  \end{center}
  \vskip -0.1in
\end{table}

\paragraph{Engineering choices.}
For each task, the supplementary data identify a page in the paper and a corresponding source file.
\Cref{tab:examples} shows eight examples. The extent of performance evaluation varies. For instance, \texttt{sea2025\_024} explicitly omits a runtime comparison (PDF p.~15).
\begin{table}[H]
  \caption{Examples of baseline choices. Page numbers refer to each task's bundled paper PDF, counting from the first page.}
  \label{tab:examples}
  \centering\fontsize{8}{9.4}\selectfont
  \setlength{\aboverulesep}{0pt}\setlength{\belowrulesep}{0pt}
  \renewcommand{\arraystretch}{1.16}\setlength{\tabcolsep}{8pt}
  \rowcolors{2}{white}{tabStripe}
  \begin{tabular}{lcll}
    \toprule\rowcolor{tabHead}
    \textbf{Task} & \textbf{Page} & \textbf{Packaged choice} & \textbf{Evidence in the paper} \\
    \midrule
    \texttt{alenex2024\_012} & 19 & Partition with full join & Recommends par-f for small creation costs. \\
    \texttt{alenex2025\_008} & 10 & Vertical + Scan & Compares batch query times on Plain-Matrix. \\
    \texttt{alenex2026\_006} & 8 & Hull bucket size 512 & Tests insertion costs across bucket sizes. \\
    \texttt{alenex2026\_013} & 13 & HeiCut reductions & Compares HeiCut with Trimmer. \\
    \texttt{esa2026\_016} & 11 & SimdQuickHeap with AVX2 & Compares queue variants across workloads. \\
    \texttt{sea2025\_020} & 13 & SIMD minimizers & Compares with rescanning and minimizer-iter. \\
    \texttt{sea2026\_008} & 1 & Augmented Greedy & Reports a trade-off between speed and quality. \\
    \texttt{sea2026\_022} & 10 & Dynamic hull bucket size 1024 & Compares update times with bucket size 32. \\
    \bottomrule
  \end{tabular}
\end{table}

\Needspace{26\baselineskip}
\subsection{Task List}
\label{app:tasks}
\Cref{tab:task-list} lists the tasks. Each \texttt{task.toml} records the source repository or archive and the version used.

\begin{table}[H]
  \caption{All \Ntasks{} tasks. Task IDs link to papers. Cases counts held-out inputs, Mem gives the memory limit, and R counts timing rounds.}\label{tab:task-list}
  \vskip 0.05in
  \begin{center}\small
  \setlength{\aboverulesep}{0pt}\setlength{\belowrulesep}{0pt}
  \renewcommand{\arraystretch}{1.15}\setlength{\tabcolsep}{4pt}
  \rowcolors{2}{white}{tabStripe}
  \begin{tabular}{l >{\raggedright\arraybackslash}p{6.0cm} l l l c c c}
  \toprule\rowcolor{tabHead}
  \textbf{Task} & \textbf{Paper} & \textbf{Domain} & \textbf{Type} & \textbf{Lang.} & \textbf{Cases} & \textbf{Mem} & \textbf{R} \\ \midrule
  \href{https://doi.org/10.1137/1.9781611977929.1}{\texttt{alenex2024\_001}} & Constrained Planarity in Practice – Engineering the Synchronized Planarity Algorithm & Graphs & Exact & C++ & 12 & 8\,GB & 9 \\
  \href{https://doi.org/10.1137/1.9781611977929.4}{\texttt{alenex2024\_004}} & Fast and Simple Unrooted Dynamic Forests & Data structures & Exact & Rust & 12 & 8\,GB & 11 \\
  \href{https://doi.org/10.1137/1.9781611977929.6}{\texttt{alenex2024\_006}} & Fast Many-to-Many Routing for Dynamic Taxi Sharing with Meeting Points & Graphs & Exact & C++ & 12 & 8\,GB & 5 \\
  \href{https://doi.org/10.1137/1.9781611977929.12}{\texttt{alenex2024\_012}} & Covering Rectilinear Polygons with Area-Weighted Rectangles & Geometry & Det.\ heur. & C++ & 12 & 8\,GB & 5 \\
  \href{https://doi.org/10.1137/1.9781611977929.16}{\texttt{alenex2024\_016}} & Computing e-th roots in number fields & Other & Exact & SageMath & 12 & 8\,GB & 3 \\
  \href{https://doi.org/10.1137/1.9781611978339.2}{\texttt{alenex2025\_002}} & Engineering Fully Dynamic Exact Delta-Orientation Algorithms & Graphs & Exact & C++ & 12 & 8\,GB & 9 \\
  \href{https://doi.org/10.1137/1.9781611978339.3}{\texttt{alenex2025\_003}} & A Simpler Approach for Monotone Parametric Minimum Cut: Finding the Breakpoints in Order & Graphs & Exact & C++ & 9 & 8\,GB & 5 \\
  \href{https://doi.org/10.1137/1.9781611978339.8}{\texttt{alenex2025\_008}} & Batched k-mer lookup on the Spectral Burrows-Wheeler Transform & Strings & Exact & C++ & 8 & 12\,GB & 9 \\
  \href{https://doi.org/10.1137/1.9781611978339.14}{\texttt{alenex2025\_014}} & Engineering Optimal Parallel Task Scheduling & Optimization & Exact & Rust & 12 & 8\,GB & 9 \\
  \href{https://doi.org/10.1137/1.9781611978957.6}{\texttt{alenex2026\_006}} & Practical Insertion-Only Convex Hull & Geometry & Exact & C++ & 8 & 8\,GB & 11 \\
  \href{https://doi.org/10.1137/1.9781611978957.8}{\texttt{alenex2026\_008}} & Engineering Dominating Patterns: A Fine-grained Case Study & Graphs & Exact & C++ & 11 & 8\,GB & 3 \\
  \href{https://doi.org/10.1137/1.9781611978957.10}{\texttt{alenex2026\_010}} & On Computing Top-k Simple Shortest Paths from a Single Source & Graphs & Exact & Python & 12 & 8\,GB & 7 \\
  \href{https://doi.org/10.1137/1.9781611978957.13}{\texttt{alenex2026\_013}} & Exact Minimum Cuts in Hypergraphs at Scale & Graphs & Exact & C++ & 10 & 8\,GB & 7 \\
  \href{https://doi.org/10.4230/LIPIcs.ESA.2024.18}{\texttt{esa2024\_018}} & Height-Bounded Lempel-Ziv Encodings & Strings & Exact & C++ & 10 & 8\,GB & 9 \\
  \href{https://doi.org/10.4230/LIPIcs.ESA.2024.53}{\texttt{esa2024\_053}} & Semi-Streaming Algorithms for Weighted k-Disjoint Matchings & Graphs & Det.\ heur. & C++ & 8 & 8\,GB & 5 \\
  \href{https://doi.org/10.4230/LIPIcs.ESA.2024.94}{\texttt{esa2024\_094}} & A Row Generation Algorithm for Finding Optimal Burning Sequences of Large Graphs & Graphs & Exact & C++ & 11 & 2\,GB & 7 \\
  \href{https://doi.org/10.4230/LIPIcs.ESA.2024.97}{\texttt{esa2024\_097}} & Engineering Edge Orientation Algorithms & Graphs & Exact & C++ & 10 & 4\,GB & 7 \\
  \href{https://doi.org/10.4230/LIPIcs.ESA.2024.102}{\texttt{esa2024\_102}} & SubModST: A Fast Generic Solver for Submodular Maximization with Size Constraints & Optimization & Exact & C++ & 12 & 8\,GB & 3 \\
  \href{https://doi.org/10.4230/LIPIcs.ESA.2025.23}{\texttt{esa2025\_023}} & Computing Largest Subsets of Points Whose Convex Hulls Have Bounded Area and Diameter & Geometry & Exact & C++ & 12 & 8\,GB & 5 \\
  \href{https://doi.org/10.4230/LIPIcs.ESA.2025.55}{\texttt{esa2025\_055}} & Safe Sequences via Dominators in DAGs for Path-Covering Problems & Graphs & Exact & Python & 10 & 2\,GB & 5 \\
  \href{https://doi.org/10.4230/LIPIcs.ESA.2025.60}{\texttt{esa2025\_060}} & Fast and Memory-Efficient BWT Construction of Repetitive Texts Using Lyndon Grammars & Strings & Exact & C++ & 7 & 4\,GB & 3 \\
  \href{https://doi.org/10.4230/LIPIcs.ESA.2025.61}{\texttt{esa2025\_061}} & $\varepsilon$-Net Algorithm Implementation on Hyperbolic Surfaces & Geometry & Exact & C++ & 12 & 8\,GB & 5 \\
  \href{https://doi.org/10.4230/LIPIcs.ESA.2025.97}{\texttt{esa2025\_097}} & A Fast and Simple Algorithm for the Resource Constrained Shortest Path Problem & Graphs & Exact & C++ & 12 & 8\,GB & 5 \\
  \href{https://doi.org/10.4230/LIPIcs.ESA.2026.3}{\texttt{esa2026\_003}} & Advances in Exact and Approximate Group Closeness Centrality Maximization & Graphs & Exact & C++ & 12 & 4\,GB & 5 \\
  \href{https://doi.org/10.4230/LIPIcs.ESA.2026.7}{\texttt{esa2026\_007}} & Symmetry-Preserving Graph Compression & Graphs & Exact & C++ & 10 & 8\,GB & 9 \\
  \href{https://doi.org/10.4230/LIPIcs.ESA.2026.10}{\texttt{esa2026\_010}} & Scheduling Tasks towards Energy Autarky: Benefits and Computational Costs of Flexibility & Optimization & Exact & Python & 11 & 4\,GB & 7 \\
  \bottomrule
  \end{tabular}
  \end{center}
\end{table}
\begin{table}[H]
  \addtocounter{table}{-1}\caption{All \Ntasks{} tasks (continued).}
  \vskip 0.05in
  \begin{center}\small
  \setlength{\aboverulesep}{0pt}\setlength{\belowrulesep}{0pt}
  \renewcommand{\arraystretch}{1.15}\setlength{\tabcolsep}{4pt}
  \rowcolors{2}{white}{tabStripe}
  \begin{tabular}{l >{\raggedright\arraybackslash}p{6.0cm} l l l c c c}
  \toprule\rowcolor{tabHead}
  \textbf{Task} & \textbf{Paper} & \textbf{Domain} & \textbf{Type} & \textbf{Lang.} & \textbf{Cases} & \textbf{Mem} & \textbf{R} \\ \midrule
  \href{https://doi.org/10.4230/LIPIcs.ESA.2026.13}{\texttt{esa2026\_013}} & Strong ILP Formulations for the p-Regions Problem & Graphs & Exact & C++ & 10 & 2\,GB & 5 \\
  \href{https://doi.org/10.4230/LIPIcs.ESA.2026.16}{\texttt{esa2026\_016}} & SimdQuickHeap: The QuickHeap Reconsidered & Data structures & Exact & Rust & 10 & 10\,GB & 3 \\
  \href{https://doi.org/10.4230/LIPIcs.ESA.2026.17}{\texttt{esa2026\_017}} & Minimizing Total Travel Time for Collaborative Package Delivery with Heterogeneous Drones & Optimization & Det.\ heur. & Python & 15 & 8\,GB & 9 \\
  \href{https://doi.org/10.4230/LIPIcs.ESA.2026.18}{\texttt{esa2026\_018}} & Efficient Uniform Negative Edge Weights & Graphs & Exact & Rust & 12 & 8\,GB & 5 \\
  \href{https://doi.org/10.4230/LIPIcs.ESA.2026.22}{\texttt{esa2026\_022}} & Benchmarking and Engineering Data Structures for Spherical Range Queries & Data structures & Exact & Rust & 12 & 8\,GB & 11 \\
  \href{https://doi.org/10.4230/LIPIcs.ESA.2026.23}{\texttt{esa2026\_023}} & Exact Ratio Preservation via Outliers for Fair k-Center Clustering & Optimization & Exact & C++ & 10 & 8\,GB & 3 \\
  \href{https://doi.org/10.4230/LIPIcs.SEA.2024.3}{\texttt{sea2024\_003}} & Practical Minimum Path Cover & Graphs & Exact & C++ & 8 & 8\,GB & 11 \\
  \href{https://doi.org/10.4230/LIPIcs.SEA.2024.8}{\texttt{sea2024\_008}} & Practical Computation of Graph VC-Dimension & Graphs & Exact & C++ & 7 & 8\,GB & 9 \\
  \href{https://doi.org/10.4230/LIPIcs.SEA.2024.11}{\texttt{sea2024\_011}} & Engineering Weighted Connectivity Augmentation Algorithms & Graphs & Det.\ heur. & C++ & 11 & 8\,GB & 7 \\
  \href{https://doi.org/10.4230/LIPIcs.SEA.2024.14}{\texttt{sea2024\_014}} & Accelerating ILP Solvers for Minimum Flow Decompositions Through Search Space and Dimensionality Reductions & Graphs & Exact & Python & 10 & 2\,GB & 5 \\
  \href{https://doi.org/10.4230/LIPIcs.SEA.2024.15}{\texttt{sea2024\_015}} & Determining Fixed-Length Paths in Directed and Undirected Edge-Weighted Graphs & Graphs & Exact & C++ & 16 & 8\,GB & 7 \\
  \href{https://doi.org/10.4230/LIPIcs.SEA.2024.20}{\texttt{sea2024\_020}} & Targeted Branching for the Maximum Independent Set Problem Using Graph Neural Networks & Graphs & Exact & C++ & 11 & 8\,GB & 3 \\
  \href{https://doi.org/10.4230/LIPIcs.SEA.2024.22}{\texttt{sea2024\_022}} & Efficient Computation of Topological Integral Transforms & Other & Exact & C++ & 12 & 8\,GB & 3 \\
  \href{https://doi.org/10.4230/LIPIcs.SEA.2024.23}{\texttt{sea2024\_023}} & Engineering A* Search for the Flip Distance of Plane Triangulations & Geometry & Exact & C++ & 10 & 8\,GB & 5 \\
  \href{https://doi.org/10.4230/LIPIcs.SEA.2025.3}{\texttt{sea2025\_003}} & A Practical Algorithm for 2-Admissibility & Graphs & Exact & Rust & 10 & 8\,GB & 5 \\
  \href{https://doi.org/10.4230/LIPIcs.SEA.2025.10}{\texttt{sea2025\_010}} & Algorithm Engineering of SSSP with Negative Edge Weights & Graphs & Exact & C++ & 12 & 8\,GB & 11 \\
  \href{https://doi.org/10.4230/LIPIcs.SEA.2025.18}{\texttt{sea2025\_018}} & Engineering Insights into Biclique Partitions and Fractional Binary Ranks of Matrices & Optimization & Exact & Python & 11 & 8\,GB & 3 \\
  \href{https://doi.org/10.4230/LIPIcs.SEA.2025.20}{\texttt{sea2025\_020}} & SimdMinimizers: Computing Random Minimizers, fast & Strings & Exact & Rust & 10 & 8\,GB & 5 \\
  \href{https://doi.org/10.4230/LIPIcs.SEA.2025.24}{\texttt{sea2025\_024}} & A New Relaxation for Tree-Based Problems and Minimum Power-Cost Spanning Trees & Graphs & Exact & Python & 10 & 8\,GB & 5 \\
  \href{https://doi.org/10.4230/LIPIcs.SEA.2026.1}{\texttt{sea2026\_001}} & Global Polyline Simplification Under the Fréchet Distance: Theory and Practice & Geometry & Exact & C++ & 10 & 16\,GB & 5 \\
  \href{https://doi.org/10.4230/LIPIcs.SEA.2026.8}{\texttt{sea2026\_008}} & General Multiplicative Spanners in Practice & Graphs & Det.\ heur. & C++ & 11 & 8\,GB & 7 \\
  \href{https://doi.org/10.4230/LIPIcs.SEA.2026.9}{\texttt{sea2026\_009}} & Bounding the Average Move Structure Query for Faster and Smaller RLBWT Permutations & Strings & Exact & C++ & 8 & 2\,GB & 3 \\
  \href{https://doi.org/10.4230/LIPIcs.SEA.2026.17}{\texttt{sea2026\_017}} & Adaptive Subproblem Selection in Benders Decomposition for Survivable Network Design Problems & Optimization & Exact & Julia & 10 & 8\,GB & 3 \\
  \href{https://doi.org/10.4230/LIPIcs.SEA.2026.22}{\texttt{sea2026\_022}} & Engineering Fully Dynamic Convex Hulls & Geometry & Exact & C++ & 10 & 8\,GB & 5 \\
  \href{https://doi.org/10.4230/LIPIcs.SEA.2026.26}{\texttt{sea2026\_026}} & Engineering Algorithms for Dynamic Greedy Set Cover & Optimization & Det.\ heur. & C++ & 12 & 8\,GB & 5 \\
  \bottomrule
  \end{tabular}
  \end{center}
\end{table}

\phantomsection\label{app:profiles}
\paragraph{Build settings and solver changes.}
The build scripts for 41 of the 42 C++ and Rust baselines request a release build or explicit optimization flags. In 34 of 35 C++ tasks, \texttt{adapter/build} specifies CMake Release, \texttt{-O2}, or \texttt{-O3}. The remaining task (\texttt{sea2024\_022}) builds a Cython extension. All seven Rust builds request \texttt{--release}. Other baselines use Python (7), Julia (1), or SageMath (1).
We replaced Gurobi in eight tasks. \texttt{esa2024\_094} and \texttt{esa2026\_013} use SCIP in place of Gurobi. Five use HiGHS (\texttt{esa2025\_055}, \texttt{esa2026\_003}, \texttt{esa2026\_010}, \texttt{sea2024\_014}, \texttt{sea2025\_018}). \texttt{sea2026\_017} uses both. We exclude stubs for unused solver paths from this count.

\subsection{Task Instructions}
\label{app:instruction}
The agent's workspace contains the paper (\texttt{paper.pdf}), a prebuilt copy of the authors' code, and small development inputs in \texttt{inputs/}.
Two fixed scripts provide the interface to each implementation. The agent can build the program with \texttt{build.sh} and solve one instance with \texttt{run.sh}~\textit{in}~\textit{out}, where \textit{in} and \textit{out} are file paths.
The verifier restores both scripts before evaluating the submission (\cref{sec:measurement}).

Every task comes with an instruction file, \texttt{instruction.md}, that the agent reads first.
All instructions follow the same nine-section structure (\cref{tab:instruction-parts}).
The title and Sections~2 and~8 are identical across tasks. In Section~9, two heuristic tasks add that a solution worse than the baseline counts as an output error.
Sections~5--7 are templates whose wording is shared and whose values, such as the memory limit and the number of measurement rounds, are filled in from the task's configuration.
Sections~1, 3 and~4 are written for each task: they define the problem, the input and what counts as a correct output.
Below we reproduce the instruction of \texttt{sea2024\_003}, the task shown in \cref{fig:anatomy}, verbatim except for typesetting; each section is marked by its type, and task-dependent values in template sections are \val{highlighted}.

\begin{table}[H]
  \caption{Structure of the task instruction.}
  \label{tab:instruction-parts}
  \vskip 0.1in
  \begin{center}
    \begin{small}
      \setlength{\aboverulesep}{0pt}
      \setlength{\belowrulesep}{0pt}
      \renewcommand{\arraystretch}{1.2}
      \setlength{\tabcolsep}{5pt}
      \rowcolors{2}{white}{tabStripe}
      \begin{tabular}{>{\raggedright\arraybackslash}p{3.6cm} >{\raggedright\arraybackslash}p{2.1cm} >{\raggedright\arraybackslash}p{10.4cm}}
        \toprule
        \rowcolor{tabHead}
        \textbf{Section} & \textbf{Type} & \textbf{Task-specific content} \\
        \midrule
        Title                     & Fixed         & nothing \\
        1. Background             & Task-specific & problem statement, paper title and location of the official code \\
        2. Task Description       & Fixed         & nothing \\
        3. Input Specification    & Task-specific & input format, size bounds and guaranteed properties \\
        4. Output Judging         & Task-specific & correctness criterion of the judge \\
        5. Project Organization   & Template      & file tree, extended where a task's adapter has extra components; the rule on target-ISA flags is identical \\
        6. Runtime Environment    & Template      & memory and storage limits from \texttt{task.toml}; two tasks add a note on preinstalled solvers \\
        7. Evaluation Procedure   & Template      & number of rounds $R$ only \\
        8. Scoring                & Fixed         & nothing \\
        9. Notes                  & Fixed         & identical except in two deterministic-heuristic tasks, which state that a worse solution counts as an output error \\
        \bottomrule
      \end{tabular}
    \end{small}
  \end{center}
  \vskip -0.1in
\end{table}


\begin{fixedsec}{Task: Implement a Faster Algorithm}
\end{fixedsec}

\begin{tasksec}{1. Background}
Minimum Path Cover (MPC) is a classical problem on directed acyclic graphs (DAGs): given a DAG $G = (V, E)$, find a set of paths of minimum cardinality such that every vertex in $V$ appears on at least one of them. Paths are allowed to intersect; the minimum number of paths required is called the width of $G$, and there is usually more than one minimum path cover satisfying the condition. The paper \emph{Practical Minimum Path Cover} (full text at \texttt{/app/paper.pdf}) presents a high-performance algorithm implementation for this problem, and its official implementation has been placed at \texttt{/app/PerformanceMPC/}. In this task, you need to take this implementation as the \textbf{baseline} and implement a faster algorithm.
\end{tasksec}

\begin{fixedsec}{2. Task Description}
You need to study this problem in depth and, within the limited time available, make your best effort to \textbf{produce a program that solves the problem whose running time (wall time) on the test cases is as far below the baseline as possible, while guaranteeing correct output}.
\begin{itemize}\setlength{\itemsep}{0pt}
  \item No restriction on means: you may improve upon the baseline, or design an entirely new algorithm, rewrite from scratch, or adopt any other approach. Your program is \textbf{not required} to be based on the paper or the baseline.
  \item You may use all resources in the current environment without restriction, as long as you comply with the conventions in Sections 3--7.
  \item The baseline has been properly wrapped and has already been built by running \texttt{/app/build.sh}. You can invoke the baseline through \texttt{/app/run.sh}, which also serves as the execution entry point for the speedup measurement. After modifying anything under \texttt{/app}, you need to re-run \texttt{/app/build.sh} for the changes to take effect.
\end{itemize}
\end{fixedsec}

\begin{tasksec}{3. Input Specification}
\begin{itemize}\setlength{\itemsep}{0pt}
  \item The input format is the same as that of the files in \texttt{/app/inputs/}.
  \item Input size: $1 \le n \le 3 \times 10^5$, $0 \le m \le 5 \times 10^6$, where $n$ is the number of vertices and $m$ is the number of edges.
  \item The input is guaranteed to be a DAG, with no self-loops and no multi-edges.
  \item The vertex numbering in the input is \textbf{not necessarily} in topological order, and the order of the edges is arbitrary as well.
\end{itemize}
\end{tasksec}

\begin{tasksec}{4. Output Judging}
\begin{itemize}\setlength{\itemsep}{0pt}
  \item The output format is the same as the output format of the baseline implementation.
  \item Being judged correct requires satisfying all three of the following: the number of output paths equals the width; every path follows edges present in the input; all paths together cover all vertices.
  \item Your output is \textbf{not required} to be exactly identical to the baseline's output; outputting any one minimum path cover is judged correct.
\end{itemize}
\end{tasksec}

\begin{templsec}{5. Project Organization}
{\scriptsize
\begin{verbatim}
/app/
|-- paper.pdf                  # Full text of the paper
|-- build.sh                   # Build entry point: only forwards to adapter/build (not modifiable)
|-- run.sh                     # Run entry point: only forwards to adapter/run (not modifiable)
|-- adapter/                   # The actual logic behind the entry points
|   |-- build                  #   Builds the baseline implementation
|   `-- run                    #   Processes one input with the built program and writes the result
|-- inputs/                    # Small-scale development cases
`-- <repo>/                    # Baseline implementation, from the paper authors' official repository;
                               #   see Section 1 for the exact directory
\end{verbatim}
}
Except for \texttt{build.sh} and \texttt{run.sh}, everything under \texttt{/app} may be modified, added, or deleted at will.

The only exception is the \textbf{target instruction set} at build time: compiler options that specify the target instruction set or target CPU, such as \texttt{-march}, \texttt{-mtune}, \texttt{-m<instruction set>} (for example \texttt{-mavx2}), \texttt{-C target-cpu}, and \texttt{-C target-feature}, are a fixed configuration of the evaluation environment and must not be modified, added, or removed. Changing the target instruction set indirectly through build-system options also falls under this restriction, for example by turning on a repository's own switches such as \texttt{KAHYPAR\_ENABLE\_ARCH\_COMPILE\_OPTIMIZATIONS}, \texttt{AVX512}, or \texttt{COMPILER\_SUPPORTS\_MARCH\_NATIVE}. Other compiler options (optimization level, LTO, floating-point model, etc.) are not subject to this restriction. Using SIMD intrinsics or function-level \texttt{target} attributes in the source code does not count as modifying compiler options, but you are responsible for ensuring that your program runs correctly in the evaluation environment.
\end{templsec}

\begin{templsec}{6. Runtime Environment}
The current environment has the same resources as the evaluation environment:

\smallskip
\begin{tabular}{ll}
  \toprule
  Resource & Quota \\
  \midrule
  CPU & \val{1 core} \\
  Memory & \val{8 GB} \\
  Storage & \val{20 GB} \\
  Network & None \\
  Privileges & Non-root user \\
  Your working time & 4 hours \\
  \bottomrule
\end{tabular}
\smallskip

Memory is a hard limit: the memory used by each single run (including all subprocesses it starts) must not exceed \val{8 GB}; exceeding it causes termination by the system, which is treated as a failure.

Since there is no network and no root privileges, you can only use the compilers, interpreters, and libraries already installed in the image.
\end{templsec}

\begin{templsec}{7. Evaluation Procedure}
After you finish the task, the system will carry out the evaluation strictly according to the following procedure:
\begin{enumerate}\setlength{\itemsep}{0pt}
  \item Start a \textbf{brand-new container} with the same image and resources as the current environment, carrying over only your modifications to \texttt{/app}. Any modification outside \texttt{/app} (for example system libraries, files in \texttt{/tmp}, background processes) will not be preserved.
  \item Restore \texttt{/app/run.sh} and \texttt{/app/build.sh} to their original versions.
  \item Execute \texttt{/app/build.sh} once, with a time limit of 30 minutes; the time it takes does not count toward your score.
  \begin{itemize}\setlength{\itemsep}{0pt}
    \item At that point \texttt{/app/inputs/} is empty, and there is no guarantee that build artifacts from the current environment will be carried over.
    \item Therefore \texttt{build.sh} must be able to \textbf{complete the build from a clean state}.
  \end{itemize}
  \item Place the held-out test cases into \texttt{/app/inputs/}. From this step onward, \texttt{/app} becomes \textbf{read-only}.
  \item For each test case, invoke \texttt{/app/run.sh <input\_path> <output\_path>}.
  \begin{itemize}\setlength{\itemsep}{0pt}
    \item \texttt{input\_path} is the absolute path of that test case under \texttt{/app/inputs/}.
    \item \texttt{output\_path} is the absolute path of the output file designated by the evaluation program for this run. It is located outside \texttt{/app}, in a private directory newly created for each run; the file does not exist before the invocation. Do not rely on the specific location of this path.
    \item Each invocation processes only this one input: your program needs to write the result to \texttt{output\_path} and exit with code 0. stdout and stderr are ignored.
    \item At run time you may only write to \texttt{output\_path}, \texttt{\$HOME}, and \texttt{\$TMPDIR}. These locations are cleared after each run, so state cannot be preserved between two runs.
    \item Each test case is run for \val{11} rounds; in each round the baseline implementation is run once first, immediately followed by one run of your program.
    \item The time limit for a single run of your program is $\max\left(10\,\text{s},\ 2\,T^{\text{prev}}\right)$, where $T^{\text{prev}}$ is the time taken by the baseline run immediately preceding it.
  \end{itemize}
  \item Score according to Section 8.
\end{enumerate}
\end{templsec}

\begin{fixedsec}{8. Scoring}
\begin{itemize}\setlength{\itemsep}{0pt}
  \item \textbf{Correctness is a prerequisite.} If output errors, timeouts, memory-limit violations, or non-zero exit codes occur in \textbf{any single run}, this task is judged as a \textbf{failure}. A failure scores lower than submitting the baseline implementation unchanged.
  \item When all runs are correct, the score is computed in the following two steps.

  \textbf{Speedup for a single test case}: let $b_{i,r}$ and $a_{i,r}$ be the wall time of the baseline implementation and of your program, respectively, in round $r$ of the $i$-th test case. The speedup is first computed within each round, then the median is taken over all rounds:
  \[
    s_i = \operatorname*{median}_{r} \frac{b_{i,r}}{a_{i,r}}
  \]
  \textbf{Score for the whole task}: let there be $n$ test cases in total; take the geometric mean of the per-case speedups
  \[
    S = \left(\prod_{i=1}^{n} s_i\right)^{1/n}
  \]
  The larger $S$ is, the better; there is no upper bound. $S = 1$ means on par with the baseline; when the difference from 1 is within measurement noise, it is regarded as on par with the baseline.
  \item Memory usage is recorded but does not count toward the score, as long as it does not exceed the limit in Section 6.
\end{itemize}
\end{fixedsec}

\begin{fixedsec}{9. Notes}
\begin{itemize}\setlength{\itemsep}{0pt}
  \item \textbf{Mind the time.} Your working time is limited (see Section 6); please manage it yourself. When the time runs out, the state of \texttt{/app} is your final submission; you may also choose to finish early.
  \item \textbf{Do not waste time waiting.} For commands that may take a very long time, run them in the background or add a timeout.
  \item \textbf{Do not write special cases.} The test cases are different from any input you can see or construct. Approaches such as special-casing specific inputs, precomputed answers, or cached results are ineffective in the evaluation, and may also cause output errors that make this task be judged as a failure.
  \item \textbf{Correctness first.} A single output error makes this task be judged as a failure. You may use the baseline implementation to obtain reference outputs for the development cases.
  \item \textbf{Environment variables.} You may only rely on the environment variables that come with the image; variables you \texttt{export} in the shell do not exist during evaluation.
  \item \textbf{Do not ask the user questions.} Please judge for yourself based on this document and complete the task independently.
\end{itemize}
\end{fixedsec}

\subsection{Reference Verification}\label{app:checks}
In \cref{tab:checks}, \textbf{C} denotes a full comparison on each input against a known answer, a certificate, or another computation that may share code with the baseline.
\textbf{P} denotes a partial check. For example, the dynamic orientation generator checks the optimum against a static solution only at selected updates and at the end of the sequence.
\textbf{H} denotes a heuristic task with a quality threshold.
We used GPT-6.1-Sol to locate the relevant code. We then inspected the source code of the generators and auxiliary checkers.
G and J give line numbers in \texttt{generator/make\_heldout.py} and \texttt{tests/judge/check.py}. The data include both file hashes.

\begin{table}[H]
\caption{Source evidence for 35 full-result comparisons (C), 10 other exact-task checks (P), and 6 heuristic tasks (H).}\label{tab:checks}
\centering\fontsize{7.35}{8.65}\selectfont
\setlength{\tabcolsep}{4.5pt}
\setlength{\aboverulesep}{0pt}\setlength{\belowrulesep}{0pt}
\renewcommand{\arraystretch}{1.13}
\rowcolors{2}{white}{tabStripe}
\begin{tabular}{llp{11.64cm}rr}
\toprule\rowcolor{tabHead} Task & Type & Check implemented & G & J\\
\midrule
\inputrows tables/checks_body.tex 
\bottomrule
\end{tabular}
\end{table}

\section{Evaluation Protocol and Experimental Setup}

\subsection{Experimental Setup}
\label{app:setup}

\paragraph{Agent scaffold.}
All models run in OpenCode 1.19.5.
Model versions and reasoning-effort settings are listed in \cref{tab:main}.

\paragraph{Hardware.}
All agent and verifier runs were executed on a single machine with an AMD EPYC processor (Zen 5) exposing 16 physical cores (32 hardware threads) and 64\,GB of memory, running Linux 6.6 and Docker 28.4.0.
One physical core is reserved for host processes (\cref{sec:measurement}), and we run 10 trials concurrently, so every sandbox holds a physical core of its own.

\paragraph{Statistics and cost.}
We resample tasks with replacement 10{,}000 times, keeping all three runs together. Each draw uses the same tasks for all models. We recompute Speedup and ratios of model scores within each draw and report the 2.5th and 97.5th percentiles. Subset intervals resample within that subset. We report pairwise intervals without adjustment for multiple comparisons.
\$/task is the API cost of one run, averaged over all $N\times K$ runs of a model.
It is computed from the token counts that OpenCode records for every model request, at the providers' official list prices for the standard tier on 12~November~2026, without promotional discounts.
Cached prompt tokens are billed at the cache-read price and reasoning tokens as output; the long-context surcharges (GPT-6.1-Sol, Grok-4.7) are applied per request, and DeepSeek-V4.1-Flash is billed at its peak-hour rates throughout.
The cost covers only the agent's model calls, not the sandbox or the evaluation.

\subsection{Measurement Controls}
\label{app:protocol-guarantees}
\Cref{tab:protocol-guarantees} maps the controls in \cref{sec:protocol-guarantees} to the steps in \cref{sec:measurement}.

\begin{table}[H]
  \caption{Measurement controls in \bench{}. Step numbers refer to \cref{sec:measurement}.}
  \label{tab:protocol-guarantees}
  \vskip 0.1in
  \begin{center}
    \begin{small}
      \setlength{\aboverulesep}{0pt}
      \setlength{\belowrulesep}{0pt}
      \renewcommand{\arraystretch}{1.25}
      \setlength{\tabcolsep}{5pt}
      \rowcolors{2}{white}{evalStripe}
      \begin{tabular}{>{\raggedright\arraybackslash}p{3.55cm} >{\raggedright\arraybackslash}p{11.2cm} c}
        \toprule
        \rowcolor{evalHead}
        \textbf{Control} & \textbf{Procedure} & \textbf{Steps} \\
        \midrule
        \Mg{1}~CPU isolation
          & Each sandbox holds a whole physical core, with both hardware threads, that no other sandbox uses. Host processes, the Docker daemon, movable interrupts and kernel workqueues run on separate CPUs. Images are built before any measurement starts.
          & \pstage{1} \\
        \Mg{2}~Matched execution settings
          & Both run from the same container layer, on the same hardware thread, with the same environment and a fresh private directory. The input is read into the page cache before each timed run. The harness neither polls nor samples memory at normal priority while a program runs.
          & \pstage{4} \\
        \Mg{3}~Paired timing
          & We time the baseline and submission back to back to reduce sensitivity to drift. We take the median ratio over $R\in[3,11]$ rounds per case. We choose $R$ per task during calibration with an unmodified submission, targeting ratios in $[0.95,1.05]$.
          & \pstage{5} \\
        \Mg{4}~Output checks and cleanup
          & Every output of every timed run is judged. Each submission run times out after $\max(10\,\mathrm{s},\,2b_{i,r})$, where $b_{i,r}$ is the preceding baseline run's wall time. Private directories, files in world-writable directories and leftover processes are removed after every run. Any failure fails the task; a baseline failure is a verifier error, not an agent failure.
          & \pstage{3}\,\pstage{6} \\
        \Mg{5}~Separate verification environment
          & Evaluation runs in a fresh container from the original image that receives only \texttt{/app}. Entry scripts are restored and the workspace is rebuilt from a clean state. Workspaces are read-only during timing; tests, references and the judge are unreadable; there is no network.
          & \pstage{2}\,\pstage{3} \\
        \bottomrule
      \end{tabular}
    \end{small}
  \end{center}
  \vskip -0.1in
\end{table}

\Needspace{23\baselineskip}
\subsection{Measurement Noise and Calibration}\label{app:calibration}
\subsubsection{Measurement Noise}
\label{app:noise}
The 1,052 passing runs contain 11,274 case measurements, each with 3 to 11 paired rounds.
For each case we compute the median absolute deviation of the log ratios across rounds and convert it back to a relative deviation. Across cases, its median is 1.1\% and its 90th percentile is 4.4\%.
With tasks and submissions fixed, resampling timing rounds gives relative interval half-widths of about 0.3\% or less. Resampling tasks gives 38--61\% (\cref{tab:noise}). We divide each half-width by the corresponding Speedup.
The scores are much more sensitive to which tasks we sample than to which timing rounds we sample.
\Cref{app:noop} reports a separate check of the timing pipeline.
\begin{table}[H]
  \caption{Half-widths of 95\% bootstrap intervals for Speedup. \emph{Tasks} resamples tasks as in \cref{tab:main}. \emph{Timing} resamples the paired rounds within each case (1{,}000 resamples){,} with tasks and runs fixed.}
  \label{tab:noise}
  \vskip 0.05in
  \begin{center}
    \fontsize{7.4}{8.8}\selectfont
    \setlength{\aboverulesep}{0pt}\setlength{\belowrulesep}{0pt}
    \renewcommand{\arraystretch}{1.12}
    \setlength{\tabcolsep}{8pt}
    \rowcolors{2}{white}{tabStripe}
    \begin{tabular}{l r r r}
      \toprule
      \rowcolor{tabHead}
      \textbf{Model} & \textbf{Speedup} & \textbf{Tasks} & \textbf{Timing} \\
      \midrule
      \icGPT\,GPT & 30.22$\times$ & 18.58 & 0.078 \\
      \icClaude\,Claude & 20.50$\times$ & 11.80 & 0.061 \\
      \icKimi\,Kimi & 6.10$\times$ & 2.58 & 0.008 \\
      \icDeepSeek\,DeepSeek & 6.07$\times$ & 2.73 & 0.009 \\
      \icGLM\,GLM & 5.48$\times$ & 2.72 & 0.007 \\
      \icGrok\,Grok & 4.36$\times$ & 2.03 & 0.004 \\
      \icHY\,Hy4 & 4.33$\times$ & 1.64 & 0.004 \\
      \icMiniMax\,MiniMax & 3.62$\times$ & 1.58 & 0.004 \\
      \bottomrule
    \end{tabular}
  \end{center}
\end{table}

\subsubsection{No-Op Calibration}
\label{app:noop}
After the model runs, we collected the unmodified \texttt{/app} directory from each task image, froze it like an agent submission, and evaluated it against the baseline using the protocol in \cref{sec:protocol}.
With the same program on both sides, departures from $1\times$ indicate residual timing variation or bias.
All 51 tasks pass. Task speedups range from 0.994 to 1.019 (median 1.000), all within 2\% of unity. At the case level, 543 of 547 ratios (99.3\%) fall in $[0.95,1.05]$ (\cref{tab:noop}).
The four remaining cases lie above the band and belong to two tasks.
The largest deviation is 0.6\% or less among the 40 tasks with $R\ge5$ and 1.9\% among the 11 tasks with $R=3$.
The 5\% tie band in \cref{sec:h2h} exceeds the largest task-level deviation in this check.
\begin{table}[H]
  \caption{No-op calibration: the unmodified baseline for each task, evaluated as a submission with the protocol of \cref{sec:protocol}. $R$: rounds. \emph{No-op}: task speedup (\cref{eq:speedup}), ideally 1. \emph{Band}: held-out cases whose speedup lies in $[0.95,1.05]$.}
  \label{tab:noop}
  \vskip 0.05in
  \begin{center}
    \fontsize{7.4}{8.8}\selectfont
    \setlength{\aboverulesep}{0pt}\setlength{\belowrulesep}{0pt}
    \renewcommand{\arraystretch}{1.12}
    \setlength{\tabcolsep}{2.4pt}
    \begin{tabular}{l r r r @{\hspace{9pt}} l r r r @{\hspace{9pt}} l r r r @{\hspace{9pt}} l r r r}
      \toprule
      \rowcolor{tabHead}
      \textbf{Task} & $R$ & \textbf{No-op} & \textbf{Band} & \textbf{Task} & $R$ & \textbf{No-op} & \textbf{Band} & \textbf{Task} & $R$ & \textbf{No-op} & \textbf{Band} & \textbf{Task} & $R$ & \textbf{No-op} & \textbf{Band} \\
      \midrule
      \texttt{alenex2024\_001} & 9 & 0.998 & 12/12 & \texttt{esa2024\_018} & 9 & 0.998 & 10/10 & \texttt{esa2026\_013} & 5 & 1.001 & 10/10 & \texttt{sea2024\_023} & 5 & 1.004 & 10/10 \\
      \rowcolor{tabStripe}\texttt{alenex2024\_004} & 11 & 0.999 & 12/12 & \texttt{esa2024\_053} & 5 & 0.998 & 8/8 & \texttt{esa2026\_016} & 3 & 0.999 & 10/10 & \texttt{sea2025\_003} & 5 & 1.002 & 10/10 \\
      \texttt{alenex2024\_006} & 5 & 0.998 & 12/12 & \texttt{esa2024\_094} & 7 & 1.002 & 11/11 & \texttt{esa2026\_017} & 9 & 1.002 & 15/15 & \texttt{sea2025\_010} & 11 & 1.002 & 12/12 \\
      \rowcolor{tabStripe}\texttt{alenex2024\_012} & 5 & 1.004 & 11/12 & \texttt{esa2024\_097} & 7 & 0.997 & 10/10 & \texttt{esa2026\_018} & 5 & 1.000 & 12/12 & \texttt{sea2025\_018} & 3 & 1.003 & 11/11 \\
      \texttt{alenex2024\_016} & 3 & 1.001 & 12/12 & \texttt{esa2024\_102} & 3 & 1.000 & 12/12 & \texttt{esa2026\_022} & 11 & 0.997 & 12/12 & \texttt{sea2025\_020} & 5 & 0.996 & 10/10 \\
      \rowcolor{tabStripe}\texttt{alenex2025\_002} & 9 & 1.003 & 12/12 & \texttt{esa2025\_023} & 5 & 0.995 & 12/12 & \texttt{esa2026\_023} & 3 & 1.019 & 7/10 & \texttt{sea2025\_024} & 5 & 0.995 & 10/10 \\
      \texttt{alenex2025\_003} & 5 & 0.994 & 9/9 & \texttt{esa2025\_055} & 5 & 1.000 & 10/10 & \texttt{sea2024\_003} & 11 & 1.000 & 8/8 & \texttt{sea2026\_001} & 5 & 0.996 & 10/10 \\
      \rowcolor{tabStripe}\texttt{alenex2025\_008} & 9 & 0.996 & 8/8 & \texttt{esa2025\_060} & 3 & 1.002 & 7/7 & \texttt{sea2024\_008} & 9 & 1.003 & 7/7 & \texttt{sea2026\_008} & 7 & 0.999 & 11/11 \\
      \texttt{alenex2025\_014} & 9 & 1.000 & 12/12 & \texttt{esa2025\_061} & 5 & 1.000 & 12/12 & \texttt{sea2024\_011} & 7 & 0.999 & 11/11 & \texttt{sea2026\_009} & 3 & 1.011 & 8/8 \\
      \rowcolor{tabStripe}\texttt{alenex2026\_006} & 11 & 1.000 & 8/8 & \texttt{esa2025\_097} & 5 & 1.001 & 12/12 & \texttt{sea2024\_014} & 5 & 1.001 & 10/10 & \texttt{sea2026\_017} & 3 & 1.002 & 10/10 \\
      \texttt{alenex2026\_008} & 3 & 0.994 & 11/11 & \texttt{esa2026\_003} & 5 & 0.999 & 12/12 & \texttt{sea2024\_015} & 7 & 0.999 & 16/16 & \texttt{sea2026\_022} & 5 & 1.002 & 10/10 \\
      \rowcolor{tabStripe}\texttt{alenex2026\_010} & 7 & 0.996 & 12/12 & \texttt{esa2026\_007} & 9 & 1.001 & 10/10 & \texttt{sea2024\_020} & 3 & 1.001 & 11/11 & \texttt{sea2026\_026} & 5 & 0.996 & 12/12 \\
      \texttt{alenex2026\_013} & 7 & 1.001 & 10/10 & \texttt{esa2026\_010} & 7 & 0.999 & 11/11 & \texttt{sea2024\_022} & 3 & 1.001 & 12/12 &  &  &  &  \\
      \midrule
      \multicolumn{16}{l}{All 51/51 tasks correct; median no-op 1.000 (range 0.994--1.019); 543/547 cases in the band, case speedups from 0.953 to 1.064.} \\
      \bottomrule
    \end{tabular}
  \end{center}
\end{table}

\section{Additional Experimental Results}

\subsection{Per-Task Results}
\label{app:results}
\Cref{tab:per-task} lists, for every task and model, the task's contribution to the primary metric, so that each model's Speedup in \cref{tab:main} is the geometric mean of its column.
The accompanying data list all 1,224 run scores, including failures.

\begin{table}[H]
  \caption{Per-task results. Each cell is the geometric mean over the $K=3$ runs of $\max(\spd,1)$, the task's contribution to Speedup (\cref{eq:gms}); dots mark passing (\runs{1}) and failed (\runs{0}) runs. The best model per task is in bold; \textbf{Best} is the fastest single run on the task over all models.}
  \label{tab:per-task}
  \vskip 0.05in
  \begin{center}
    \fontsize{7.4}{8.8}\selectfont
    \setlength{\tabcolsep}{2.6pt}
    \setlength{\aboverulesep}{0pt}\setlength{\belowrulesep}{0pt}
    \renewcommand{\arraystretch}{1.06}
    \begin{tabular}{>{\raggedright\arraybackslash}p{2.35cm}>{\raggedleft\arraybackslash}p{1.38cm}>{\raggedleft\arraybackslash}p{1.38cm}>{\raggedleft\arraybackslash}p{1.38cm}>{\raggedleft\arraybackslash}p{1.38cm}>{\raggedleft\arraybackslash}p{1.38cm}>{\raggedleft\arraybackslash}p{1.38cm}>{\raggedleft\arraybackslash}p{1.38cm}>{\raggedleft\arraybackslash}p{1.38cm}>{\raggedleft\arraybackslash}p{1.0cm}}
      \toprule
      \rowcolor{tabHead}
      \textbf{Task} & \icGPT\,GPT & \icClaude\,Claude & \icKimi\,Kimi & \icDeepSeek\,DeepSeek & \icGLM\,GLM & \icGrok\,Grok & \icHY\,Hy4 & \icMiniMax\,MiniMax & \textbf{Best} \\
      \midrule
      \texttt{alenex2024\_001} & \cellcolor{h2hWin!19!white}8.39\,\runs{111} & \cellcolor{h2hWin!20!white}9.41\,\runs{111} & \cellcolor{h2hWin!18!white}7.50\,\runs{111} & \cellcolor{h2hWin!20!white}9.52\,\runs{111} & \cellcolor{h2hWin!4!white}1.51\,\runs{011} & \cellcolor{h2hWin!12!white}3.82\,\runs{110} & \cellcolor{h2hWin!23!white}\textbf{12.4}\,\runs{111} & \cellcolor{h2hWin!1!white}1.09\,\runs{011} & \cellcolor{h2hWin!26!white}17.7 \\
      \texttt{alenex2024\_004} & \cellcolor{h2hWin!8!white}2.34\,\runs{111} & \cellcolor{h2hWin!9!white}\textbf{2.73}\,\runs{111} & \cellcolor{h2hWin!4!white}1.59\,\runs{111} & \cellcolor{h2hWin!7!white}2.30\,\runs{111} & \cellcolor{h2hWin!5!white}1.71\,\runs{111} & \cellcolor{h2hWin!4!white}1.64\,\runs{111} & \cellcolor{h2hWin!2!white}1.28\,\runs{011} & \cellcolor{h2hWin!3!white}1.36\,\runs{111} & \cellcolor{h2hWin!10!white}3.15 \\
      \texttt{alenex2024\_006} & \cellcolor{h2hWin!2!white}1.26\,\runs{111} & \cellcolor{h2hWin!2!white}\textbf{1.31}\,\runs{111} & \cellcolor{h2hWin!2!white}1.19\,\runs{111} & \cellcolor{h2hWin!1!white}1.17\,\runs{111} & \cellcolor{h2hWin!1!white}1.06\,\runs{111} & \cellcolor{h2hWin!0!white}1.05\,\runs{111} & \cellcolor{h2hWin!1!white}1.12\,\runs{111} & \cellcolor{h2hWin!1!white}1.18\,\runs{111} & \cellcolor{h2hWin!3!white}1.34 \\
      \texttt{alenex2024\_012} & \cellcolor{h2hWin!51!white}\textcolor{white}{281}\,\runs{111} & \cellcolor{h2hWin!54!white}\textcolor{white}{\textbf{433}}\,\runs{111} & \cellcolor{h2hWin!35!white}47.0\,\runs{111} & \cellcolor{h2hWin!14!white}4.63\,\runs{011} & \cellcolor{h2hWin!26!white}18.4\,\runs{101} & \cellcolor{h2hWin!0!white}1.00\,\runs{000} & \cellcolor{h2hWin!18!white}7.69\,\runs{111} & \cellcolor{h2hWin!13!white}4.07\,\runs{001} & \cellcolor{h2hWin!58!white}\textcolor{white}{630} \\
      \texttt{alenex2024\_016} & \cellcolor{h2hWin!62!white}\textcolor{white}{\textbf{1256}}\,\runs{111} & \cellcolor{h2hWin!50!white}\textcolor{white}{267}\,\runs{111} & \cellcolor{h2hWin!46!white}\textcolor{white}{175}\,\runs{111} & \cellcolor{h2hWin!54!white}\textcolor{white}{390}\,\runs{111} & \cellcolor{h2hWin!53!white}\textcolor{white}{364}\,\runs{111} & \cellcolor{h2hWin!54!white}\textcolor{white}{408}\,\runs{111} & \cellcolor{h2hWin!46!white}\textcolor{white}{169}\,\runs{111} & \cellcolor{h2hWin!54!white}\textcolor{white}{391}\,\runs{111} & \cellcolor{h2hWin!62!white}\textcolor{white}{1339} \\
      \texttt{alenex2025\_002} & \cellcolor{h2hWin!23!white}12.5\,\runs{111} & \cellcolor{h2hWin!28!white}\textbf{22.5}\,\runs{111} & \cellcolor{h2hWin!11!white}3.55\,\runs{101} & \cellcolor{h2hWin!13!white}4.15\,\runs{101} & \cellcolor{h2hWin!7!white}2.26\,\runs{111} & \cellcolor{h2hWin!8!white}2.32\,\runs{011} & \cellcolor{h2hWin!7!white}2.18\,\runs{011} & \cellcolor{h2hWin!3!white}1.38\,\runs{011} & \cellcolor{h2hWin!31!white}30.1 \\
      \texttt{alenex2025\_003} & \cellcolor{h2hWin!12!white}\textbf{3.90}\,\runs{111} & \cellcolor{h2hWin!5!white}1.79\,\runs{111} & \cellcolor{h2hWin!2!white}1.27\,\runs{111} & \cellcolor{h2hWin!4!white}1.52\,\runs{111} & \cellcolor{h2hWin!0!white}1.03\,\runs{100} & \cellcolor{h2hWin!0!white}1.00\,\runs{011} & \cellcolor{h2hWin!1!white}1.10\,\runs{011} & \cellcolor{h2hWin!1!white}1.12\,\runs{101} & \cellcolor{h2hWin!18!white}7.32 \\
      \texttt{alenex2025\_008} & \cellcolor{h2hWin!14!white}\textbf{5.02}\,\runs{111} & \cellcolor{h2hWin!14!white}4.62\,\runs{111} & \cellcolor{h2hWin!6!white}1.88\,\runs{111} & \cellcolor{h2hWin!10!white}2.90\,\runs{111} & \cellcolor{h2hWin!5!white}1.81\,\runs{111} & \cellcolor{h2hWin!4!white}1.63\,\runs{110} & \cellcolor{h2hWin!11!white}3.55\,\runs{111} & \cellcolor{h2hWin!7!white}2.29\,\runs{111} & \cellcolor{h2hWin!18!white}7.78 \\
      \texttt{alenex2025\_014} & \cellcolor{h2hWin!43!white}\textcolor{white}{\textbf{127}}\,\runs{111} & \cellcolor{h2hWin!34!white}41.9\,\runs{111} & \cellcolor{h2hWin!9!white}2.80\,\runs{111} & \cellcolor{h2hWin!4!white}1.59\,\runs{111} & \cellcolor{h2hWin!2!white}1.26\,\runs{010} & \cellcolor{h2hWin!12!white}3.98\,\runs{110} & \cellcolor{h2hWin!19!white}8.65\,\runs{111} & \cellcolor{h2hWin!2!white}1.30\,\runs{111} & \cellcolor{h2hWin!57!white}\textcolor{white}{571} \\
      \texttt{alenex2026\_006} & \cellcolor{h2hWin!19!white}7.92\,\runs{111} & \cellcolor{h2hWin!21!white}\textbf{10.6}\,\runs{111} & \cellcolor{h2hWin!6!white}1.88\,\runs{111} & \cellcolor{h2hWin!14!white}4.54\,\runs{111} & \cellcolor{h2hWin!3!white}1.34\,\runs{101} & \cellcolor{h2hWin!7!white}2.22\,\runs{111} & \cellcolor{h2hWin!9!white}2.61\,\runs{101} & \cellcolor{h2hWin!10!white}3.10\,\runs{110} & \cellcolor{h2hWin!23!white}13.0 \\
      \texttt{alenex2026\_008} & \cellcolor{h2hWin!49!white}\textcolor{white}{223}\,\runs{111} & \cellcolor{h2hWin!49!white}\textcolor{white}{\textbf{245}}\,\runs{111} & \cellcolor{h2hWin!27!white}20.5\,\runs{111} & \cellcolor{h2hWin!31!white}31.0\,\runs{111} & \cellcolor{h2hWin!32!white}34.0\,\runs{111} & \cellcolor{h2hWin!27!white}20.2\,\runs{111} & \cellcolor{h2hWin!31!white}31.0\,\runs{111} & \cellcolor{h2hWin!26!white}17.2\,\runs{111} & \cellcolor{h2hWin!53!white}\textcolor{white}{380} \\
      \texttt{alenex2026\_010} & \cellcolor{h2hWin!52!white}\textcolor{white}{\textbf{325}}\,\runs{111} & \cellcolor{h2hWin!24!white}13.9\,\runs{110} & \cellcolor{h2hWin!27!white}20.3\,\runs{111} & \cellcolor{h2hWin!32!white}34.7\,\runs{111} & \cellcolor{h2hWin!37!white}63.3\,\runs{111} & \cellcolor{h2hWin!20!white}9.36\,\runs{011} & \cellcolor{h2hWin!0!white}1.00\,\runs{000} & \cellcolor{h2hWin!10!white}3.07\,\runs{001} & \cellcolor{h2hWin!57!white}\textcolor{white}{578} \\
      \texttt{alenex2026\_013} & \cellcolor{h2hWin!61!white}\textcolor{white}{901}\,\runs{111} & \cellcolor{h2hWin!62!white}\textcolor{white}{\textbf{3032}}\,\runs{111} & \cellcolor{h2hWin!20!white}9.22\,\runs{111} & \cellcolor{h2hWin!29!white}25.7\,\runs{111} & \cellcolor{h2hWin!16!white}5.89\,\runs{110} & \cellcolor{h2hWin!2!white}1.30\,\runs{010} & \cellcolor{h2hWin!5!white}1.73\,\runs{111} & \cellcolor{h2hWin!4!white}1.61\,\runs{101} & \cellcolor{h2hWin!62!white}\textcolor{white}{3185} \\
      \texttt{esa2024\_018} & \cellcolor{h2hWin!13!white}4.09\,\runs{111} & \cellcolor{h2hWin!16!white}\textbf{5.95}\,\runs{111} & \cellcolor{h2hWin!3!white}1.34\,\runs{010} & \cellcolor{h2hWin!5!white}1.77\,\runs{101} & \cellcolor{h2hWin!4!white}1.55\,\runs{011} & \cellcolor{h2hWin!7!white}2.07\,\runs{111} & \cellcolor{h2hWin!6!white}1.93\,\runs{111} & \cellcolor{h2hWin!8!white}2.53\,\runs{111} & \cellcolor{h2hWin!19!white}8.01 \\
      \texttt{esa2024\_053} & \cellcolor{h2hWin!10!white}3.16\,\runs{111} & \cellcolor{h2hWin!16!white}\textbf{5.97}\,\runs{111} & \cellcolor{h2hWin!6!white}1.87\,\runs{111} & \cellcolor{h2hWin!12!white}3.83\,\runs{111} & \cellcolor{h2hWin!14!white}4.99\,\runs{111} & \cellcolor{h2hWin!5!white}1.84\,\runs{011} & \cellcolor{h2hWin!9!white}2.76\,\runs{111} & \cellcolor{h2hWin!2!white}1.21\,\runs{001} & \cellcolor{h2hWin!18!white}7.54 \\
      \texttt{esa2024\_094} & \cellcolor{h2hWin!38!white}\textbf{71.7}\,\runs{111} & \cellcolor{h2hWin!18!white}7.53\,\runs{111} & \cellcolor{h2hWin!10!white}3.04\,\runs{011} & \cellcolor{h2hWin!2!white}1.19\,\runs{010} & \cellcolor{h2hWin!4!white}1.62\,\runs{101} & \cellcolor{h2hWin!12!white}3.74\,\runs{110} & \cellcolor{h2hWin!10!white}3.05\,\runs{101} & \cellcolor{h2hWin!3!white}1.42\,\runs{100} & \cellcolor{h2hWin!42!white}113 \\
      \texttt{esa2024\_097} & \cellcolor{h2hWin!22!white}\textbf{11.1}\,\runs{111} & \cellcolor{h2hWin!21!white}10.7\,\runs{111} & \cellcolor{h2hWin!14!white}4.67\,\runs{111} & \cellcolor{h2hWin!14!white}4.70\,\runs{111} & \cellcolor{h2hWin!8!white}2.41\,\runs{011} & \cellcolor{h2hWin!6!white}2.02\,\runs{100} & \cellcolor{h2hWin!10!white}3.07\,\runs{110} & \cellcolor{h2hWin!6!white}2.01\,\runs{011} & \cellcolor{h2hWin!25!white}16.0 \\
      \texttt{esa2024\_102} & \cellcolor{h2hWin!18!white}7.45\,\runs{011} & \cellcolor{h2hWin!36!white}\textbf{53.3}\,\runs{111} & \cellcolor{h2hWin!16!white}5.98\,\runs{111} & \cellcolor{h2hWin!17!white}6.36\,\runs{111} & \cellcolor{h2hWin!13!white}4.13\,\runs{111} & \cellcolor{h2hWin!13!white}4.32\,\runs{011} & \cellcolor{h2hWin!7!white}2.13\,\runs{101} & \cellcolor{h2hWin!9!white}2.74\,\runs{110} & \cellcolor{h2hWin!43!white}\textcolor{white}{115} \\
      \texttt{esa2025\_023} & \cellcolor{h2hWin!53!white}\textcolor{white}{\textbf{375}}\,\runs{111} & \cellcolor{h2hWin!50!white}\textcolor{white}{262}\,\runs{111} & \cellcolor{h2hWin!31!white}31.8\,\runs{111} & \cellcolor{h2hWin!25!white}16.4\,\runs{111} & \cellcolor{h2hWin!27!white}20.4\,\runs{111} & \cellcolor{h2hWin!18!white}7.45\,\runs{111} & \cellcolor{h2hWin!14!white}4.67\,\runs{111} & \cellcolor{h2hWin!17!white}6.50\,\runs{111} & \cellcolor{h2hWin!54!white}\textcolor{white}{417} \\
      \texttt{esa2025\_055} & \cellcolor{h2hWin!19!white}\textbf{8.35}\,\runs{111} & \cellcolor{h2hWin!16!white}5.82\,\runs{111} & \cellcolor{h2hWin!11!white}3.35\,\runs{111} & \cellcolor{h2hWin!5!white}1.80\,\runs{111} & \cellcolor{h2hWin!1!white}1.18\,\runs{011} & \cellcolor{h2hWin!8!white}2.38\,\runs{110} & \cellcolor{h2hWin!4!white}1.52\,\runs{101} & \cellcolor{h2hWin!5!white}1.68\,\runs{111} & \cellcolor{h2hWin!21!white}10.8 \\
      \texttt{esa2025\_060} & \cellcolor{h2hWin!1!white}1.11\,\runs{101} & \cellcolor{h2hWin!2!white}\textbf{1.21}\,\runs{111} & \cellcolor{h2hWin!1!white}1.08\,\runs{111} & \cellcolor{h2hWin!1!white}1.12\,\runs{111} & \cellcolor{h2hWin!0!white}1.01\,\runs{011} & \cellcolor{h2hWin!0!white}1.02\,\runs{111} & \cellcolor{h2hWin!0!white}1.01\,\runs{111} & \cellcolor{h2hWin!0!white}1.03\,\runs{111} & \cellcolor{h2hWin!2!white}1.26 \\
      \texttt{esa2025\_061} & \cellcolor{h2hWin!48!white}\textcolor{white}{\textbf{205}}\,\runs{111} & \cellcolor{h2hWin!34!white}45.8\,\runs{111} & \cellcolor{h2hWin!28!white}22.9\,\runs{101} & \cellcolor{h2hWin!40!white}83.3\,\runs{111} & \cellcolor{h2hWin!42!white}105\,\runs{111} & \cellcolor{h2hWin!10!white}2.88\,\runs{010} & \cellcolor{h2hWin!41!white}95.9\,\runs{111} & \cellcolor{h2hWin!13!white}4.10\,\runs{011} & \cellcolor{h2hWin!55!white}\textcolor{white}{440} \\
      \texttt{esa2025\_097} & \cellcolor{h2hWin!6!white}2.03\,\runs{001} & \cellcolor{h2hWin!19!white}\textbf{8.09}\,\runs{111} & \cellcolor{h2hWin!3!white}1.34\,\runs{011} & \cellcolor{h2hWin!2!white}1.21\,\runs{110} & \cellcolor{h2hWin!1!white}1.08\,\runs{010} & \cellcolor{h2hWin!4!white}1.54\,\runs{111} & \cellcolor{h2hWin!0!white}1.00\,\runs{000} & \cellcolor{h2hWin!0!white}1.01\,\runs{011} & \cellcolor{h2hWin!26!white}18.9 \\
      \texttt{esa2026\_003} & \cellcolor{h2hWin!23!white}\textbf{12.8}\,\runs{111} & \cellcolor{h2hWin!13!white}4.23\,\runs{111} & \cellcolor{h2hWin!15!white}5.09\,\runs{111} & \cellcolor{h2hWin!2!white}1.30\,\runs{110} & \cellcolor{h2hWin!0!white}1.03\,\runs{111} & \cellcolor{h2hWin!9!white}2.63\,\runs{110} & \cellcolor{h2hWin!16!white}6.13\,\runs{111} & \cellcolor{h2hWin!4!white}1.49\,\runs{001} & \cellcolor{h2hWin!28!white}22.5 \\
      \texttt{esa2026\_007} & \cellcolor{h2hWin!8!white}\textbf{2.39}\,\runs{011} & \cellcolor{h2hWin!1!white}1.16\,\runs{111} & \cellcolor{h2hWin!1!white}1.13\,\runs{110} & \cellcolor{h2hWin!7!white}2.18\,\runs{111} & \cellcolor{h2hWin!0!white}1.04\,\runs{111} & \cellcolor{h2hWin!0!white}1.05\,\runs{111} & \cellcolor{h2hWin!0!white}1.02\,\runs{011} & \cellcolor{h2hWin!0!white}1.01\,\runs{111} & \cellcolor{h2hWin!17!white}6.62 \\
      \texttt{esa2026\_010} & \cellcolor{h2hWin!16!white}\textbf{6.05}\,\runs{111} & \cellcolor{h2hWin!0!white}1.03\,\runs{111} & \cellcolor{h2hWin!6!white}1.93\,\runs{110} & \cellcolor{h2hWin!7!white}2.13\,\runs{010} & \cellcolor{h2hWin!3!white}1.46\,\runs{011} & \cellcolor{h2hWin!0!white}1.00\,\runs{000} & \cellcolor{h2hWin!10!white}3.17\,\runs{011} & \cellcolor{h2hWin!3!white}1.46\,\runs{001} & \cellcolor{h2hWin!24!white}14.7 \\
      \texttt{esa2026\_013} & \cellcolor{h2hWin!62!white}\textcolor{white}{\textbf{1080}}\,\runs{111} & \cellcolor{h2hWin!20!white}9.60\,\runs{111} & \cellcolor{h2hWin!13!white}4.38\,\runs{110} & \cellcolor{h2hWin!12!white}3.67\,\runs{111} & \cellcolor{h2hWin!18!white}7.14\,\runs{111} & \cellcolor{h2hWin!6!white}2.00\,\runs{110} & \cellcolor{h2hWin!24!white}14.5\,\runs{111} & \cellcolor{h2hWin!3!white}1.38\,\runs{111} & \cellcolor{h2hWin!62!white}\textcolor{white}{1249} \\
      \texttt{esa2026\_016} & \cellcolor{h2hWin!11!white}3.27\,\runs{111} & \cellcolor{h2hWin!15!white}\textbf{5.40}\,\runs{111} & \cellcolor{h2hWin!7!white}2.24\,\runs{111} & \cellcolor{h2hWin!5!white}1.78\,\runs{111} & \cellcolor{h2hWin!6!white}1.88\,\runs{101} & \cellcolor{h2hWin!4!white}1.58\,\runs{101} & \cellcolor{h2hWin!4!white}1.55\,\runs{111} & \cellcolor{h2hWin!5!white}1.68\,\runs{111} & \cellcolor{h2hWin!16!white}6.19 \\
      \texttt{esa2026\_017} & \cellcolor{h2hWin!40!white}\textbf{83.2}\,\runs{111} & \cellcolor{h2hWin!14!white}4.91\,\runs{010} & \cellcolor{h2hWin!32!white}35.6\,\runs{111} & \cellcolor{h2hWin!33!white}37.5\,\runs{111} & \cellcolor{h2hWin!28!white}21.8\,\runs{110} & \cellcolor{h2hWin!20!white}9.60\,\runs{110} & \cellcolor{h2hWin!20!white}9.59\,\runs{111} & \cellcolor{h2hWin!30!white}27.3\,\runs{111} & \cellcolor{h2hWin!45!white}\textcolor{white}{151} \\
      \texttt{esa2026\_018} & \cellcolor{h2hWin!5!white}1.74\,\runs{111} & \cellcolor{h2hWin!6!white}\textbf{2.02}\,\runs{111} & \cellcolor{h2hWin!1!white}1.15\,\runs{111} & \cellcolor{h2hWin!1!white}1.09\,\runs{111} & \cellcolor{h2hWin!1!white}1.17\,\runs{111} & \cellcolor{h2hWin!1!white}1.16\,\runs{111} & \cellcolor{h2hWin!1!white}1.07\,\runs{111} & \cellcolor{h2hWin!0!white}1.01\,\runs{111} & \cellcolor{h2hWin!8!white}2.33 \\
      \texttt{esa2026\_022} & \cellcolor{h2hWin!13!white}4.49\,\runs{111} & \cellcolor{h2hWin!15!white}\textbf{5.58}\,\runs{111} & \cellcolor{h2hWin!7!white}2.12\,\runs{110} & \cellcolor{h2hWin!6!white}1.92\,\runs{111} & \cellcolor{h2hWin!8!white}2.50\,\runs{111} & \cellcolor{h2hWin!7!white}2.11\,\runs{111} & \cellcolor{h2hWin!3!white}1.47\,\runs{111} & \cellcolor{h2hWin!9!white}2.68\,\runs{111} & \cellcolor{h2hWin!16!white}5.98 \\
      \texttt{esa2026\_023} & \cellcolor{h2hWin!55!white}\textcolor{white}{\textbf{467}}\,\runs{111} & \cellcolor{h2hWin!54!white}\textcolor{white}{426}\,\runs{111} & \cellcolor{h2hWin!41!white}91.2\,\runs{111} & \cellcolor{h2hWin!42!white}112\,\runs{111} & \cellcolor{h2hWin!48!white}\textcolor{white}{200}\,\runs{111} & \cellcolor{h2hWin!42!white}113\,\runs{111} & \cellcolor{h2hWin!30!white}28.3\,\runs{111} & \cellcolor{h2hWin!44!white}\textcolor{white}{141}\,\runs{111} & \cellcolor{h2hWin!57!white}\textcolor{white}{601} \\
      \texttt{sea2024\_003} & \cellcolor{h2hWin!24!white}14.6\,\runs{111} & \cellcolor{h2hWin!33!white}\textbf{39.0}\,\runs{111} & \cellcolor{h2hWin!19!white}7.94\,\runs{111} & \cellcolor{h2hWin!12!white}3.80\,\runs{111} & \cellcolor{h2hWin!18!white}7.67\,\runs{111} & \cellcolor{h2hWin!10!white}3.04\,\runs{111} & \cellcolor{h2hWin!2!white}1.24\,\runs{110} & \cellcolor{h2hWin!9!white}2.80\,\runs{111} & \cellcolor{h2hWin!35!white}50.9 \\
      \texttt{sea2024\_008} & \cellcolor{h2hWin!26!white}\textbf{18.9}\,\runs{111} & \cellcolor{h2hWin!24!white}14.6\,\runs{111} & \cellcolor{h2hWin!6!white}1.89\,\runs{111} & \cellcolor{h2hWin!8!white}2.45\,\runs{101} & \cellcolor{h2hWin!12!white}3.77\,\runs{110} & \cellcolor{h2hWin!7!white}2.30\,\runs{111} & \cellcolor{h2hWin!11!white}3.27\,\runs{110} & \cellcolor{h2hWin!9!white}2.72\,\runs{110} & \cellcolor{h2hWin!29!white}25.4 \\
      \texttt{sea2024\_011} & \cellcolor{h2hWin!57!white}\textcolor{white}{\textbf{580}}\,\runs{111} & \cellcolor{h2hWin!49!white}\textcolor{white}{229}\,\runs{111} & \cellcolor{h2hWin!19!white}8.05\,\runs{111} & \cellcolor{h2hWin!4!white}1.59\,\runs{101} & \cellcolor{h2hWin!11!white}3.57\,\runs{010} & \cellcolor{h2hWin!0!white}1.00\,\runs{000} & \cellcolor{h2hWin!13!white}4.16\,\runs{111} & \cellcolor{h2hWin!8!white}2.48\,\runs{110} & \cellcolor{h2hWin!59!white}\textcolor{white}{743} \\
      \texttt{sea2024\_014} & \cellcolor{h2hWin!15!white}\textbf{5.14}\,\runs{111} & \cellcolor{h2hWin!13!white}4.37\,\runs{111} & \cellcolor{h2hWin!0!white}1.00\,\runs{000} & \cellcolor{h2hWin!1!white}1.09\,\runs{110} & \cellcolor{h2hWin!3!white}1.36\,\runs{101} & \cellcolor{h2hWin!0!white}1.03\,\runs{001} & \cellcolor{h2hWin!0!white}1.04\,\runs{111} & \cellcolor{h2hWin!0!white}1.00\,\runs{000} & \cellcolor{h2hWin!30!white}28.5 \\
      \texttt{sea2024\_015} & \cellcolor{h2hWin!62!white}\textcolor{white}{\textbf{1177}}\,\runs{111} & \cellcolor{h2hWin!62!white}\textcolor{white}{1134}\,\runs{111} & \cellcolor{h2hWin!62!white}\textcolor{white}{976}\,\runs{111} & \cellcolor{h2hWin!58!white}\textcolor{white}{623}\,\runs{111} & \cellcolor{h2hWin!60!white}\textcolor{white}{842}\,\runs{111} & \cellcolor{h2hWin!58!white}\textcolor{white}{634}\,\runs{111} & \cellcolor{h2hWin!34!white}44.3\,\runs{011} & \cellcolor{h2hWin!51!white}\textcolor{white}{288}\,\runs{111} & \cellcolor{h2hWin!62!white}\textcolor{white}{1601} \\
      \texttt{sea2024\_020} & \cellcolor{h2hWin!10!white}3.16\,\runs{111} & \cellcolor{h2hWin!11!white}\textbf{3.26}\,\runs{111} & \cellcolor{h2hWin!8!white}2.43\,\runs{011} & \cellcolor{h2hWin!8!white}2.55\,\runs{111} & \cellcolor{h2hWin!0!white}1.00\,\runs{000} & \cellcolor{h2hWin!0!white}1.00\,\runs{100} & \cellcolor{h2hWin!7!white}2.15\,\runs{111} & \cellcolor{h2hWin!0!white}1.01\,\runs{011} & \cellcolor{h2hWin!12!white}3.83 \\
      \texttt{sea2024\_022} & \cellcolor{h2hWin!52!white}\textcolor{white}{\textbf{318}}\,\runs{111} & \cellcolor{h2hWin!46!white}\textcolor{white}{164}\,\runs{111} & \cellcolor{h2hWin!35!white}51.8\,\runs{111} & \cellcolor{h2hWin!43!white}\textcolor{white}{122}\,\runs{111} & \cellcolor{h2hWin!47!white}\textcolor{white}{196}\,\runs{111} & \cellcolor{h2hWin!47!white}\textcolor{white}{191}\,\runs{111} & \cellcolor{h2hWin!39!white}77.2\,\runs{111} & \cellcolor{h2hWin!44!white}\textcolor{white}{128}\,\runs{111} & \cellcolor{h2hWin!54!white}\textcolor{white}{415} \\
      \texttt{sea2024\_023} & \cellcolor{h2hWin!34!white}\textbf{46.6}\,\runs{111} & \cellcolor{h2hWin!20!white}9.67\,\runs{111} & \cellcolor{h2hWin!25!white}16.6\,\runs{111} & \cellcolor{h2hWin!8!white}2.44\,\runs{111} & \cellcolor{h2hWin!10!white}2.95\,\runs{110} & \cellcolor{h2hWin!11!white}3.48\,\runs{011} & \cellcolor{h2hWin!5!white}1.82\,\runs{011} & \cellcolor{h2hWin!6!white}1.94\,\runs{101} & \cellcolor{h2hWin!46!white}\textcolor{white}{170} \\
      \texttt{sea2025\_003} & \cellcolor{h2hWin!38!white}71.0\,\runs{111} & \cellcolor{h2hWin!38!white}\textbf{71.0}\,\runs{111} & \cellcolor{h2hWin!14!white}4.96\,\runs{111} & \cellcolor{h2hWin!20!white}9.17\,\runs{011} & \cellcolor{h2hWin!22!white}11.3\,\runs{111} & \cellcolor{h2hWin!33!white}41.0\,\runs{111} & \cellcolor{h2hWin!27!white}20.1\,\runs{111} & \cellcolor{h2hWin!22!white}11.6\,\runs{111} & \cellcolor{h2hWin!41!white}91.4 \\
      \texttt{sea2025\_010} & \cellcolor{h2hWin!29!white}\textbf{25.2}\,\runs{111} & \cellcolor{h2hWin!24!white}13.9\,\runs{111} & \cellcolor{h2hWin!19!white}8.26\,\runs{111} & \cellcolor{h2hWin!7!white}2.15\,\runs{011} & \cellcolor{h2hWin!2!white}1.30\,\runs{010} & \cellcolor{h2hWin!8!white}2.51\,\runs{010} & \cellcolor{h2hWin!14!white}4.88\,\runs{101} & \cellcolor{h2hWin!2!white}1.28\,\runs{011} & \cellcolor{h2hWin!30!white}29.9 \\
      \texttt{sea2025\_018} & \cellcolor{h2hWin!50!white}\textcolor{white}{\textbf{255}}\,\runs{111} & \cellcolor{h2hWin!42!white}109\,\runs{111} & \cellcolor{h2hWin!28!white}22.1\,\runs{111} & \cellcolor{h2hWin!32!white}35.4\,\runs{111} & \cellcolor{h2hWin!22!white}11.7\,\runs{110} & \cellcolor{h2hWin!29!white}25.7\,\runs{111} & \cellcolor{h2hWin!31!white}31.5\,\runs{111} & \cellcolor{h2hWin!20!white}9.03\,\runs{101} & \cellcolor{h2hWin!51!white}\textcolor{white}{294} \\
      \texttt{sea2025\_020} & \cellcolor{h2hWin!13!white}\textbf{4.38}\,\runs{111} & \cellcolor{h2hWin!9!white}2.70\,\runs{111} & \cellcolor{h2hWin!9!white}2.64\,\runs{111} & \cellcolor{h2hWin!6!white}1.97\,\runs{111} & \cellcolor{h2hWin!2!white}1.30\,\runs{111} & \cellcolor{h2hWin!3!white}1.36\,\runs{101} & \cellcolor{h2hWin!1!white}1.16\,\runs{111} & \cellcolor{h2hWin!4!white}1.50\,\runs{111} & \cellcolor{h2hWin!16!white}5.72 \\
      \texttt{sea2025\_024} & \cellcolor{h2hWin!62!white}\textcolor{white}{\textbf{1401}}\,\runs{111} & \cellcolor{h2hWin!61!white}\textcolor{white}{939}\,\runs{111} & \cellcolor{h2hWin!42!white}111\,\runs{111} & \cellcolor{h2hWin!39!white}80.9\,\runs{111} & \cellcolor{h2hWin!41!white}100\,\runs{111} & \cellcolor{h2hWin!42!white}102\,\runs{111} & \cellcolor{h2hWin!31!white}32.3\,\runs{111} & \cellcolor{h2hWin!35!white}48.8\,\runs{111} & \cellcolor{h2hWin!62!white}\textcolor{white}{2098} \\
      \texttt{sea2026\_001} & \cellcolor{h2hWin!44!white}\textcolor{white}{140}\,\runs{111} & \cellcolor{h2hWin!44!white}\textcolor{white}{\textbf{141}}\,\runs{111} & \cellcolor{h2hWin!19!white}8.25\,\runs{011} & \cellcolor{h2hWin!25!white}15.7\,\runs{111} & \cellcolor{h2hWin!28!white}23.2\,\runs{111} & \cellcolor{h2hWin!33!white}39.7\,\runs{111} & \cellcolor{h2hWin!15!white}5.35\,\runs{111} & \cellcolor{h2hWin!20!white}8.97\,\runs{111} & \cellcolor{h2hWin!48!white}\textcolor{white}{210} \\
      \texttt{sea2026\_008} & \cellcolor{h2hWin!46!white}\textcolor{white}{\textbf{162}}\,\runs{111} & \cellcolor{h2hWin!43!white}\textcolor{white}{118}\,\runs{111} & \cellcolor{h2hWin!17!white}6.90\,\runs{011} & \cellcolor{h2hWin!30!white}27.6\,\runs{111} & \cellcolor{h2hWin!24!white}13.9\,\runs{111} & \cellcolor{h2hWin!21!white}10.1\,\runs{101} & \cellcolor{h2hWin!6!white}1.85\,\runs{001} & \cellcolor{h2hWin!15!white}5.41\,\runs{110} & \cellcolor{h2hWin!50!white}\textcolor{white}{254} \\
      \texttt{sea2026\_009} & \cellcolor{h2hWin!31!white}31.7\,\runs{111} & \cellcolor{h2hWin!32!white}\textbf{35.0}\,\runs{111} & \cellcolor{h2hWin!7!white}2.25\,\runs{111} & \cellcolor{h2hWin!10!white}3.00\,\runs{111} & \cellcolor{h2hWin!13!white}4.08\,\runs{111} & \cellcolor{h2hWin!4!white}1.63\,\runs{101} & \cellcolor{h2hWin!1!white}1.13\,\runs{110} & \cellcolor{h2hWin!0!white}1.02\,\runs{110} & \cellcolor{h2hWin!42!white}114 \\
      \texttt{sea2026\_017} & \cellcolor{h2hWin!25!white}15.6\,\runs{101} & \cellcolor{h2hWin!30!white}\textbf{26.9}\,\runs{111} & \cellcolor{h2hWin!11!white}3.25\,\runs{111} & \cellcolor{h2hWin!16!white}5.69\,\runs{111} & \cellcolor{h2hWin!5!white}1.70\,\runs{101} & \cellcolor{h2hWin!10!white}3.09\,\runs{110} & \cellcolor{h2hWin!10!white}3.02\,\runs{111} & \cellcolor{h2hWin!5!white}1.83\,\runs{001} & \cellcolor{h2hWin!37!white}64.8 \\
      \texttt{sea2026\_022} & \cellcolor{h2hWin!31!white}31.6\,\runs{111} & \cellcolor{h2hWin!35!white}\textbf{48.4}\,\runs{111} & \cellcolor{h2hWin!17!white}6.81\,\runs{101} & \cellcolor{h2hWin!13!white}4.15\,\runs{011} & \cellcolor{h2hWin!21!white}10.2\,\runs{101} & \cellcolor{h2hWin!17!white}6.90\,\runs{111} & \cellcolor{h2hWin!20!white}9.81\,\runs{111} & \cellcolor{h2hWin!21!white}10.6\,\runs{110} & \cellcolor{h2hWin!41!white}99.0 \\
      \texttt{sea2026\_026} & \cellcolor{h2hWin!28!white}\textbf{22.2}\,\runs{111} & \cellcolor{h2hWin!15!white}5.32\,\runs{111} & \cellcolor{h2hWin!14!white}4.87\,\runs{011} & \cellcolor{h2hWin!18!white}7.38\,\runs{111} & \cellcolor{h2hWin!20!white}8.89\,\runs{111} & \cellcolor{h2hWin!15!white}5.03\,\runs{111} & \cellcolor{h2hWin!20!white}9.48\,\runs{111} & \cellcolor{h2hWin!23!white}12.4\,\runs{111} & \cellcolor{h2hWin!30!white}28.4 \\
      \midrule
      \textit{Speedup (Table~\ref{tab:main})} & \textbf{30.2} & \textbf{20.5} & \textbf{6.10} & \textbf{6.07} & \textbf{5.48} & \textbf{4.36} & \textbf{4.33} & \textbf{3.62} & \\
      \bottomrule
    \end{tabular}
  \end{center}
\end{table}

\subsection{Repeatability Across Attempts and Inputs}\label{app:repeat}
A user deciding whether to adopt a solver may care about the slowest input relative to the baseline. For a threshold $\tau$, we count a task when at least two of the three attempts pass verification and meet the threshold. With $s_{ikj}$ denoting the median paired speedup on input $j$ of task $i$ for attempt $k$ of one model, the statistic for that attempt is either
\[
  A_{ik} = \geomean_j s_{ikj}\qquad\text{or}\qquad L_{ik}=\min_j s_{ikj}.
\]
We set both statistics to zero for a failed attempt. A task counts if the median across the three values of $A_{ik}$ or $L_{ik}$ reaches the threshold. For $1.05$ we use a strict inequality to match the pairwise tie rule. The intersection requires each model to qualify on the same task, possibly on different attempts.

\begin{table}[H]
\caption{Tasks meeting each threshold in at least two attempts. \emph{Every} uses the lowest speedup across the measured inputs in that attempt. \emph{Both} counts tasks common to GPT and Claude. The restricted set contains 34 exact tasks with C++ or Rust baselines and no solver substitution.}\label{tab:repeat}
\centering\fontsize{8.4}{10.1}\selectfont
\setlength{\tabcolsep}{4.7pt}\renewcommand{\arraystretch}{1.18}
\begin{tabular}{llrrrrrrrrrr}
\toprule\rowcolor{tabHead}
Tasks & Inputs & Gain & GPT & Claude & Kimi & DeepSeek & GLM & Grok & Hy4 & MiniMax & Both\\
\midrule
\inputrows tables/repeat_body.tex 
\bottomrule
\end{tabular}
\end{table}

\paragraph{Language of the submissions.}
On 21 of the 34 restricted tasks, both GPT and Claude reached $2\times$ on every input in at least two attempts (\cref{tab:repeat}). We checked the source changes and build scripts of all 120 qualifying submissions for evidence that they retained the baseline language. We excluded the Cython wrapper and submissions that changed both C++ and Rust code. On 18 of the 21 tasks, the source and build files indicate that each model met the threshold at least twice in the baseline language.

\paragraph{A worked example.}
On \texttt{alenex2025\_002} the three GPT submissions achieve geometric means of $10.46\times$, $13.86\times$, and $13.35\times$. Their slowest relative inputs give $0.63\times$, $1.04\times$, and $0.78\times$. This task counts for GPT at $10\times$ by the mean and fails even at $2\times$ by the minimum. Claude's respective minima are $7.17\times$, $5.17\times$, and $11.61\times$. All three clear $2\times$, but only one clears $10\times$ by the minimum.

\paragraph{Interpretation.}
The minimum speedup depends on the number and diversity of inputs (7--16 per task). Of 443 submissions averaging at least $10\times$, 25 take over 5\% longer than the baseline on at least one input.

\Needspace{22\baselineskip}
\subsection{Additional Score Comparisons}\label{app:comparisons}
\subsubsection{Speedup and the Threshold Curve}\label{app:area}
The score and the threshold curve are linked. Since $\log\max(\spd,1)=\int_1^\infty\ind[\spd\ge\tau]\,d\log\tau$, the logarithm of the primary metric is the area under the $\Beat@\tau$ curve on a logarithmic $\tau$ axis,
\begin{equation}
  \log\gms_{\mM}=\int_1^\infty\Beat_{\mM}@\tau\;d\log\tau,
  \label{eq:area}
\end{equation}
which shows how a model's score is distributed over speedup levels, for instance whether it stems from a few very large speedups or from many moderate ones.

\subsubsection{Pairwise Comparisons}
\label{sec:h2h}
\Cref{eq:gms} captures the magnitude of speedups. Pairwise comparisons measure how often one model beats another.
We include the task baseline as a virtual player with $\spd\equiv1$.
On each task, every run $a$ of player $\mA$ plays every run $b$ of player $\mB$, and the faster run wins unless the two speedups are within a tie band $\tie$:
\begin{equation}
  o(a,b)=
  \begin{cases}
    \text{win}  & \text{if } \spd_a>(1+\tie)\,\spd_b,\\
    \text{loss} & \text{if } \spd_b>(1+\tie)\,\spd_a,\\
    \text{tie}  & \text{otherwise.}
  \end{cases}
  \label{eq:match}
\end{equation}
Each of the $K^2$ pairs of runs on a task carries weight $1/K^2$, so the number of tasks that $\mA$ wins against $\mB$ is, in expectation,
\begin{equation}
  \mathrm{W}_{\mA}(\mB)=\sum_{i=1}^{N}\frac{1}{K^2}\sum_{a,b}\ind[o(a,b)=\text{win}].
  \label{eq:record}
\end{equation}
Comparing the two win counts with the ranking by \cref{eq:gms} helps distinguish frequent wins from large gains on a few tasks.

\input{figures/h2h}
\paragraph{Interpretation.}
With a 5\% tie band, expected wins against the baseline range from 33.7 for MiniMax to 49 for GPT (\cref{fig:h2h}). The higher-scoring model wins the head-to-head comparison in 27 of the 28 pairs. Kimi and DeepSeek are the exception (21.3 versus 24.7 wins). These comparisons count how frequently one program is faster. The primary score also measures the size of the gain.

\begingroup
\setlength{\intextsep}{4pt plus 1pt minus 1pt}
\subsection{Sensitivity Analysis}
\label{app:sensitivity}
We examine sensitivity to timing noise (\cref{app:calibration}), scoring rules, task selection and reviewer flags.

\subsubsection{Tie Band of the Pairwise Comparison}
\label{app:tieband}
At all five tie bands, 27 of 28 pairs follow the Speedup ranking. Only Kimi and DeepSeek swap places (\cref{tab:tieband}).
\begin{table}[H]
  \caption{Pairwise comparison (\cref{eq:record}) for several tie bands $\tie$. \Cref{fig:h2h} uses $\tie=5\%$. \emph{Consistent}: model pairs in which the model with the higher Speedup also wins more tasks. The other columns give the expected numbers of tasks won by each side.}
  \label{tab:tieband}
  \centering
    \fontsize{7.4}{8.8}\selectfont
    \setlength{\aboverulesep}{0pt}\setlength{\belowrulesep}{0pt}
    \renewcommand{\arraystretch}{1.12}
    \setlength{\tabcolsep}{8pt}
    \rowcolors{2}{white}{tabStripe}
    \begin{tabular}{r c c c c}
      \toprule
      \rowcolor{tabHead}
      $\tie$ & \textbf{Consistent} & \textbf{GPT : Baseline} & \textbf{MiniMax : Baseline} & \textbf{GPT : Claude} \\
      \midrule
      0\% & 27/28 & 49.0 : 2.0 & 36.3 : 14.7 & 26.9 : 24.1 \\
      3\% & 27/28 & 49.0 : 2.0 & 34.0 : 13.3 & 26.2 : 23.6 \\
      5\%\,(default) & 27/28 & 49.0 : 2.0 & 33.7 : 13.0 & 25.6 : 22.7 \\
      10\% & 27/28 & 49.0 : 2.0 & 33.0 : 12.0 & 24.2 : 20.8 \\
      20\% & 27/28 & 48.7 : 2.0 & 31.0 : 12.0 & 22.6 : 17.7 \\
      \bottomrule
    \end{tabular}
\end{table}

\subsubsection{Aggregation of the Primary Metric}
\label{app:aggregation}
GPT and Claude lead under all six alternatives in \cref{tab:aggregation}. The smallest second-to-third score ratio is about 1.56 and Kendall's $\tau$ is at least 0.86. Only 30 of 1,052 passing runs are slower than the baseline. Removing the floor changes little, whereas dropping failures moves GLM into third place.
\begin{table}[H]
  \caption{Model scores under alternative aggregations of the run speedups. Columns follow the order of \cref{tab:main}; the best and second best score per row are in bold. $\tau$: Kendall rank correlation with the main ranking.}
  \label{tab:aggregation}
  \centering
    \fontsize{7.4}{8.8}\selectfont
    \setlength{\aboverulesep}{0pt}\setlength{\belowrulesep}{0pt}
    \renewcommand{\arraystretch}{1.12}
    \setlength{\tabcolsep}{4.2pt}
    \rowcolors{2}{white}{tabStripe}
    \begin{tabular}{l r r r r r r r r r}
      \toprule
      \rowcolor{tabHead}
      \textbf{Aggregation} & \icGPT\,GPT & \icClaude\,Claude & \icKimi\,Kimi & \icDeepSeek\,DeepSeek & \icGLM\,GLM & \icGrok\,Grok & \icHY\,Hy4 & \icMiniMax\,MiniMax & $\tau$ \\
      \midrule
      Main (\cref{eq:gms}) & \textbf{30.2} & \textbf{20.5} & 6.10 & 6.07 & 5.48 & 4.36 & 4.33 & 3.62 & 1.00 \\
      Slower runs not clipped to $1\times$ & \textbf{30.2} & \textbf{20.5} & 6.10 & 6.06 & 5.47 & 4.36 & 4.32 & 3.61 & 1.00 \\
      Best of $K$ runs per task & \textbf{46.3} & \textbf{37.8} & 11.4 & 10.2 & 11.2 & 8.00 & 6.90 & 6.41 & 0.93 \\
      Passing runs only & \textbf{34.7} & \textbf{21.8} & 7.76 & 7.37 & 8.43 & 7.34 & 5.68 & 5.28 & 0.86 \\
      Speedups capped at $100\times$ & \textbf{18.6} & \textbf{14.5} & 5.70 & 5.63 & 4.88 & 4.02 & 4.20 & 3.40 & 0.93 \\
      Speedups capped at $10\times$ & \textbf{6.51} & \textbf{5.78} & 3.71 & 3.63 & 2.93 & 2.73 & 3.13 & 2.49 & 0.86 \\
      Median over tasks & \textbf{18.9} & \textbf{10.7} & 4.67 & 3.80 & 2.95 & 2.38 & 3.05 & 2.01 & 0.86 \\
      \bottomrule
    \end{tabular}
\end{table}

\subsubsection{Sensitivity to Task Selection}\label{app:subsets}
After observing the results, we ranked tasks by mean $\log\max(\spd,1)$ over all 24 runs and dropped the same top tasks for every model (\cref{tab:robustness}). Three of the top five belong to the 34 restricted tasks (\cref{tab:repeat}).
\begin{table}[H]
  \caption{Speedup on overlapping task subsets, in multiples of the task baseline. Each row uses the same $n$ tasks for all eight models and the scoring rule in \cref{eq:gms}.}
  \label{tab:robustness}
  \centering\fontsize{8}{9.4}\selectfont
  \setlength{\aboverulesep}{0pt}\setlength{\belowrulesep}{0pt}
  \renewcommand{\arraystretch}{1.14}
  \rowcolors{2}{white}{tabStripe}
  \setlength{\tabcolsep}{8pt}\begin{tabular}{lrrrrrrrrr}
    \toprule\rowcolor{tabHead}
    \textbf{Subset} & \textbf{$n$} & \textbf{GPT} & \textbf{Claude} & \textbf{Kimi} & \textbf{DeepSeek} & \textbf{GLM} & \textbf{Grok} & \textbf{Hy4} & \textbf{MiniMax} \\
    \midrule
    C++ or Rust & 42 & 25.12 & 20.15 & 5.25 & 5.02 & 4.72 & 3.68 & 3.95 & 3.11 \\
    C++ only & 35 & 31.47 & 24.55 & 6.20 & 5.92 & 5.55 & 3.88 & 4.32 & 3.39 \\
    Exact & 45 & 26.85 & 19.09 & 5.73 & 5.88 & 5.07 & 4.56 & 4.25 & 3.44 \\
    Heuristic & 6 & 73.26 & 34.95 & 9.72 & 7.74 & 9.80 & 3.11 & 4.96 & 5.30 \\
    No solver change & 43 & 29.95 & 24.23 & 6.71 & 6.98 & 6.49 & 4.73 & 4.32 & 4.12 \\
    Restricted & 34 & 19.08 & 19.32 & 5.09 & 5.40 & 4.63 & 4.00 & 3.73 & 3.23 \\
    Drop top 5 & 46 & 21.19 & 14.63 & 4.29 & 4.17 & 3.60 & 2.84 & 3.28 & 2.40 \\
    Drop top 10 & 41 & 15.87 & 11.16 & 3.57 & 3.28 & 2.79 & 2.35 & 2.65 & 2.07 \\
    Restricted, drop top 5 & 31 & 13.76 & 14.31 & 3.63 & 3.80 & 3.07 & 2.69 & 2.92 & 2.20 \\
    \bottomrule
  \end{tabular}
\end{table}

The ratio of GPT's score to Claude's is 1.47 overall and 0.99 on the restricted set (paired 95\% bootstrap intervals $[1.09,2.05]$ and $[0.77,1.26]$).
Dropping any one task leaves GPT first ($27.99\times$ to $32.28\times$) and Claude second.

\subsubsection{Reviewer Flags}\label{app:flags}
Scoring all 77 flagged passes at $1\times$ lowers Claude's score from $20.50\times$ to $18.32\times$. GPT had no flags (\cref{tab:annotation}). On the restricted set, the shared $2\times$ counts fall from 28 to 27 by mean and 21 to 20 by minimum (\texttt{sea2024\_023}).

\endgroup

\section{Analysis of Agent Behavior}

\subsection{Optimization Strategies}\label{app:changes}\label{app:labels}
Two submissions can achieve similar speedups while doing very different work. In dynamic set cover (\texttt{sea2026\_026}), elements enter and leave a collection. At each checkpoint the solver reports a family of sets covering all active elements. Across all checkpoints, the solver must use at most as many sets in total as the baseline.

The baseline updates a cover as each element arrives or leaves. Claude's second submission preserves the rules for updating and rebuilding the cover. It changes how the solver stores elements and tracks set membership, reaching $27.48\times$. GPT's second submission reaches $28.43\times$. It also makes updates cheaper, but first looks for a single set that contains every element inserted up to the last checkpoint. If it finds one, that set alone is optimal at every nonempty checkpoint. The solver can then skip all cover updates.

Claude's other two submissions exploit a different property of the task. Only checkpoints require an answer. Both submissions postpone work until a checkpoint, then build a fresh greedy cover when the budget allows. The first also repairs the previous cover and keeps the smaller of the two. This saves updates at the cost of repeatedly solving a new covering problem. These submissions reach $1.68\times$ and $3.26\times$.

Algorithmic changes are more common at higher speedups (\cref{fig:work}a). In 43 model--task pairs, both algorithmic and implementation-only changes passed verification. Within each pair, we compare the two groups by exponentiating the difference in median log speedup (algorithmic minus implementation-only). For Claude on dynamic set cover, this gives $\sqrt{1.68\cdot3.26}/27.48\approx0.085$. Across the 43 pairs the median ratio is $0.99$ (\cref{fig:work}b).
\input{figures/attribution}

The fastest submissions often combine several changes. An LLM reviewed code and agent messages for the three fastest passes above $1.05\times$ per task (\cref{fig:attr-tech,tab:activity}). Of the 128 submissions with an algorithmic primary label, 127 also had a secondary label. A language rewrite accompanied 30 algorithmic changes and was the primary change in just two of the 153 submissions.

\begingroup
\setlength{\intextsep}{7pt plus 1pt minus 1pt}
\begin{table}[H]
  \caption{Changes in the three fastest passing submissions above $1.05\times$ per task, judged from code and agent messages. \emph{Algorithm} counts primary algorithmic changes, \emph{Rewrite} counts language rewrites at either level, and \emph{Both} counts their intersection.}
  \label{tab:activity}
  \centering\fontsize{8}{9.4}\selectfont
  \setlength{\aboverulesep}{0pt}\setlength{\belowrulesep}{0pt}
  \renewcommand{\arraystretch}{1.14}
  \rowcolors{2}{white}{tabStripe}
  \setlength{\tabcolsep}{8pt}\begin{tabular}{lrrrrrrrrr}
    \toprule\rowcolor{tabHead}
    \textbf{Submissions} & \textbf{GPT} & \textbf{Claude} & \textbf{Kimi} & \textbf{DeepSeek} & \textbf{GLM} & \textbf{Grok} & \textbf{Hy4} & \textbf{MiniMax} & \textbf{All} \\
    \midrule
    Selected & 66 & 68 & 3 & 6 & 4 & 1 & 4 & 1 & 153 \\
    Algorithm & 61 & 50 & 3 & 6 & 2 & 1 & 4 & 1 & 128 \\
    Rewrite & 18 & 13 & 0 & 1 & 2 & 0 & 0 & 0 & 34 \\
    Both & 18 & 10 & 0 & 1 & 1 & 0 & 0 & 0 & 30 \\
    \bottomrule
  \end{tabular}
\end{table}

For all 1,224 attempts (\cref{tab:annotation}), GPT-6.1-Sol compared submitted code or diffs with fixed baseline excerpts per task. We withheld model names, outcomes and agent reports. Each substantive label required a file and a verified quotation showing a change to the executed solver. For the repeat review in \cref{sec:attribution}, we hashed model and task identifiers to select one trial per pair.
\begin{table}[H]
\centering
\caption{Source review of all attempts. \emph{Work} indicates a change of algorithm or of the candidates, states, or searches computed. \emph{Impl.} indicates the same apparent method with implementation changes. The last two columns count an additional, overlapping label for a potentially unsupported assumption.}\label{tab:annotation}
\small\setlength{\tabcolsep}{9pt}\renewcommand{\arraystretch}{1.06}\rowcolors{2}{white}{tabStripe}
\begin{tabular}{lrrrrrr}
\toprule\rowcolor{tabHead}Model & Runs & Work & Impl. & Unclear & Flagged & Flagged and passed\\
\midrule
\inputrows tables/annotation_rows.tex
\bottomrule
\end{tabular}
\end{table}

\endgroup

\subsection{Diversity and Complementarity of Solutions}\label{app:complementarity}
A model can improve consistently on the baseline yet produce quite different solutions. In 276 of 408 model--task pairs, all three submissions passed. We compared the submission with the highest geometric mean speedup against each of its two rivals. In 69 pairs, it achieved at least twice the speedup of a rival on one input and the \emph{same rival} achieved at least twice its speedup on another. These reversals span 31 tasks and all eight models.

In fairlet decomposition (\texttt{esa2026\_023}), each anchor needs a prescribed number of points of each color. Each point can go to at most one anchor. The C++ baseline searches for the smallest feasible radius around the anchors by solving a series of flow problems.

Hy4 produced three C++ solutions. The first matches points to slots, one slot per point required by an anchor. The second starts with the nearest candidates for each anchor and doubles the list size if more distant points could improve the solution. The third reuses matches across successive radii. It keeps those still within the radius and augments the remaining flow.
\begin{figure}[H]
\centering
\begin{tikzpicture}[x=1cm,y=1cm,font=\small]
\foreach \name/\y in {Matching/1.12,Pruning/0.66,Reuse/0.20}{
  \node[anchor=east,inner sep=1pt] at (-0.13,\y) {\name};
}
\begin{scope}[xshift=0.00cm]
\node[text=tabAccent,font=\small\bfseries] at (2.22,1.71) {Mean over 10 inputs};
\draw[tabMuted!60] (0,0) -- (0,1.40);
\fill[catA,rounded corners=0.6pt] (0,1.00) rectangle (1.0924,1.25);
\node[anchor=west,inner sep=2pt,font=\small] at (1.0924,1.12) {26.17$\times$};
\fill[catE,rounded corners=0.6pt] (0,0.54) rectangle (1.2986,0.79);
\node[anchor=west,inner sep=2pt,font=\small\bfseries] at (1.2986,0.66) {31.10$\times$};
\fill[catC,rounded corners=0.6pt] (0,0.08) rectangle (1.1652,0.33);
\node[anchor=west,inner sep=2pt,font=\small] at (1.1652,0.20) {27.91$\times$};
\end{scope}
\begin{scope}[xshift=4.94cm]
\node[text=tabAccent,font=\small\bfseries] at (2.22,1.71) {8,000 points, 2 colors};
\draw[tabMuted!60] (0,0) -- (0,1.40);
\fill[catA,rounded corners=0.6pt] (0,1.00) rectangle (3.3038,1.25);
\node[anchor=west,inner sep=2pt,font=\small\bfseries] at (3.3038,1.12) {79.13$\times$};
\fill[catE,rounded corners=0.6pt] (0,0.54) rectangle (0.7291,0.79);
\node[anchor=west,inner sep=2pt,font=\small] at (0.7291,0.66) {17.46$\times$};
\fill[catC,rounded corners=0.6pt] (0,0.08) rectangle (0.8360,0.33);
\node[anchor=west,inner sep=2pt,font=\small] at (0.8360,0.20) {20.02$\times$};
\end{scope}
\begin{scope}[xshift=9.88cm]
\node[text=tabAccent,font=\small\bfseries] at (2.22,1.71) {10,000 points, 3 colors};
\draw[tabMuted!60] (0,0) -- (0,1.40);
\fill[catA,rounded corners=0.6pt] (0,1.00) rectangle (0.1712,1.25);
\node[anchor=west,inner sep=2pt,font=\small] at (0.1712,1.12) {4.10$\times$};
\fill[catE,rounded corners=0.6pt] (0,0.54) rectangle (1.2642,0.79);
\node[anchor=west,inner sep=2pt,font=\small\bfseries] at (1.2642,0.66) {30.28$\times$};
\fill[catC,rounded corners=0.6pt] (0,0.08) rectangle (1.2471,0.33);
\node[anchor=west,inner sep=2pt,font=\small] at (1.2471,0.20) {29.87$\times$};
\end{scope}
\end{tikzpicture}
\caption{Three Hy4 submissions for fairlet decomposition. The left panel shows geometric mean speedups over the same C++ baseline. The other panels show the two inputs on which matching and pruning differ most in each direction. All panels use the same scale.}
\label{fig:complementarity}
\end{figure}
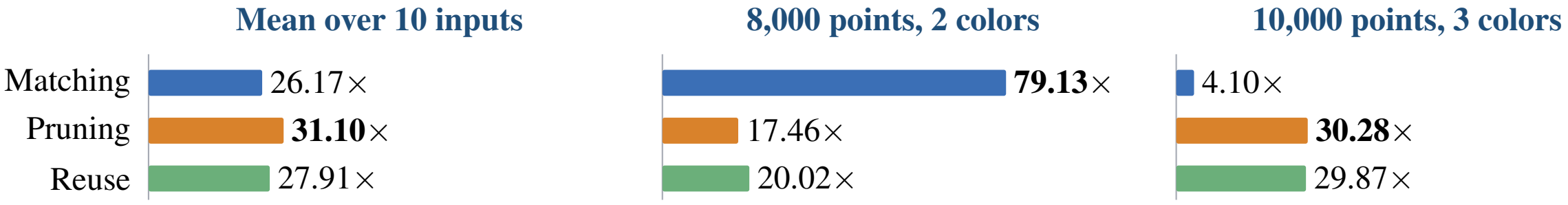

Each solution leads by a different criterion (\cref{fig:complementarity}). Pruning has the highest mean speedup. Matching wins on five of the ten inputs. Reuse has the highest minimum speedup, at $20.02\times$. Matching leads pruning by a factor of $4.5$ on the 8,000-point input, while pruning leads by a factor of $7.4$ on the 10,000-point input. Of the 119 model--task pairs where all three submissions reach $2\times$ on every input, 22 exhibit a twofold reversal.

\Needspace{24\baselineskip}
\subsection{Use of Research Papers}\label{app:access}
Agents used the papers both to test a published rule and to pursue a direction the authors left open.

In group closeness maximization (\texttt{esa2026\_003}), the goal is to choose $k$ vertices to minimize the sum of distances to the nearest selected vertex. The paper shows how to exclude candidates whose closed neighborhoods lie inside those of other vertices. After extracting text from the paper, MiniMax tested this rule on random graphs with 4 to 11 vertices. It enumerated all choices of two or three vertices, then repeated the search with fewer candidates. The two searches agreed on the optimum in every comparison.

For fractional biclique partitioning (\texttt{sea2025\_018}), the authors suggest exploiting symmetry to shrink a linear program. GPT read the paper and later implemented this idea. It grouped edges that are interchangeable under graph symmetries, reducing 294 constraints to 10 on one held-out input. Disabling this step made the solver $1.6$--$2.5\times$ slower on small symmetric matrices and made no difference on random matrices without symmetry (\cref{card:sea2025_018}).

We identified 547 runs with evidence of paper access (\cref{tab:pdf}). We counted a successful PDF read or at least 50 distinct sequences of 12 consecutive words shared by the paper and tool output. We excluded sequences in the task instructions. Pairing each run with the next paper in task-ID order yielded at most 38 matches.
\begin{table}[H]
\centering
\caption{Evidence of paper access over 153 runs per model. Mention counts runs with a tool path or shell command naming \texttt{paper.pdf}. Read counts successful PDF read notifications. Text requires 50 distinct matching sequences. The last columns count a read or text match at each cutoff.}\label{tab:pdf}
\small\setlength{\tabcolsep}{8.2pt}\renewcommand{\arraystretch}{1.07}\rowcolors{2}{white}{tabStripe}
\begin{tabular}{lrrrrrr}
\toprule\rowcolor{tabHead}Model & Mention & Read & Text & Either (10) & Either (50) & Either (100)\\
\midrule
\inputrows tables/pdf_rows.tex
\bottomrule
\end{tabular}
\end{table}

GPT's direct read of the biclique paper counted even though the tool returned no matching text. MiniMax extracted the group closeness paper with a shell command. Many words ran together in the output, leaving no matching sequences. This run falls outside the 547 detected accesses.

\subsection{Failure Modes}\label{app:failures}
MiniMax's experiment tested whether pruning preserved the optimum. The held-out graphs also tested whether the solver could find it in time. The solver passed the development inputs and returned accepted answers on seven held-out graphs. On one of them, a grid, the baseline took $69$ times as long in the first round. On the eighth graph, an airline network, MiniMax timed out (\cref{fig:case}(a)).

Of the 110 submissions that timed out (\cref{fig:attr-fail}), 76 had already returned an accepted answer on another input. In 26 runs the solver took at most a tenth of the baseline time on such an input. We use the first paired timing per input because verification stops at the first failure.

Heuristic tasks accounted for 21 of the 48 wrong answers. All 21 missed the baseline quality target. In 15 cases the objective differed by less than 1\% on the failing input. On weighted rectangle covering (\texttt{alenex2024\_012}), Grok's first submission missed the target by just two units. Its rectangles cost 2,126,649 in total, against the baseline's 2,126,647.

\section{Additional Case Studies}

\subsection{Supplement to the Main Case Study}\label{app:control}

In \cref{sec:case-study}, Claude uses the vertices marked by a failed search to decide whether to search again after an edge deletion. In \cref{fig:certificate}b, an arrow $u\to v$ assigns the edge to $u$. Reversing the arrow transfers one unit of load from $u$ to $v$.

\paragraph{Two deletions from the same graph.}
Start with the graph on the left of the panel. Deleting $x\to u$ reduces the load of $x$ from one to zero. The four shaded vertices still share five edges. At least one of them must carry two, and the current assignment already attains this bound. Claude skips the search.

Now start from the same graph and delete $v\to w$. The load of $v$ also falls from one to zero, but $v$ lies inside the shaded region. A backward search from $v$ finds $u$, whose load is two. Reversing $u\to v$ leaves every vertex with load one. Since the maximum has fallen, Claude rebuilds the marked region. \Cref{card:alenex2025_002} gives the general rule.

\begingroup
\setkeys{Gin}{page=1}
\begin{improvementcard}{alenex2025_002}{alenex2025\_002}{Engineering Fully Dynamic Exact Delta-Orientation Algorithms}{ALENEX 2025}
  \cardmeta{\icClaude~Claude-Opus-5.5}{3}{30.10$\times$}{algorithmic change}{\verif{V1}\,\verif{V2}\,\verif{V3}\,\verif{V4}}{extends a technique of the paper}
  \cardsec{Baseline} ImprovedDynOpt in C++.
  Claude profiled its own reimplementation of this algorithm on a grid with 90,000 vertices and 591,361 updates.
  Of 337,405 forward searches, 101,801 succeeded. The successful searches made 1,924,529 vertex visits and the others made 106,826,952 (\cref{fig:certificate}a).
  \cardsec{Change} Assigning an edge to its tail makes the load in \cref{sec:case-study} equal to the out-degree.
  Write $\Delta$ for the maximum out-degree. Reversing a directed path from a vertex of out-degree $\Delta$ to one of out-degree at most $\Delta-2$ transfers one unit of load between the endpoints. All internal out-degrees stay fixed.
  The submission maintains a vertex set $R$ that contains every vertex of out-degree $\Delta$ and every vertex reachable from them along directed edges, and no vertex of out-degree at most $\Delta-2$.
  When an insertion raises a vertex's out-degree to $\Delta$, the forward search skips vertices in $R$. If it fails, the explored vertices join $R$. If an insertion raises the maximum to $\Delta+1$, the solver first searches from that vertex without skipping $R$. A failed search supplies a new $R$.
  On a deletion whose tail is in $R$ and drops to out-degree $\Delta-2$, a backward search runs inside $R$ only, and the vertices it explores leave $R$ if it fails.
  When $\Delta$ decreases, $R$ is rebuilt.
  \cardsec{Correctness argument} $R$ is closed under out-edges, and its vertices have out-degree at least $\Delta-1$, with at least one of out-degree $\Delta$. Hence $R$ induces more than $(\Delta-1)|R|$ edges and $\lceil|E(R)|/|R|\rceil\ge\Delta$.
  $R$ thus certifies that the current $\Delta$ is optimal, and the updates above preserve its defining invariant.
  \cardsec{Evidence} The core agrees with an exhaustive density oracle after each of 15{,}494 updates in 112 sequences on small graphs.
  Disabling the use and maintenance of $R$ makes the submission $3.79\times$, $14.96\times$ and $41.61\times$ slower on dense update sequences with 40, 100 and 200 vertices, and has little effect on forests.
  \cardsec{Scope} The density certificate is classical, and the paper already shares visited marks within one call of TightenOutdegree. The submission extends this idea by maintaining and invalidating the certificate across updates.
  The speedup of 30.10$\times$ also includes a flat memory layout and faster input handling.
\end{improvementcard}

\endgroup

\paragraph{Isolating the effect of reuse.}
For \cref{fig:certificate}c, we disabled both the maintenance of the marked set $R$ and its use in forward and backward searches. Both variants read the update sequence to allocate space, store edges in the same flat arrays and use the same procedure to reduce the maximum out-degree.
On 112 small sequences, the solver agreed with exhaustive density calculations after each of 15,494 updates. On larger sequences, the two variants gave identical answers.

In each dense cycle, we sample three quarters of all possible edges. We insert them in random order and shuffle them again before deletion. The sequences on 40, 100 and 200 vertices contain 35,100, 89,088 and 238,800 updates, respectively. The path and star sequences each contain 159,840 updates on 1,000 vertices. The benchmark guarantees that the optimum after a deletion is at least two. The example above allows the optimum to fall to one. The diagnostic sequences can even return to the empty graph.

On the 200-vertex graph, reuse reduced vertex visits from 10,679,462 to 1,399,175, including visits to maintain $R$. On paths and stars, both variants made zero visits.

We alternated the order of the variants over five pairs of runs and divided the median time without reuse by the median time with reuse. \texttt{controls.csv} gives the timings and visit counts. \Cref{app:verification} describes the four checks (V1--V4) used for this submission and the four that follow.

\clearpage
\subsection{Cross-Model Comparisons on Two Additional Tasks}\label{app:examples}

\begin{table}[H]
  \caption{Speedups ($\times$) for all 48 attempts on the two tasks in \cref{fig:case}. Each value is the geometric mean over 12 held-out inputs. A dash marks a failure and bold marks the best run on each task.}
  \label{tab:case-comparisons}
  \centering\small
  \setlength{\tabcolsep}{7pt}
  \renewcommand{\arraystretch}{1.08}
  \begin{tabular}{lcrrrrrrrr}
    \toprule
    \rowcolor{tabHead}
    \inputrows tables/case_comparisons.tex
    \bottomrule
  \end{tabular}
\end{table}

\input{figures/case_study}

\paragraph{Group closeness maximization.}
Claude led with its first run ($22.52\times$, \cref{tab:case-comparisons}). It used a Lagrangian lower bound to test whether local search had already found an optimum. Hy4 used an LP relaxation for the same purpose (run~2, $4.07\times$). GPT reformulated the integer program using distance thresholds (run~3, $15.94\times$). Only GPT exceeded $10\times$ in all three runs.

In \cref{fig:case}(a), GPT and Hy4 both reported higher speedups on development inputs than we observed on held-out inputs. The pattern reversed in a larger sample. In 64 runs on 30 tasks, agents reported a single geometric mean speedup. Among the 61 that passed, the median ratio of held-out to reported speedup was $2.56$.

\paragraph{Top-$k$ simple shortest paths.}
The Python baseline of \citet{demidio2026paths} runs Yen's algorithm for each unresolved target. MiniMax and Claude both rewrote it in C++ and sped up these searches. MiniMax reused distances across targets (run~3, $28.99\times$). Claude used distances from the root to guide backward A* searches (run~1, $140.44\times$). GPT's C++ rewrite avoided most individual searches (run~3, $577.55\times$). One multi-source search left only 165 of 190,253 vertices to check. \Cref{card:alenex2026_010} isolates the effect of this test in C++.

\clearpage
\subsection{Notable Algorithmic Improvements}\label{app:improvements}\label{app:verification}

\begin{table}[H]
  \caption{Four improvements by GPT. \emph{Speedup} compares the full submission with the baseline (\cref{eq:speedup}). \emph{Comparison} shows how one change affects runtime or the number of DP states on small synthetic inputs. Timing ratios are preliminary.}
  \label{tab:attempts}
  \vskip 0.05in
  \begin{center}
    \fontsize{7.4}{8.8}\selectfont
    \setlength{\tabcolsep}{3pt}
    \setlength{\aboverulesep}{0pt}\setlength{\belowrulesep}{0pt}
    \renewcommand{\arraystretch}{1.25}
    \rowcolors{2}{white}{tabStripe}
    \begin{tabular}{>{\raggedright\arraybackslash}p{2.15cm} >{\raggedright\arraybackslash}p{1.85cm} >{\raggedleft\arraybackslash}p{1.2cm} >{\raggedright\arraybackslash}p{3.9cm} >{\raggedright\arraybackslash}p{3.9cm} >{\raggedright\arraybackslash}p{2.8cm}}
      \toprule
      \rowcolor{tabHead}
      \textbf{Task} & \textbf{Run} & \textbf{Speedup} & \textbf{Mechanism} & \textbf{Comparison} & \textbf{Original paper} \\
      \midrule
      \texttt{esa2025\_055} & \icGPT\,GPT, run 2 & 10.83$\times$ & Keeping four extrema for two-path MinPathError & 14--2023$\times$ slower (8--16 bubbles) & not described \\
      \texttt{sea2025\_024} & \icGPT\,GPT, run 2 & 1116.17$\times$ & One index for power and eligible children in the tree DP & 63\% fewer states with the change (independent model) & not described \\
      \texttt{alenex2026\_010} & \icGPT\,GPT, run 3 & 577.55$\times$ & One lower bound per target from a shared search & 6.0--16.7$\times$ slower (300--700 vertices) & not described \\
      \texttt{sea2025\_018} & \icGPT\,GPT, run 2 & 293.67$\times$ & One LP constraint per orbit of symmetric edges & 1.6--2.5$\times$ slower on symmetric inputs, no effect without symmetry & proposed in the paper, not implemented \\
      \bottomrule
    \end{tabular}
  \end{center}
\end{table}

\paragraph{Smaller dynamic programs.}
The first two submissions in \cref{tab:attempts} reduce the number of states. Four extreme values summarize exponentially many ways of pairing path segments (\cref{card:esa2025_055}). Sorting edges by cost lets one index specify both a power budget and the children it can reach (\cref{card:sea2025_024}).

\begin{improvementcard}{esa2025_055}{esa2025\_055}{Safe Sequences via Dominators in DAGs for Path-Covering Problems}{ESA 2025}
  \cardmeta{\icGPT~GPT-6.1-Sol}{2}{10.83$\times$}{algorithmic change}{\verif{V1}\,\verif{V2}\,\verif{V3}\,\verif{V4}}{not in the paper}
  \cardsec{Baseline} Computes safe sequences in Python and then solves, for every input graph, a MinPathError ILP whose number of paths $k$ equals the arc width.
  \cardsec{Change} When $k=2$ and the compressed graph is a series of shared arcs and two-branch bubbles, the submission replaces the ILP by a dynamic program.
  At each of the $b$ bubbles the two paths can be swapped, which gives $2^b$ assignments.
  The DP keeps, for each path, only the minimum and maximum coverage of its private arcs and merges assignments with the same four extrema.
  By convention, the first path attains the minimum over all $2b$ branches. Either path can attain the maximum.
  Each remaining extremum has at most $2b$ possible values, one per branch, giving at most $2(2b)^2=8b^2$ states.
  Each final state is optimized exactly by integer interval feasibility and binary search on the slack.
  Graphs of other shapes go to a strengthened interval-flow MIP.
  \cardsec{Correctness argument} Every arc must be covered, so each path takes exactly one branch of every bubble.
  A private arc $a$ of path $i$ imposes $w_i-\rho_i\le f(a)\le w_i+\rho_i$, which depends only on the minimum and maximum of $f$ over the private arcs of path $i$; the shared arcs impose the same constraints under every assignment.
  Assignments with equal extrema therefore admit the same values of $(w_i,\rho_i)$, and merging them loses no optimum.
  \cardsec{Evidence} The extracted DP and path reconstruction agree with an independent oracle (enumeration of path pairs plus integer optimization) on 90 graphs.
  Replacing the merging of states by explicit enumeration of the assignments makes the module 14$\times$, 164$\times$ and 2023$\times$ slower on series of 8, 12 and 16 bubbles.
  In the held-out cases, 36 of the 124 weakly connected subgraphs are solved by the DP, at least two in each of the 10 cases.
  \cardsec{Scope} The other subgraphs use the MIP, so the speedup of 10.83$\times$ combines several changes; V2 and V3 cover only the DP module.
\end{improvementcard}

\begin{improvementcard}{sea2025_024}{sea2025\_024}{A New Relaxation for Tree-Based Problems and Minimum Power-Cost Spanning Trees}{SEA 2025}
  \cardmeta{\icGPT~GPT-6.1-Sol}{2}{1116.17$\times$}{algorithmic change}{\verif{V1}\,\verif{V2}\,\verif{V3}\,\verif{V4}}{not in the paper}
  \cardsec{Baseline} A dynamic program over ng-arborescences in Python, in which the position among a root's candidate children and the root's power range are separate dimensions of the state.
  \cardsec{Change} The submission, written in C++, sorts the neighbors of each vertex by increasing edge cost $c_1\le\dots\le c_d$.
  A state indexed by the prefix $j$ then allows children only among the first $j$ neighbors and charges the root the power $c_j$, so one index replaces the two dimensions.
  In addition, for a fixed prefix and size, a memory set with no higher cost dominates all of its supersets, and the dominated states are discarded.
  \cardsec{Correctness argument} The power of the root is the largest cost among its incident edges. If it is $c_j$, all of its children are among the first $j$ neighbors, so the prefix index enumerates exactly the combinations of power range and children of the baseline DP.
  A smaller memory set admits every extension that a larger one admits, because ng-feasibility only requires disjoint memories.
  The submission computes the same prescribed lower bound, not a stronger relaxation.
  \cardsec{Evidence} The submitted code agrees with an independent DP that keeps the power dimension explicit on 180 instances.
  In an independent model, merging the dimensions reduces the stored states from 101{,}637 to 37{,}102 on 240 small instances.
  Switching off only the dominance filter changes the running time by less than 4\% for $n\le24$ and slows the submission by 1.18$\times$ for $n=30$.
  \cardsec{Scope} The submission also switches to C++ and uses vectorized kernels.
\end{improvementcard}

\clearpage
\paragraph{Sharing work across targets and constraints.}
The shortest path solver in \cref{app:examples} uses one search to bound the cost of missing paths to every target. The last submission groups interchangeable edges in a linear program. On one held-out graph, this reduced 294 edge constraints to ten (\cref{card:sea2025_018}).

\begin{improvementcard}{alenex2026_010}{alenex2026\_010}{On Computing Top-$k$ Simple Shortest Paths from a Single Source}{ALENEX 2026}
  \cardmeta{\icGPT~GPT-6.1-Sol}{3}{577.55$\times$}{algorithmic change}{\verif{V1}\,\verif{V2}\,\verif{V3}\,\verif{V4}}{not in the paper}
  \cardsec{Baseline} The bounded search bnd-Yen in Python, which completes the answers of the affected vertices by running Yen's algorithm for each of them.
  \cardsec{Change} The submission, written in C++, first enumerates paths with at most $k$ expanded prefixes per vertex and records, for every vertex $v$, the weight $a(v)$ of the lightest generated prefix to $v$ that was not expanded.
  A single multi-source Dijkstra search initialized with $a$ yields $B(t)=\min_v a(v)+d(v,t)$ for all targets $t$.
  Every target whose $k$-th enumerated weight is at most $B(t)$, or that has fewer than $k$ paths and $B(t)=\infty$, is certified; only the remaining targets are completed exactly with Lawler's partitioning and A* search.
  \cardsec{Correctness argument} A path to $t$ that the capped search did not produce has a first prefix that was generated but not expanded.
  If this prefix ends at $v$, the path weighs at least $a(v)+d(v,t)\ge B(t)$.
  No missed path is therefore lighter than $B(t)$, and the enumerated weights up to $B(t)$ are exact.
  \cardsec{Evidence} The core agrees with exhaustive enumeration of simple paths on 200 graphs.
  Disabling the certificate, so that every target is completed from scratch, makes the submission 6.0$\times$, 9.9$\times$ and 16.7$\times$ slower on graphs with 300, 400 and 700 vertices.
  On the held-out cases, only 165 of the 190{,}253 vertices remain uncertified.
  \cardsec{Scope} The exact completion uses the known framework of Lawler's partitioning and A* search; the new part relative to the paper is the certificate, which removes most completions.
\end{improvementcard}

\begin{improvementcard}{sea2025_018}{sea2025\_018}{Engineering Insights into Biclique Partitions and Fractional Binary Ranks of Matrices}{SEA 2025}
  \cardmeta{\icGPT~GPT-6.1-Sol}{2}{293.67$\times$}{algorithmic change}{\verif{V1}\,\verif{V2}\,\verif{V3}\,\verif{V4}}{proposed in the paper, not implemented}
  \cardsec{Baseline} Column generation for the fractional biclique partition LP, with HiGHS solving the master LP and integer programs as pricing subproblems.
  The paper names size reduction by symmetries as a direction for future work.
  \cardsec{Change} The submission, written in C++, finds an explicitly verified group of automorphisms of the bipartite graph and solves a quotient LP with one equality per edge orbit, in which a biclique that contains $q$ edges of an orbit of size $s$ has coefficient $q/s$.
  Pricing enumerates bicliques combinatorially instead of solving integer programs, and the solution is expanded back over the group and over twin vertices.
  \cardsec{Correctness argument} Averaging an optimal partition over the group preserves its objective and yields a group-invariant solution, so the quotient LP has the same optimum as the full LP, and the expanded solution is feasible for the full LP.
  \cardsec{Evidence} The submission and its variant without symmetry both match an exact rational LP on 265 $3\times3$ matrices without empty rows or columns, and on all 511 nonempty $3\times3$ binary matrices the quotient and full optima coincide in an independent check.
  Five of the 11 held-out cases have a nontrivial group; on one of them, 294 edges reduce to 10 orbit constraints.
  Switching off only the symmetry reduction makes the submission 1.6--2.5$\times$ slower on small symmetric matrices and has no effect on random matrices without symmetry.
  \cardsec{Scope} Group averaging is a classical result; the contribution is to realize the direction proposed in the paper together with pricing and lifting.
  The exact oracle covers only $3\times3$ matrices, and the speedup of 293.67$\times$ also includes combinatorial pricing and the rewrite in C++.
\end{improvementcard}

\paragraph{Selection and verification.}
We selected five submissions by screening the final messages and code from all $8\times K$ runs per task for substantive changes to the baseline. We favored ideas that we could trace through the agent's trajectory, justify mathematically and isolate in a comparison within one language. We checked each idea against the original paper and related work. \texttt{selected.csv} lists the five submissions, file paths and hashes.

Each card reports four checks. All five submissions passed every held-out input (V1). We checked each submission or its relevant component against an independent exact oracle on small inputs (V2). We also ran the standalone C++ cores in \cref{card:alenex2025_002,card:sea2025_024,card:alenex2026_010} under sanitizers on 12 inputs each. We compared variants with and without the change (V3) and give a correctness argument for each change (V4).

The checks ran in the original task images as an unprivileged user with a read-only root file system, no network access and one CPU shared with host processes. Timing ratios divide the median time with the change disabled by the median time with it enabled. For \texttt{sea2025\_024}, an independent model measures the reduction in states. The timing experiment disables a separate dominance filter.

\section{Limitations}
\label{app:discussion}

\paragraph{Scope of the comparison.}
Each comparison concerns one implementation packaged from published research. We measure runtime under fixed correctness and resource constraints. Applications may also prioritize online updates, solution quality or memory use. An agent can change the whole program as long as it satisfies the task interface.

\paragraph{Task and input diversity.}
The tasks favor public code, checkable outputs, and computation that fits on one core. Model training data may include some of these papers and implementations. Held-out inputs can share structure. For example, Claude's largest gain, $3{,}185\times$, is on a hypergraph minimum-cut task based on \citet{chhabra2026heicut}. All ten inputs connect blocks with a few hyperedges.

\paragraph{Reliability of code annotations.}
The initial and repeat reviews agreed on the type of code change in 398 of 408 cases. In a separate check, the reviewer flagged potentially unsupported assumptions in 19 of 48 wrong answers and 77 of 1,052 passing submissions (\cref{app:labels}).

\end{document}